\documentclass[10pt]{article}
\let\origaddcontentsline\addcontentsline
\usepackage[preprint]{tmlr}
\let\addcontentsline\origaddcontentsline
\usepackage{microtype}
\usepackage[pdftex]{graphicx}
\usepackage[colorlinks=true, allcolors=blue]{hyperref}
\usepackage{url}
\expandafter\def\expandafter\UrlBreaks\expandafter{\UrlBreaks\do\-}  % long URLs may break after hyphens
\usepackage{amsmath,amssymb}
\usepackage{caption,subcaption}
\usepackage{makecell,multirow,booktabs,tabularx,longtable,array}
\usepackage{float,wrapfig}
\usepackage{pifont}
\usepackage[noabbrev,capitalize]{cleveref}
\usepackage[inline,shortlabels]{enumitem}
\usepackage{placeins}
\usepackage{xspace,xcolor}
\usepackage{colortbl}
\definecolor{oursrow}{RGB}{225,236,250}   % light blue row of TS-ICL v2 in the result tables
\usepackage{siunitx}
\usepackage{appendix,titletoc}
\usepackage[colorinlistoftodos]{todonotes}

\newcommand{\eg}{e.g.\@\xspace}
\newcommand{\ie}{i.e.\@\xspace}
\newcommand{\versus}{vs.\@\xspace}

\newcommand{\wrt}{w.r.t.\@\xspace}

\newcommand{\finding}[1]{\paragraph{\textcolor{red!70!black}{$\blacktriangleright$}\ #1}}

\usepackage{tikz}
\usetikzlibrary{positioning,arrows.meta,fit,backgrounds,calc,shapes.geometric,decorations.pathreplacing}
\usepackage{pgfplots}
\pgfplotsset{compat=1.18}
\usepgfplotslibrary{groupplots,fillbetween}
\newcommand{\nParams}{39M}               % parameters of TS-ICL v2 (user, 04/12: 39M everywhere: report, fev figure, GIF)
\newcommand{\nParamsVone}{27M}             % TS-ICL v1 (NeurIPS)
\newcommand{\maxContext}{8192}        % maximum context length
\newcommand{\nTrainSteps}{838k}          % optimizer updates of the forecaster F: 449k + 199k + 189k (micro-batches / 2: grad accumulation 2)
\newcommand{\codeurl}{\url{https://github.com/EDF-Lab/ts-icl}}

\newcommand{\fevSQL}{0.485}
\newcommand{\fevMASE}{0.363}
\newcommand{\timeCRPS}{0.450}
\newcommand{\timeMASE}{0.348}
\newcommand{\giftCRPS}{0.527}
\newcommand{\giftMASE}{0.308}
\newcommand{\gainOverVoneFev}{9.5\%}
\newcommand{\fc}[1]{\csname fc@#1\endcsname}
\expandafter\def\csname fc@fev-all-chronos2\endcsname{2.4}
\expandafter\def\csname fc@fev-all-timestral209m\endcsname{3.8}
\expandafter\def\csname fc@fev-all-timestral28m\endcsname{0.2}
\expandafter\def\csname fc@fev-all-v1\endcsname{9.5}
\expandafter\def\csname fc@fev-covariates-chronos2\endcsname{3.1}
\expandafter\def\csname fc@fev-covariates-timestral209m\endcsname{4.2}
\expandafter\def\csname fc@fev-covariates-timestral28m\endcsname{1.8}
\expandafter\def\csname fc@fev-covariates-v1\endcsname{11.6}
\expandafter\def\csname fc@fev-mase-chronos2\endcsname{1.2}
\expandafter\def\csname fc@fev-mase-timestral209m\endcsname{5.3}
\expandafter\def\csname fc@fev-mase-timestral28m\endcsname{1.6}
\expandafter\def\csname fc@fev-mase-v1\endcsname{7.5}
\expandafter\def\csname fc@fev-skill\endcsname{0.485}
\expandafter\def\csname fc@fev-skill-mase\endcsname{0.363}
\expandafter\def\csname fc@fev-univariate-chronos2\endcsname{1.8}
\expandafter\def\csname fc@fev-univariate-timestral209m\endcsname{3.4}
\expandafter\def\csname fc@fev-univariate-timestral28m\endcsname{1.0}
\expandafter\def\csname fc@fev-univariate-v1\endcsname{7.9}
\expandafter\def\csname fc@fev-win-chronos2\endcsname{59}
\expandafter\def\csname fc@fev-win-timestral209m\endcsname{33}
\expandafter\def\csname fc@fev-win-timestral28m\endcsname{44}
\expandafter\def\csname fc@fev-win-v1\endcsname{87}
\expandafter\def\csname fc@gift-all-chronos2\endcsname{2.6}
\expandafter\def\csname fc@gift-all-timestral209m\endcsname{6.0}
\expandafter\def\csname fc@gift-all-timestral28m\endcsname{2.6}
\expandafter\def\csname fc@gift-daily-chronos2\endcsname{3.4}
\expandafter\def\csname fc@gift-daily-timestral209m\endcsname{1.4}
\expandafter\def\csname fc@gift-daily-timestral28m\endcsname{0.1}
\expandafter\def\csname fc@gift-hourly-chronos2\endcsname{2.5}
\expandafter\def\csname fc@gift-hourly-timestral209m\endcsname{9.6}
\expandafter\def\csname fc@gift-hourly-timestral28m\endcsname{4.2}
\expandafter\def\csname fc@gift-hourlylong-chronos2\endcsname{2.7}
\expandafter\def\csname fc@gift-hourlylong-timestral209m\endcsname{10.0}
\expandafter\def\csname fc@gift-hourlylong-timestral28m\endcsname{4.8}
\expandafter\def\csname fc@gift-long-chronos2\endcsname{4.7}
\expandafter\def\csname fc@gift-long-timestral209m\endcsname{6.4}
\expandafter\def\csname fc@gift-long-timestral28m\endcsname{1.8}
\expandafter\def\csname fc@gift-mase-chronos2\endcsname{0.8}
\expandafter\def\csname fc@gift-mase-timestral209m\endcsname{5.2}
\expandafter\def\csname fc@gift-mase-timestral28m\endcsname{2.1}
\expandafter\def\csname fc@gift-medium-chronos2\endcsname{4.0}
\expandafter\def\csname fc@gift-medium-timestral209m\endcsname{7.4}
\expandafter\def\csname fc@gift-medium-timestral28m\endcsname{3.5}
\expandafter\def\csname fc@gift-short-chronos2\endcsname{1.2}
\expandafter\def\csname fc@gift-short-timestral209m\endcsname{5.4}
\expandafter\def\csname fc@gift-short-timestral28m\endcsname{2.6}
\expandafter\def\csname fc@gift-skill\endcsname{0.527}
\expandafter\def\csname fc@gift-skill-mase\endcsname{0.308}
\expandafter\def\csname fc@gift-subhourly-chronos2\endcsname{3.3}
\expandafter\def\csname fc@gift-subhourly-timestral209m\endcsname{6.4}
\expandafter\def\csname fc@gift-subhourly-timestral28m\endcsname{3.2}
\expandafter\def\csname fc@gift-weekly-chronos2\endcsname{0.2}
\expandafter\def\csname fc@gift-weekly-timestral209m\endcsname{2.6}
\expandafter\def\csname fc@gift-weekly-timestral28m\endcsname{0.5}
\expandafter\def\csname fc@gift-win-chronos2\endcsname{60}
\expandafter\def\csname fc@gift-win-timestral209m\endcsname{14}
\expandafter\def\csname fc@gift-win-timestral28m\endcsname{30}
\expandafter\def\csname fc@time-all-chronos2\endcsname{1.2}
\expandafter\def\csname fc@time-all-timestral209m\endcsname{5.2}
\expandafter\def\csname fc@time-all-timestral28m\endcsname{2.9}
\expandafter\def\csname fc@time-all-v1\endcsname{5.3}
\expandafter\def\csname fc@time-daily-chronos2\endcsname{0.2}
\expandafter\def\csname fc@time-daily-timestral209m\endcsname{3.8}
\expandafter\def\csname fc@time-daily-timestral28m\endcsname{2.0}
\expandafter\def\csname fc@time-daily-v1\endcsname{2.6}
\expandafter\def\csname fc@time-hourly-chronos2\endcsname{2.5}
\expandafter\def\csname fc@time-hourly-timestral209m\endcsname{2.0}
\expandafter\def\csname fc@time-hourly-timestral28m\endcsname{1.3}
\expandafter\def\csname fc@time-hourly-v1\endcsname{1.9}
\expandafter\def\csname fc@time-hourlylong-chronos2\endcsname{3.4}
\expandafter\def\csname fc@time-hourlylong-timestral209m\endcsname{1.5}
\expandafter\def\csname fc@time-hourlylong-timestral28m\endcsname{0.7}
\expandafter\def\csname fc@time-hourlylong-v1\endcsname{1.8}
\expandafter\def\csname fc@time-long-chronos2\endcsname{2.2}
\expandafter\def\csname fc@time-long-timestral209m\endcsname{3.9}
\expandafter\def\csname fc@time-long-timestral28m\endcsname{1.5}
\expandafter\def\csname fc@time-long-v1\endcsname{6.1}
\expandafter\def\csname fc@time-mase-chronos2\endcsname{1.4}
\expandafter\def\csname fc@time-mase-timestral209m\endcsname{4.2}
\expandafter\def\csname fc@time-mase-timestral28m\endcsname{2.2}
\expandafter\def\csname fc@time-mase-v1\endcsname{6.0}
\expandafter\def\csname fc@time-medium-chronos2\endcsname{2.2}
\expandafter\def\csname fc@time-medium-timestral209m\endcsname{3.4}
\expandafter\def\csname fc@time-medium-timestral28m\endcsname{1.7}
\expandafter\def\csname fc@time-medium-v1\endcsname{5.8}
\expandafter\def\csname fc@time-short-chronos2\endcsname{0.3}
\expandafter\def\csname fc@time-short-timestral209m\endcsname{6.8}
\expandafter\def\csname fc@time-short-timestral28m\endcsname{4.0}
\expandafter\def\csname fc@time-short-v1\endcsname{4.7}
\expandafter\def\csname fc@time-skill\endcsname{0.450}
\expandafter\def\csname fc@time-skill-mase\endcsname{0.348}
\expandafter\def\csname fc@time-subhourly-chronos2\endcsname{2.0}
\expandafter\def\csname fc@time-subhourly-timestral209m\endcsname{5.7}
\expandafter\def\csname fc@time-subhourly-timestral28m\endcsname{2.8}
\expandafter\def\csname fc@time-subhourly-v1\endcsname{8.3}
\expandafter\def\csname fc@time-weekly-chronos2\endcsname{2.6}
\expandafter\def\csname fc@time-weekly-timestral209m\endcsname{10.2}
\expandafter\def\csname fc@time-weekly-timestral28m\endcsname{6.5}
\expandafter\def\csname fc@time-weekly-v1\endcsname{3.0}
\expandafter\def\csname fc@time-win-chronos2\endcsname{64}
\expandafter\def\csname fc@time-win-timestral209m\endcsname{14}
\expandafter\def\csname fc@time-win-timestral28m\endcsname{27}
\expandafter\def\csname fc@time-win-v1\endcsname{82}

\newcommand{\accUCR}{0.8931}               % 30 tsml-eval resamples, 112 datasets common to the 31 methods (final imputer)
\newcommand{\accUCRHCtwo}{0.8914}           % HC2, tsml-eval, same 112 datasets
\newcommand{\accUEA}{0.7519}               % 30 tsml-eval resamples, 26 datasets (final imputer, last_imputer_vf)
\newcommand{\accUEAHCtwo}{0.7448}           % HC2, tsml-eval, same 26 datasets
\newcommand{\fmImputeCRPS}{0.245}           % fm-impute-bench, 132 univariate tasks (v1: 0.255); final imputer, data/fmimpute_v2.csv
\newcommand{\fmImputeNMAE}{0.234}           % (v1: 0.243)
\newcommand{\fmImputeGainVone}{4\%}

\title{TS-ICL v2: A Continuous Time Series Foundation Model\\for Forecasting, Imputation and Classification}
\author{\centering\name Etienne Le Naour\thanks{Equal contribution.} \qquad Tahar Nabil\footnotemark[1] \qquad Nicolas Vautier \\
        \addr EDF R\&D, Palaiseau, France \\
        \addr \texttt{etiennelenaour09@gmail.com, \{tahar.nabil, nicolas.vautier\}@edf.fr}}
\date{\today}

\begin{document}
\maketitle

\begin{abstract}
Time series foundation models have recently demonstrated strong zero-shot forecasting capabilities, but their potential extends beyond forecasting to other fundamental tasks, including imputing missing observations and extracting representations for downstream applications. This report presents \texttt{TS-ICL} v2, the second generation of \texttt{TS-ICL}, a time-indexed In-Context Learning encoder--regressor Transformer (\nParams{} parameters) that unifies forecasting and imputation as timestamp-aligned regression, while also learning general-purpose representations for time series classification. \texttt{TS-ICL} v2 introduces a simplified channel-independent encoder, a regressor that attends both along time and across variates in every layer, and a substantially larger training budget on a richer synthetic prior featuring a new causal covariate generator. Empirically, (i) \texttt{TS-ICL} v2 delivers strong zero-shot forecasting performance across multiple forecasting benchmarks. Notably, it remains robust to missing observations and irrelevant covariates at inference time, making it particularly suitable for real-world forecasting scenarios. (ii) It also establishes a new state of the art in zero-shot imputation. (iii) Finally, its frozen representations, combined with random convolutions and a ridge classifier, achieve the best mean rank on the UCR archive, significantly outperforming HIVE-COTE 2 at a fraction of its computational cost.
\end{abstract}

\begin{center}
\small
\begin{tabular}{ll}
\textbf{Code:} & \codeurl \\
\textbf{Weights:} & \url{https://huggingface.co/taharnbl/TS-ICL} \\
\textbf{Package:} & \url{https://pypi.org/project/tsicl/} \\
\end{tabular}
\end{center}

% Table of contents removed (05/12, to try): uncomment both lines to restore it
% \tableofcontents
% \clearpage

\section{Introduction}
\label{sec:intro}

Time Series Foundation Models (TSFMs) have shifted time series modeling from task-specific training to transferable models that provide zero-shot inference on unseen data~\citep{ansari2024chronos2,auer2025tirex,TOTO2025,xie2026tabby,sisalem2026tafsut}.
Most of them, however, share the same design: series are cut into fixed-size patches on a regular grid and processed by a forecasting Transformer~\citep{TimesFM,petralia2026timestral,meyer2026t0}.
This patch-based formulation is efficient, but each token summarizes several timestamps, and the model is typically trained for a single task: forecasting.
Yet real-world time series are often incomplete, noisy or corrupted, making robustness to imperfect observations essential.
Moreover, many applications require imputing missing values~\citep{cao2018brits,du2023saits} or extracting representations for downstream tasks~\citep{DBLP:conf/aaai/YueWDYHTX22} rather than forecasting alone.

To address these limitations, \texttt{TS-ICL} v1~\citep{lenaour2026tsicl} proposed an alternative to patch-based TSFMs.
\begin{enumerate*}[(i)]
\item It casts time series modeling as a time-indexed in-context regression problem, where observations are encoded into contextual representations and any timestamp can be queried in a single forward pass.
\item It operates continuously in time, building on neural fields for time series~\citep{naour2023time,serrano2024aroma}, so that forecasting and imputation are two instances of the same conditional inference problem.
\item It relies on an encoder--regressor architecture trained on a structured synthetic prior with covariates, which enables covariate-aware inference.
\end{enumerate*}
\texttt{TS-ICL} v1 set a new state of the art for zero-shot imputation while remaining competitive with leading TSFMs on forecasting.

This report introduces \texttt{TS-ICL} v2, which retains the time-indexed encoder--regressor formulation and brings three main changes.
\begin{enumerate*}[(i)]
\item \textit{Architecture.} The encoder becomes channel-independent and the channel mixer is removed, while the in-context regressor attends both along time and across variates in every layer, with rotary position embeddings~\citep{su2024roformer} (\cref{sec:architecture}).
\item \textit{Prior and training.} \texttt{TS-ICL} v2 is trained substantially longer, on a richer synthetic prior covering many generative families and featuring a new causal covariate generator, with a curriculum over context lengths (\cref{sec:prior-training}).
\item \textit{Tasks.} Beyond forecasting (\cref{sec:forecasting}) and imputation (\cref{sec:imputation}), the frozen representations of \texttt{TS-ICL} are evaluated for classification (\cref{sec:classification}).
\end{enumerate*}
The main empirical results across the three tasks are summarized in \cref{fig:teaser}.

\begin{figure}[b!]
\centering
% generated by scripts/make_figures.py teaser (fev point of TS-ICL v2: FEV_TSICL_V2 in make_figures.py)
\input{Materials/figures/generated/teaser}
\caption{Performance of \texttt{TS-ICL} v2 (\nParams{} parameters) across three complementary time series tasks: (a) \texttt{fev-bench} $1-$SQL skill score \versus size, against open-weight forecasting models, latest version of each family and \texttt{Chronos-2}; (b) mean rank among the 33 classifiers of \cref{tab:cls-all} on 112 UCR datasets, following the \texttt{tsml-eval} protocol with 30 resamples~\citep{middlehurst2024bake}, \versus fit and test time; (c) \texttt{fm-impute-bench} CRPS \versus median inference time per window, as in \cref{fig:imputation-fm}.}
\label{fig:teaser}
\end{figure}

\paragraph{Contributions.}
The main contributions of \texttt{TS-ICL} v2 are:
\begin{itemize}[leftmargin=*, itemsep=0.5pt, topsep=0.5pt]
    \item \textbf{A simplified, covariate-aware architecture.} A channel-independent encoder and a joint temporal and cross-variate in-context regressor (\nParams{} parameters) enable forecasting and imputation with past-only, known-future and partially observed covariates.
    
    \item \textbf{A richer synthetic prior for general-purpose inference.} An expanded set of univariate generative families, a new causal covariate generator and a context-length curriculum support learning across diverse temporal structures.
    
    \item \textbf{Robust zero-shot forecasting.} \texttt{TS-ICL} v2 achieves strong zero-shot performance across forecasting benchmarks while remaining robust to missing observations and irrelevant covariates at inference time, an important property for real-world time series.
    
    \item \textbf{State-of-the-art zero-shot imputation.} \texttt{TS-ICL} v2 reduces the CRPS by 8\% relative to the strongest competing tabular foundation model and wins on at least 127 of the 132 tasks against each of the four considered frontier tabular foundation models, at a fraction of their computational cost.
    
    \item \textbf{State-of-the-art classification performance.} Combined with random convolutions and a ridge classifier, the frozen representations of \texttt{TS-ICL} v2 achieve the best mean rank among 33 classifiers on UCR. To the best of current knowledge, this is the first classification pipeline built on a frozen TSFM to significantly outperform \texttt{HIVE-COTE 2}~\citep{middlehurst2021hive}.
\end{itemize}

Training details and additional results are given in Appendices~\ref{app:training} to~\ref{app:imputation}.
\clearpage  % Section 2 starts at the top of page 3 (teaser figure at the bottom of page 2)
\section{TS-ICL v2 Architecture}
\label{sec:architecture}

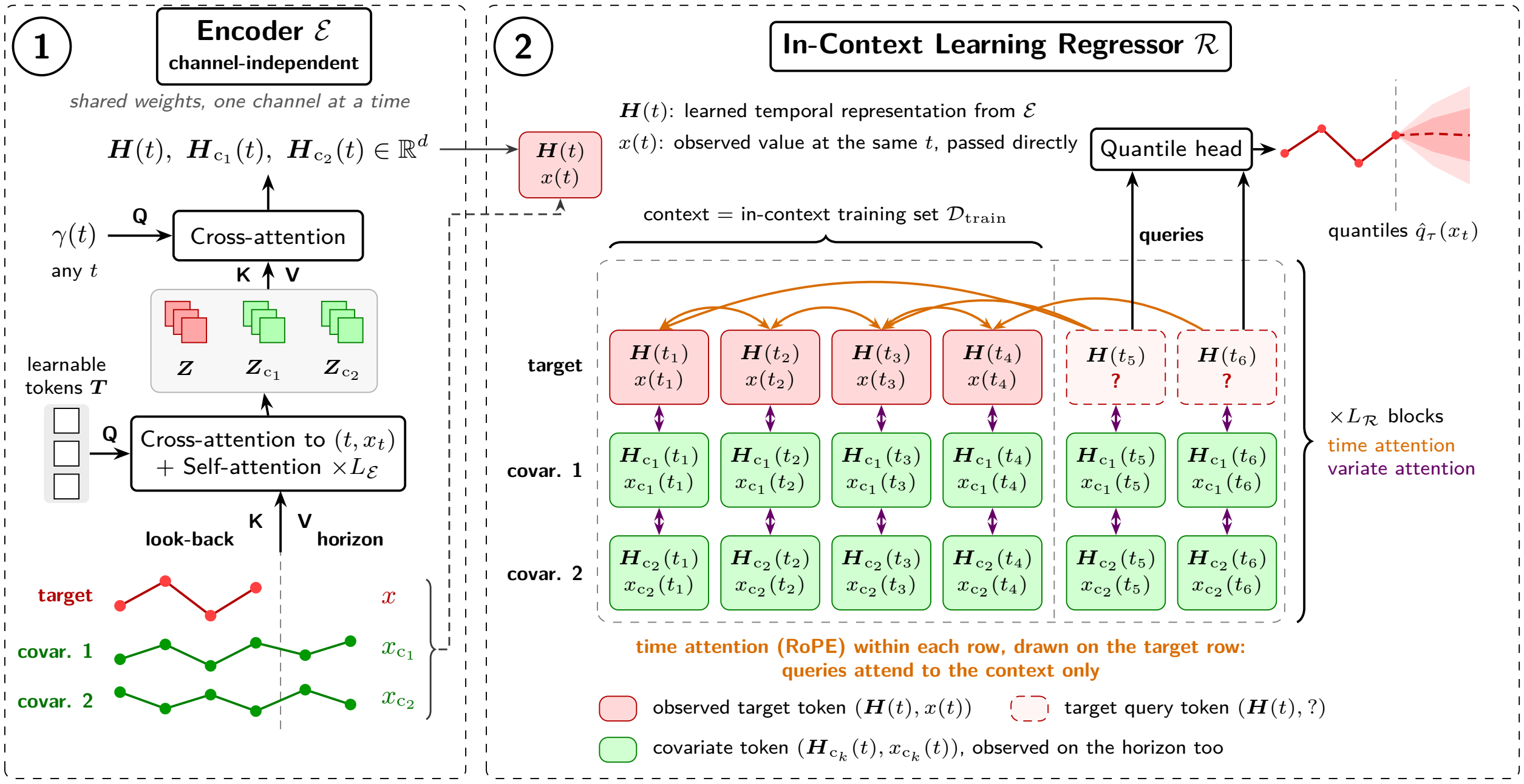
\begin{figure}[b!]
\centering
% smaller digits in the indices (t_1, c_1, ...), inside the figure only
\providecommand{\six}[1]{\scalebox{0.9}{$\scriptscriptstyle #1$}}
% TS-ICL v2 architecture. Colours: red = target, green = covariate, light red / dashed = target query tokens.
% (1) channel-independent encoder (bottom -> top). (2) in-context regressor drawn as a table of tokens (rows =
% variates, columns = timestamps), as the 2D attention of tabular in-context learners: time attention within each
% row (drawn above the target row; queries attend to the context only), variate attention within each column; the
% quantile head reads the query tokens of the target row and outputs the predictive distribution.
\resizebox{\linewidth}{!}{%
\begin{tikzpicture}[
    font=\sffamily\small,
    panel/.style={draw, dashed, rounded corners=3pt},
    num/.style={draw, circle, thick, minimum size=0.7cm, inner sep=0pt, font=\sffamily\large\bfseries},
    title/.style={draw, thick, rounded corners=2pt, align=center, inner sep=4pt, font=\sffamily\bfseries},
    block/.style={draw, thick, rounded corners=2pt, align=center, inner sep=3pt, font=\sffamily\footnotesize},
    cell/.style={draw, rounded corners=3pt, minimum width=1.2cm, minimum height=0.9cm, inner sep=1pt, align=center,
                 font=\sffamily\scriptsize},
    ctx/.style={cell, fill=red!15, draw=red!70!black},
    qry/.style={cell, fill=red!4, draw=red!70!black, densely dashed},
    cov/.style={cell, fill=green!18, draw=green!50!black},
    lat/.style={draw, minimum size=0.3cm, inner sep=0pt},
    lab/.style={font=\sffamily\scriptsize},
    arr/.style={-{Stealth[length=2mm]}, thick},
    tattn/.style={-{Stealth[length=1.6mm]}, thick, orange!85!black},
    cattn/.style={{Stealth[length=1.6mm]}-{Stealth[length=1.6mm]}, thick, orange!85!black},
    vattn/.style={{Stealth[length=1.6mm]}-{Stealth[length=1.6mm]}, thick, violet!80!black},
]

% =====================================================================================================================
% (1) Channel-independent encoder, read from bottom to top
% =====================================================================================================================
\draw[panel] (0,0) rectangle (5.6,9.4);
\node[num] at (0.45,8.9) {1};
\node[title] at (3.15,8.9) {Encoder $\mathcal{E}$\\[-2pt]{\scriptsize channel-independent}};
\node[lab, font=\sffamily\scriptsize\itshape, text=gray!70!black] at (2.85,8.22) {shared weights, one channel at a time};

% inputs, as in panel (2): 4 look-back timestamps t1..t4 and 2 horizon timestamps t5, t6; the target is fully
% observed on the look-back (same shape as the series forecast in panel 2), the two covariates on the horizon too
\draw[densely dashed, gray] (3.35,0.6) -- (3.35,2.75);
\node[lab, font=\sffamily\scriptsize\bfseries] at (2.25,2.92) {look-back};
\node[lab, font=\sffamily\scriptsize\bfseries] at (4.2,2.92) {horizon};
\node[lab, font=\sffamily\scriptsize\bfseries, text=red!70!black, anchor=east] at (1.2,2.2) {target};
\node[lab, font=\sffamily\scriptsize\bfseries, text=green!45!black, anchor=east] at (1.2,1.55) {covar. 1};
\node[lab, font=\sffamily\scriptsize\bfseries, text=green!45!black, anchor=east] at (1.2,0.95) {covar. 2};
\draw[red!70!black, thick] (1.4,2.1) -- (1.95,2.4) -- (2.5,1.98) -- (3.05,2.32);
\foreach \x/\y in {1.4/2.1,1.95/2.4,2.5/1.98,3.05/2.32} \fill[red!75] (\x,\y) circle (2pt);
\draw[green!50!black, thick] (1.4,1.45) -- (1.95,1.63) -- (2.5,1.37) -- (3.05,1.65) -- (3.65,1.5) -- (4.2,1.67);
\foreach \x/\y in {1.4/1.45,1.95/1.63,2.5/1.37,3.05/1.65,3.65/1.5,4.2/1.67} \fill[green!60!black] (\x,\y) circle (2pt);
\draw[green!50!black, thick] (1.4,1.05) -- (1.95,0.85) -- (2.5,1.02) -- (3.05,0.82) -- (3.65,1.08) -- (4.2,0.9);
\foreach \x/\y in {1.4/1.05,1.95/0.85,2.5/1.02,3.05/0.82,3.65/1.08,4.2/0.9} \fill[green!60!black] (\x,\y) circle (2pt);
\node[anchor=west, text=red!70!black] at (4.45,2.2) {$x$};
\node[anchor=west, text=green!45!black] at (4.45,1.55) {$x_{\mathrm{c}_{\six{1}}}$};
\node[anchor=west, text=green!45!black] at (4.45,0.95) {$x_{\mathrm{c}_{\six{2}}}$};

% learnable tokens -> encoder block (queries), observed (t, x_t) pairs -> encoder block (keys, values)
\node[fill=gray!15, rounded corners=2pt, minimum width=0.55cm, minimum height=1.2cm] (T) at (0.75,3.95) {};
\foreach \y in {4.35,3.95,3.55} \node[lat, fill=white] at (0.75,\y) {};
\node[lab, align=center] at (0.75,4.9) {learnable\\tokens $\boldsymbol{T}$};
\node[block, minimum width=3.0cm, minimum height=0.9cm] (enc) at (3.2,3.95) {Cross-attention to $(t, x_t)$\\+ Self-attention $\times L_{\mathcal{E}}$};
\draw[arr] (T.east) -- node[above, font=\sffamily\scriptsize\bfseries] {Q} (enc.west);
\draw[arr] (3.35,2.75) -- (3.35,3.5);
\node[lab, font=\sffamily\scriptsize\bfseries, anchor=east] at (3.27,3.13) {K};
\node[lab, font=\sffamily\scriptsize\bfseries, anchor=west] at (3.43,3.13) {V};

% latents: one set of M tokens per channel (target, covariate 1, covariate 2), grouped in one box
\node[draw=gray!60, fill=gray!6, rounded corners=3pt, minimum width=2.75cm, minimum height=1.25cm] (Zbox) at (3.15,5.32) {};
\foreach \cx/\fc/\dc/\nm in {2.2/red!35/red!70!black/{}, 3.15/green!30/green!50!black/{\mathrm{c}_{\six{1}}},
                             4.1/green!30/green!50!black/{\mathrm{c}_{\six{2}}}} {
  \foreach \k in {0,1,2} \node[lat, fill=\fc, draw=\dc] at (\cx-0.1+0.1*\k,5.65-0.1*\k) {};
  \node[lab] at (\cx,4.97) {$\boldsymbol{Z}_{\nm}$};
}
\draw[arr] (enc.north) -- (Zbox.south);

% decoding any timestamp: gamma(t) queries the latents of each channel
\node[block, minimum width=2.3cm, minimum height=0.6cm] (qm) at (3.2,6.6) {Cross-attention};
\draw[arr] (3.2,5.95) -- (qm.south);
\node[lab, font=\sffamily\scriptsize\bfseries, anchor=east] at (3.12,6.13) {K};
\node[lab, font=\sffamily\scriptsize\bfseries, anchor=west] at (3.28,6.13) {V};
\node (gam) at (0.85,6.6) {$\gamma(t)$};
\node[lab] at (0.85,6.15) {any $t$};
\draw[arr] (gam.east) -- node[above, font=\sffamily\scriptsize\bfseries] {Q} (qm.west);
\node (H) at (3.2,7.65) {$\boldsymbol{H}(t),\ \boldsymbol{H}_{\mathrm{c}_{\six{1}}}(t),\ \boldsymbol{H}_{\mathrm{c}_{\six{2}}}(t) \in \mathbb{R}^{d}$};
\draw[arr] (qm.north) -- (H.south);

% =====================================================================================================================
% (2) In-context regressor: a table of tokens (rows = variates, columns = timestamps)
% =====================================================================================================================
\draw[panel] (5.85,0) rectangle (18.4,9.4);
\node[num] at (6.3,8.9) {2};
\node[title] at (12.1,8.9) {In-Context Learning Regressor $\mathcal{R}$};

% one block = time attention + variate attention, repeated L_R times
\draw[dashed, gray, rounded corners=4pt] (7.2,1.9) rectangle (15.55,6.3);
\node[lab, font=\sffamily\scriptsize\bfseries, anchor=east] at (7.15,5.0) {target};
\node[lab, font=\sffamily\scriptsize\bfseries, anchor=east] at (7.15,3.75) {covar. 1};
\node[lab, font=\sffamily\scriptsize\bfseries, anchor=east] at (7.15,2.5) {covar. 2};
\draw[densely dashed, gray] (12.75,1.95) -- (12.75,6.25);

% context columns: every token carries the pair (H(t), x(t)) for the target, (H_ck(t), x_ck(t)) for covariate k
\foreach \i/\x in {1/7.95,2/9.3,3/10.65,4/12.0} {
  \node[ctx] (y\i) at (\x,5.0) {$\boldsymbol{H}(t_{\six{\i}})$\\[1pt]$x(t_{\six{\i}})$};
  \node[cov] (a\i) at (\x,3.75) {$\boldsymbol{H}_{\mathrm{c}_{\six{1}}}(t_{\six{\i}})$\\[1pt]$x_{\mathrm{c}_{\six{1}}}(t_{\six{\i}})$};
  \node[cov] (b\i) at (\x,2.5) {$\boldsymbol{H}_{\mathrm{c}_{\six{2}}}(t_{\six{\i}})$\\[1pt]$x_{\mathrm{c}_{\six{2}}}(t_{\six{\i}})$};
}
% query columns: the target value is unknown, the covariates are observed on the horizon
\foreach \i/\x in {5/13.5,6/14.85} {
  \node[qry] (y\i) at (\x,5.0) {$\boldsymbol{H}(t_{\six{\i}})$\\[1pt]\textbf{\color{red!70!black}?}};
  \node[cov] (a\i) at (\x,3.75) {$\boldsymbol{H}_{\mathrm{c}_{\six{1}}}(t_{\six{\i}})$\\[1pt]$x_{\mathrm{c}_{\six{1}}}(t_{\six{\i}})$};
  \node[cov] (b\i) at (\x,2.5) {$\boldsymbol{H}_{\mathrm{c}_{\six{2}}}(t_{\six{\i}})$\\[1pt]$x_{\mathrm{c}_{\six{2}}}(t_{\six{\i}})$};
}

% variate attention (within each column)
\foreach \i in {1,...,6} {
  \draw[vattn] (y\i.south) -- (a\i.north);
  \draw[vattn] (a\i.south) -- (b\i.north);
}
% time attention (within a row), drawn above the target row: context <-> context, queries -> context only
\draw[cattn] (y1.north) to[bend left=40] (y2.north);
\draw[cattn] (y2.north) to[bend left=40] (y3.north);
\draw[cattn] (y3.north) to[bend left=40] (y4.north);
\draw[tattn] ([xshift=-3mm]y5.north) to[bend right=28] (y3.north);
\draw[tattn] ([xshift=-3mm]y5.north) to[bend right=22] (y1.north);
\draw[tattn] ([xshift=-3mm]y6.north) to[bend right=30] (y4.north);
\node[lab, font=\sffamily\scriptsize\bfseries, text=orange!85!black, align=center] at (11.375,1.45)
     {time attention (RoPE) within each row, drawn on the target row:\\queries attend to the context only};

% context = in-context training set, queries
\draw[decorate, decoration={brace, amplitude=4pt}, thick] (7.35,6.45) -- (12.6,6.45);
\node[lab] at (9.975,6.85) {context = in-context training set $\mathcal{D}_{\mathrm{train}}$};
\node[lab, font=\sffamily\scriptsize\bfseries] at (14.175,6.6) {queries};

% repetition of the block
\draw[decorate, decoration={brace, amplitude=5pt}, thick] (15.7,6.3) -- (15.7,1.9);
\node[lab, anchor=west, align=left] at (15.95,4.1) {$\times L_{\mathcal{R}}$ blocks\\[2pt]{\color{orange!85!black}time attention}\\{\color{violet!80!black}variate attention}};

% quantile head, going up from the query tokens of the target row
\node[block, minimum width=1.8cm, minimum height=0.5cm] (head) at (14.175,7.65) {Quantile head};
\draw[arr] ([xshift=2mm]y5.north) -- ([xshift=2mm]y5.north |- head.south);
\draw[arr] ([xshift=2mm]y6.north) -- ([xshift=2mm]y6.north |- head.south);
\draw[arr] (head.east) -- (15.45,7.65);

% the target of panel (1): 4 observed look-back values (same shape), then the quantiles at the 2 query timestamps
\draw[densely dashed, gray] (16.9,6.9) -- (16.9,8.5);
\fill[red!12] (16.9,7.82) -- (17.35,8.2) -- (17.8,8.42) -- (17.8,7.22) -- (17.35,7.45) -- cycle;
\fill[red!28] (16.9,7.82) -- (17.35,8.03) -- (17.8,8.15) -- (17.8,7.5) -- (17.35,7.62) -- cycle;
\draw[red!75!black, thick, densely dashed] (16.9,7.82) -- (17.35,7.84) -- (17.8,7.82);
\draw[red!70!black, thick] (15.55,7.6) -- (16.0,7.9) -- (16.45,7.48) -- (16.9,7.82);
\foreach \x/\y in {15.55/7.6,16.0/7.9,16.45/7.48,16.9/7.82} \fill[red!75] (\x,\y) circle (1.5pt);
\node[lab] at (17.0,6.65) {quantiles $\hat{q}_{\tau}(x_t)$};

% the two inputs of every regressor token, shown on one annotated token: H(t) from the encoder (solid arrow) and the
% observed value x(t) at the same timestamp, which bypasses the encoder (dashed arrow, from the raw series of panel 1)
\node[ctx, minimum width=1.0cm, minimum height=0.8cm] (tok) at (6.75,7.46) {$\boldsymbol{H}(t)$\\[1pt]$x(t)$};
\draw[-{Stealth[length=1.6mm]}, semithick, gray!45!black] (H.east) -- (H.east -| tok.west);
\draw[decorate, decoration={brace, amplitude=3pt}, semithick, gray!45!black] (5.12,2.42) -- (5.12,0.72);
\draw[-{Stealth[length=1.6mm]}, semithick, gray!45!black, densely dashed]
     (5.27,1.57) -- (5.4,1.57) -- (5.4,6.86) -- (6.75,6.86) -- (tok.south);
\node[lab, anchor=west] at (7.33,8.1) {$\boldsymbol{H}(t)$: learned temporal representation from $\mathcal{E}$};
\node[lab, anchor=west] at (7.33,7.72) {$x(t)$: observed value at the same $t$, passed directly};
% \node[lab, anchor=west] at (7.33,7.34) {target query tokens: $x(t)$ unknown ({\color{red!70!black}\textbf{?}})};

% legend, on two lines
\node[ctx, minimum width=0.45cm, minimum height=0.3cm] at (7.45,0.85) {};
\node[lab, anchor=west] at (7.75,0.85) {observed target token $(\boldsymbol{H}(t), x(t))$};
\node[qry, minimum width=0.45cm, minimum height=0.3cm] at (12.45,0.85) {};
\node[lab, anchor=west] at (12.75,0.85) {target query token $(\boldsymbol{H}(t), ?)$};
\node[cov, minimum width=0.45cm, minimum height=0.3cm] at (7.45,0.35) {};
\node[lab, anchor=west] at (7.75,0.35) {covariate token $(\boldsymbol{H}_{\mathrm{c}_{\six{k}}}(t), x_{\mathrm{c}_{\six{k}}}(t))$, observed on the horizon too};

\end{tikzpicture}%
}
\caption{Overview of \texttt{TS-ICL} v2: \textbf{(1)} channel-independent encoder $\mathcal{E}$; \textbf{(2)} in-context regressor $\mathcal{R}$ over a set of tokens, one per channel and timestamp.}
\label{fig:TS-ICL-archi}
\end{figure}

\texttt{TS-ICL} v2 retains the time-indexed encoder--regressor formulation of v1, while simplifying channel processing: each channel is encoded independently, and all temporal and cross-variate interactions are handled by the in-context regressor. An overview is provided in \cref{fig:TS-ICL-archi}.

\paragraph{Problem setting.}
Following \texttt{TS-ICL}, let $\boldsymbol{x} = (x(t))_{t \in \mathcal{T}}$ denote the time series of interest, or target series, defined over a (possibly irregular) set of timestamps $\mathcal{T}$.
The timestamps of the target series are partitioned into two disjoint subsets: (i) the context timestamps $\mathcal{T}^{\mathrm{ctxt}}$, at which observations are available, and (ii) the target timestamps $\mathcal{T}^{\mathrm{tgt}}$, at which values are to be predicted.
Accordingly, $\boldsymbol{x}^{\mathrm{ctxt}}$ and $\boldsymbol{x}^{\mathrm{tgt}}$ respectively denote the observed context and the target values.
Additionally, an optional set of $C-1$ exogenous covariates is considered:
\[
\boldsymbol{X}^{\mathrm{covar}} = \left\{ \boldsymbol{x}_{\mathrm{c}_k} = (x_{\mathrm{c}_k}(t))_{t \in \mathcal{T}_{\mathrm{c}_k}} \right\}_{k=1}^{C-1},
\]
where each covariate is observed over its own set of timestamps $\mathcal{T}_{\mathrm{c}_k} \subseteq \mathcal{T}$: the context only (\eg the look-back window in forecasting), both the context and the target timestamps (\eg look-back and horizon windows), or a sparse subset.
Throughout, quantities without index refer to the target series, and quantities with index $\mathrm{c}_k$ to the $k$-th covariate.
The objective, common to forecasting and imputation, is to infer the target values conditioned on the observed context and, when available, the covariates:
\[
p\!\left(\boldsymbol{x}^{\mathrm{tgt}} \mid \boldsymbol{x}^{\mathrm{ctxt}}, \boldsymbol{X}^{\mathrm{covar}}\right),
\]
where the target timestamps lie after the context (forecasting) or inside it (imputation).

\subsection{Overview}
\label{sec:archi-overview}
The key idea of \texttt{TS-ICL} is unchanged: time series prediction is reformulated as an in-context regression problem over learned temporal representations.
\texttt{TS-ICL} v2 implements it in two stages (\cref{fig:TS-ICL-archi}):
\begin{enumerate*}[(i)]
\item a time series encoder $\mathcal{E}$, shared by all channels, turns each channel into a continuous representation that can be queried at any timestamp; and
\item an in-context regressor $\mathcal{R}$ operates on a table of tokens, one per channel and timestamp, and predicts the distribution of the target series at the target timestamps.
\end{enumerate*}
The two stages communicate through one representation per channel and per timestamp, and all target timestamps are predicted in a single forward pass.

\paragraph{(i) Channel-independent time series encoder $\mathcal{E}$.}
% v1: encoder + channel mixer (cross-attention of the target on the covariates) -> v2: no mixer.
Each channel, the target series or a covariate, is encoded independently with the same weights.
The encoder follows a Perceiver design~\citep{jaegle2021perceiver,serrano2024aroma}: a fixed set of $M$ learnable tokens $\boldsymbol{T}$ cross-attends to the observed timestamp--value pairs of the channel, followed by $L_{\mathcal{E}}$ self-attention layers.
This compresses an arbitrary number of possibly irregular observations into a compact latent sequence:
\begin{equation*}
(\boldsymbol{x}^{\mathrm{ctxt}}, \mathcal{T}^{\mathrm{ctxt}}) \xrightarrow{\mathcal{E}} \boldsymbol{Z} \in \mathbb{R}^{M \times d},
\qquad
(\boldsymbol{x}_{\mathrm{c}_k}, \mathcal{T}_{\mathrm{c}_k}) \xrightarrow{\mathcal{E}} \boldsymbol{Z}_{\mathrm{c}_k} \in \mathbb{R}^{M \times d}.
\end{equation*}
Any timestamp $t \in \mathcal{T}$ is then decoded from the latents of a channel, in the spirit of neural fields for time series~\citep{naour2023time}: $t$ is embedded with a frequency-based positional encoding $\gamma(t)$~\citep{mildenhall2021nerf}, which cross-attends to the latents and provides a local and global context-aware representation of this timestamp:
\begin{equation*}
(t, \boldsymbol{Z}) \longmapsto \boldsymbol{H}(t) \in \mathbb{R}^{d},
\qquad
(t, \boldsymbol{Z}_{\mathrm{c}_k}) \longmapsto \boldsymbol{H}_{\mathrm{c}_k}(t) \in \mathbb{R}^{d}.
\end{equation*}
Since decoding is continuous in $t$, the same latent representations can be queried at arbitrary timestamps, supporting both forecasting and imputation without requiring missing observations to be explicitly filled in.

\paragraph{(ii) In-context learning regressor $\mathcal{R}$ with time and variate attention.}
% v1: regressor attends over time; covariates injected by cross-attention. v2: every block alternates attention
% along time (in-context learning over the context timestamps) and across variates, up to the output head.
Given these representations, prediction is formulated as an in-context regression problem~\citep{garg2022what,vanoswald2023transformers}.
The regressor operates on a table of tokens, with one row per channel and one column per timestamp of $\mathcal{T}^{\mathrm{ctxt}} \cup \mathcal{T}^{\mathrm{tgt}}$, as tabular in-context learners do with samples and features~\citep{hollmann2025accurate,qu2026tabiclv2}.
Each token embeds the representation of its channel at its timestamp together with the observed value, \ie $(\boldsymbol{H}(t), x(t))$ for the target series and $(\boldsymbol{H}_{\mathrm{c}_k}(t), x_{\mathrm{c}_k}(t))$ for the $k$-th covariate.
At the target timestamps, the value of the target series is unknown and its token carries $\boldsymbol{H}(t)$ only, while covariates observed on the horizon keep their values.
% TODO check: unobserved covariate values (sparse availability) are embedded as the target queries (representation only).
The observed context is represented as a training set:
\[
\mathcal{D}_{\mathrm{train}} = \left\{ \left(\boldsymbol{H}(t), x(t)\right), \left(\boldsymbol{H}_{\mathrm{c}_k}(t), x_{\mathrm{c}_k}(t)\right)_{k=1}^{C-1} \right\}_{t \in \mathcal{T}^{\mathrm{ctxt}}},
\]
and the target timestamps are the queries.
Each of the $L_{\mathcal{R}}$ blocks of the regressor alternates two attention operations, kept up to the output head:
\begin{enumerate*}[(i)]
\item \textit{time attention}, within each row, where context tokens attend to the context tokens of the same channel and query tokens attend to the context only, never to each other, with rotary position embeddings~\citep{su2024roformer} encoding relative positions in time; and
\item \textit{variate attention}, within each column, where the tokens of the target series and of the covariates at the same timestamp exchange information.
\end{enumerate*}
Unlike v1, which uses a dedicated channel mixer to inject covariate information before regression, v2 performs cross-variate attention within every regressor block. Covariates can therefore interact directly with the target representation at every layer and timestamp, without requiring a fixed observation pattern: they may be available only in the context, throughout both context and horizon, or at sparse timestamps.
A quantile head reads the tokens of the target series at the target timestamps and outputs a dense set of quantile estimates of the target distribution, trained using a smoothed pinball loss~\citep{steinwart2011estimating}:
\begin{equation*}
\left(\boldsymbol{H}(t), \left(\boldsymbol{H}_{\mathrm{c}_k}(t), x_{\mathrm{c}_k}(t)\right)_{k}\right)_{t \in \mathcal{T}^{\mathrm{tgt}}} \xrightarrow{\mathcal{R}} p\!\left(\boldsymbol{x}^{\mathrm{tgt}} \mid \boldsymbol{H}(\mathcal{T}^{\mathrm{tgt}}), \boldsymbol{X}^{\mathrm{covar}}, \mathcal{D}_{\mathrm{train}}\right).
\end{equation*}

\paragraph{Time-aware rotary embeddings.} The rotary embeddings used in temporal attention are adapted to irregular timestamps. Rather than rotating queries and keys according to integer token indices, rotation angles are computed directly from the timestamps, rescaled to the length of the time grid. Consequently, the relative positional encoding between two tokens reflects their actual time lag $t-t'$, rather than their distance in the token sequence. This allows temporal attention to account for irregular sampling patterns and non-uniform gaps between observations.

Together, the two stages unify continuous-time representation learning and in-context regression, enabling \texttt{TS-ICL} v2 to perform forecasting and imputation over irregularly timestamped observations, with a variable number of covariates and flexible observation patterns.
\section{Synthetic Prior}
\label{sec:prior-training}

Following tabular foundation models~\citep{hollmann2022tabpfn,hollmann2025accurate,qu2026tabiclv2} and recent TSFMs~\citep{Chronosv1,ansari2024chronos2,petralia2026timestral,meyer2026t0}, \texttt{TS-ICL} v2 is trained predominantly on synthetic data.
Its training prior is designed to capture both the diversity of temporal structures and the diversity of dependencies between time series.
It combines a rich univariate prior (\cref{sec:prior-univariate}) with a new causal covariate generator (\cref{sec:prior-dag}).

\subsection{Univariate prior}
\label{sec:prior-univariate}

Following the approach of \texttt{TempoPFN}~\citep{moroshan2025tempopfn}, the univariate prior combines a broad range of generative families.
Rather than relying on individual generators alone, it builds complex temporal structures through composition and augmentation.
The resulting synthetic corpus is complemented with curated real data.

\begin{figure}[h!]
\centering
\resizebox{\linewidth}{!}{\input{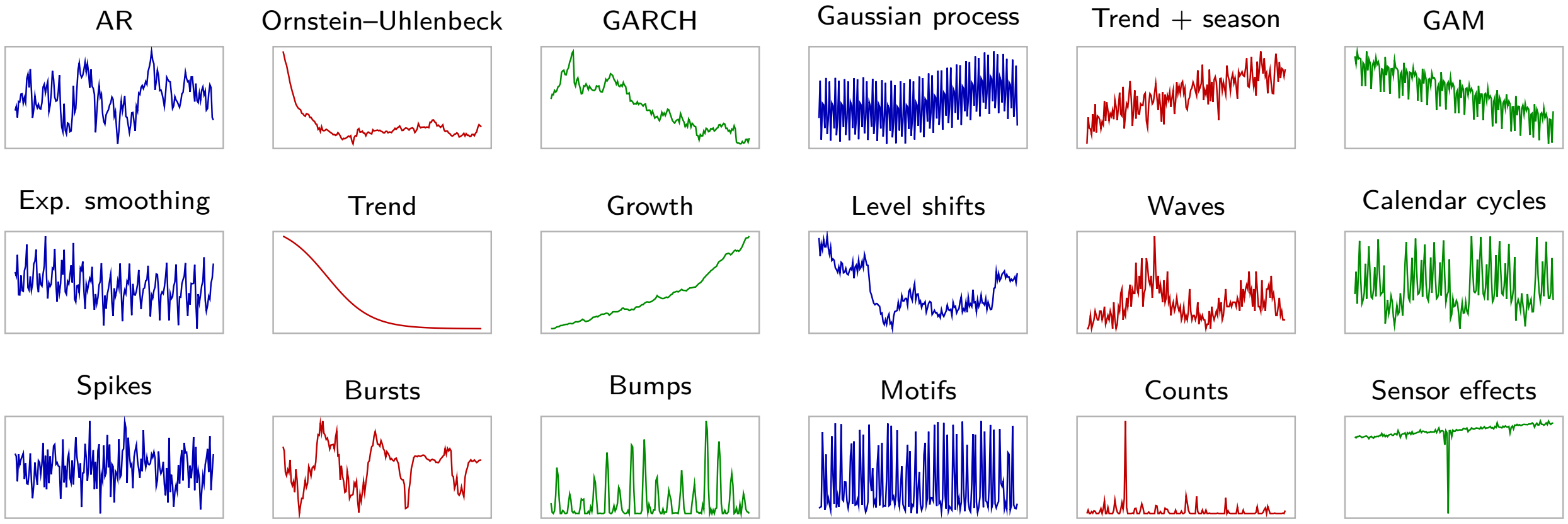}}
\caption{Examples of univariate series sampled from the synthetic prior of \texttt{TS-ICL} v2 (min--max normalized).}
\label{fig:prior-univariate}
\end{figure}

\paragraph{(a) Generative families.}
The prior covers six families of temporal structures commonly encountered in real-world time series (\cref{fig:prior-univariate}):
\begin{enumerate*}[(i)]
\item \textit{stochastic processes}: autoregressive, Ornstein--Uhlenbeck and GARCH processes, and Gaussian processes with composed kernels~\citep{Chronosv1};
\item \textit{trends and regimes}: trends, growth curves, level shifts and exponential smoothing dynamics;
\item \textit{seasonality}: periodic waves and calendar cycles (daily $\times$ weekly patterns, tides);
\item \textit{events}: spikes, bursts, bumps and recurring motifs;
\item \textit{counts and intermittent demand}; and
\item \textit{sensor and recording effects}: quantization and saturation.
\end{enumerate*}

\begin{figure}[t]
\centering
\resizebox{\linewidth}{!}{\input{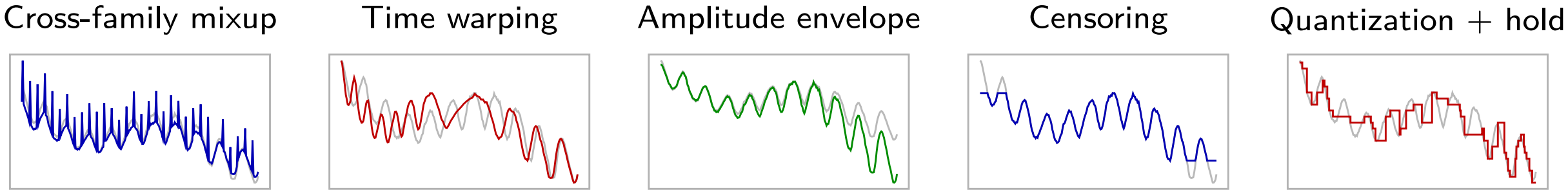}}
\caption{Examples of composition and augmentation applied to the same synthetic time series (gray): cross-family mixup, time warping, amplitude modulation, censoring, and quantization with sample-and-hold.}
\label{fig:prior-mixer}
\end{figure}

\paragraph{(b) Composition and augmentation.}
To capture the coexistence of multiple temporal structures within real-world series, synthetic samples are generated through four steps, with examples of the resulting transformations shown in \cref{fig:prior-mixer}:
\begin{enumerate*}[(i)]
\item \textit{structural sampling}: a generative family, a sampling frequency and a series length are drawn, with frequencies conditioned on the family and seasonal periods aligned with the corresponding calendar;
\item \textit{composition}: components are combined additively or multiplicatively within families, while normalized mixup~\citep{Chronosv1} combines series across families;
\item \textit{augmentation}: smooth time warping, time-varying amplitude envelopes and censoring at detection or saturation limits;
\item \textit{recording effects}: quantization, sample-and-hold and conversion to counts, followed by filtering of degenerate samples.
\end{enumerate*}
Family proportions, sampling frequencies and series lengths are calibrated to reflect the diversity of real-world time series.

\paragraph{(c) Real data.}
The synthetic corpus is complemented with curated public time series, strictly disjoint from the forecasting and imputation benchmarks used for evaluation.

\subsection{Causal covariate generator}
\label{sec:prior-dag}

\begin{figure}[h!]
\centering
% Left: an illustrative sampled DAG (roots from the univariate prior, mechanisms on edges, visible nodes = target and
% covariates, one irrelevant covariate). Right: the corresponding series (generated/dag_series.tex).
\begin{minipage}[c]{0.38\linewidth}\centering
\resizebox{\linewidth}{!}{%
\begin{tikzpicture}[
    font=\sffamily\footnotesize,
    root/.style={draw, circle, minimum size=0.95cm, inner sep=0pt, fill=gray!12, align=center, font=\sffamily\scriptsize},
    vis/.style={draw, circle, minimum size=0.95cm, inner sep=0pt, double, align=center},
    edge/.style={-{Stealth[length=2mm]}, thick},
    mech/.style={font=\sffamily\tiny, fill=white, inner sep=1pt},
]
\node[root] (r1) at (0.6,3.4) {root\\cycle};
\node[root] (r2) at (2.8,3.4) {root\\AR};
\node[vis, fill=gray!20, draw=gray] (x3) at (4.6,3.4) {$x_3$};
\node[vis, fill=green!20, draw=green!50!black] (x1) at (0.4,1.7) {$x_1$};
\node[vis, fill=green!20, draw=green!50!black] (x2) at (2.6,1.7) {$x_2$};
\node[vis, fill=red!18, draw=red!70!black] (y) at (1.5,0.0) {$y$};
\draw[edge] (r1) -- node[mech] {linear, lag 6} (x1);
\draw[edge] (r1) -- node[mech, pos=0.4] {MLP} (x2);
\draw[edge] (r2) -- node[mech] {MLP} (x2);
\draw[edge] (x1) -- node[mech] {product} (y);
\draw[edge] (x2) -- node[mech] {product} (y);
\node[font=\sffamily\tiny, text=gray!70!black, align=center] at (4.6,2.45) {irrelevant\\(not connected)};
\node[font=\sffamily\tiny, align=left, anchor=west] at (3.0,0.3) {double circle: visible series\\red: target, green: covariates};
\end{tikzpicture}}
\end{minipage}\hfill
\begin{minipage}[c]{0.58\linewidth}\centering
\resizebox{\linewidth}{!}{\input{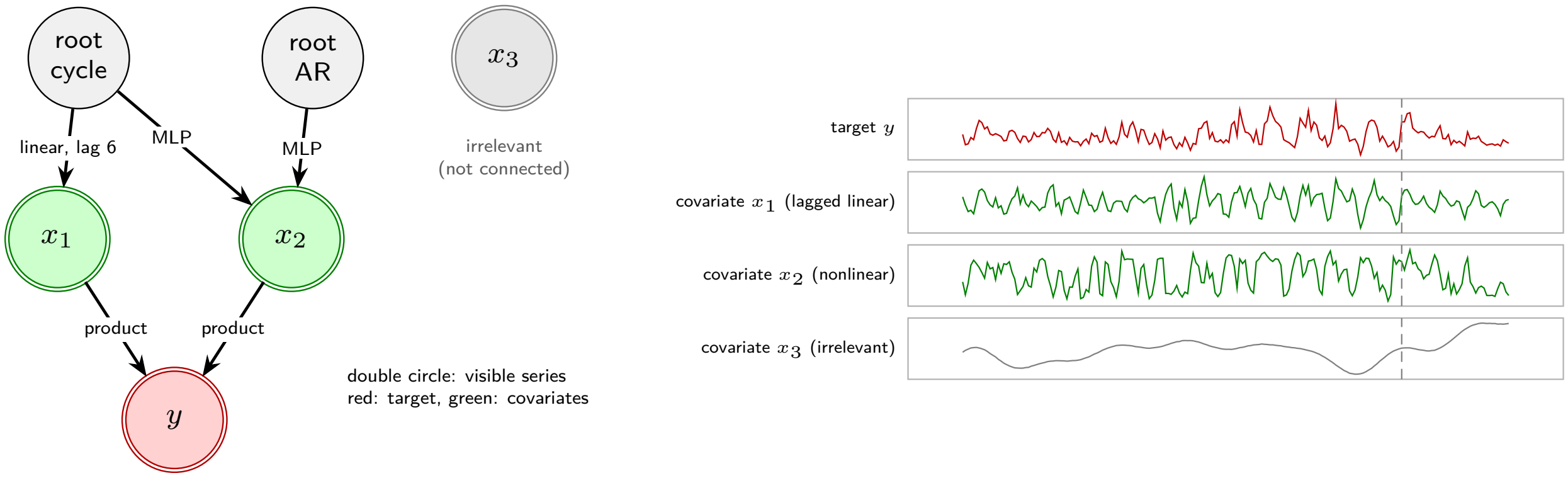}}
\end{minipage}
\caption{Causal covariate generator (illustrative draw): a sampled DAG (left) and the generated target and covariates (right).}
\label{fig:prior-dag}
\end{figure}

In real-world prediction tasks, the relevance of covariates and the nature of their dependencies with the target vary across tasks.
A covariate-aware foundation model must therefore infer not only how to exploit these dependencies, but also whether a covariate is informative in the first place.
To encourage this behavior, \texttt{TS-ICL} generates synthetic target--covariate structures from directed acyclic graphs (DAGs), with generative mechanisms inspired by structural causal models~\citep{peters2017elements,hollmann2022tabpfn}.
\texttt{TS-ICL} v2 introduces a new generator designed to diversify these dependencies while avoiding trivial shortcuts, such as covariates that are near-copies of the target (\cref{fig:prior-dag}).

\paragraph{Design principles.}
The generator follows three principles:
\begin{enumerate}[(i), leftmargin=*, itemsep=1pt, topsep=2pt]
\item \textit{Realistic root series.} Root nodes are sampled from the univariate prior of \cref{sec:prior-univariate}, grounding the generated multivariate structures in diverse temporal dynamics.
\item \textit{Diverse dependency mechanisms.} Dependencies are sampled from linear, lagged, nonlinear, multiplicative, regime-dependent and aggregated mechanisms. The target retains an independent noise component, preserving irreducible uncertainty even in the presence of highly informative covariates.
\item \textit{Variable relevance and availability.} Informative covariates are mixed with covariates disconnected from the target. Their observations may span the context only, both the context and the horizon, or a sparse subset of timestamps, reflecting the diversity of covariate availability in real-world applications.
\end{enumerate}

Beyond learning to exploit target--covariate dependencies, as in other covariate-aware TSFMs~\citep{ansari2024chronos2,petralia2026timestral}, this prior encourages the regressor to identify relevant covariates and disregard uninformative ones.
This behavior is assessed through controlled experiments in Appendix~\ref{app:fc-irrelevant}.

\paragraph{Training.}
The forecaster and the imputer share the architecture of \cref{sec:architecture} but are trained separately on their respective tasks.
Both follow a three-stage curriculum with increasing context lengths (2048, 4096 and \maxContext{} steps).
The training procedure and the main differences with \texttt{TS-ICL} v1 are detailed in Appendix~\ref{app:training}.
\section{Forecasting}
\label{sec:forecasting}

The zero-shot forecasting capabilities of \texttt{TS-ICL} v2 are evaluated along three dimensions: predictive accuracy, robustness to incomplete observations, and covariate-aware inference.
The main evaluation is conducted on \texttt{fev-bench}~\citep{shchur2025fev} (\cref{sec:forecasting-fev}), complemented by additional benchmarks and controlled experiments summarized in \cref{sec:forecasting-more} and detailed in Appendix~\ref{app:forecasting}.

\paragraph{Baselines.}
\texttt{TS-ICL} v2 is compared against leading zero-shot TSFMs of all sizes:
\texttt{Chronos-2}~\citep{ansari2024chronos2} and \texttt{Chronos-3} from 25M to 1.5B parameters~\citep{chronos3},
\texttt{TSFM-1} from 4M to 224M parameters~\citep{tsfmone},
\texttt{TiRex}~\citep{auer2025tirex} and \texttt{TiRex-2}~\citep{tirex2},
\texttt{Toto}~\citep{TOTO2025} and \texttt{Toto-2.0}~\citep{toto2},
\texttt{Timestral} from 5M to 209M parameters~\citep{petralia2026timestral},
\texttt{t0-alpha}, \texttt{t0-beta} and \texttt{t0-gamma}~\citep{meyer2026t0},
\texttt{TimesFM}~\citep{TimesFM,timesfm3},
\texttt{CI-proto}~\citep{ciproto},
\texttt{PathFM}~\citep{pathfm}, \texttt{Zitra-3.5}~\citep{zitra},
\texttt{Moirai-2.0}~\citep{liu2025moirai}, \texttt{FlowState}~\citep{graf2026flowstate}, \texttt{TimeH2O}~\citep{timeh2o2026}, \texttt{Simons}~\citep{simons2026}, \texttt{CITRAS-FM}~\citep{yamaguchi2026citrasfm},
and \texttt{TS-ICL} v1~\citep{lenaour2026tsicl}.
Ensembles, agentic methods and fine-tuned models are excluded.

\paragraph{Evaluation protocol.}
All benchmarks follow their official evaluation protocols.
A single \texttt{TS-ICL} v2 checkpoint is used across benchmarks, with a maximum context length of \maxContext{} steps. Point forecasts are obtained from the median of the predicted distribution, without fine-tuning or ensembling.
Baseline results are taken from public leaderboards or reproduced using the official implementations.

% ---------------------------------------------------------------------------------------------------------------------
\subsection{fev-bench and robustness}
\label{sec:forecasting-fev}

\paragraph{Setting.}
\texttt{fev-bench} comprises 100 forecasting tasks spanning diverse domains, sampling frequencies and prediction horizons: 58 without dynamic covariates, 12 with past-observed covariates only, and 30 with known-future covariates, 12 of which also include past-observed ones.
Each model uses the covariate types it supports; \texttt{TS-ICL} v2 uses both.
Performance is measured using the scaled quantile loss (SQL) and the MASE, reported as skill scores \wrt \texttt{Seasonal Naive} based on the geometric mean of task-level relative errors.

\begin{figure}[h!]
\centering
% Data: public fev-bench results (data/fev_bench_results) + TS-ICL v2 (PRELIMINARY until the final checkpoint);
% regenerate with: scripts/make_figures.py fev_pareto
\input{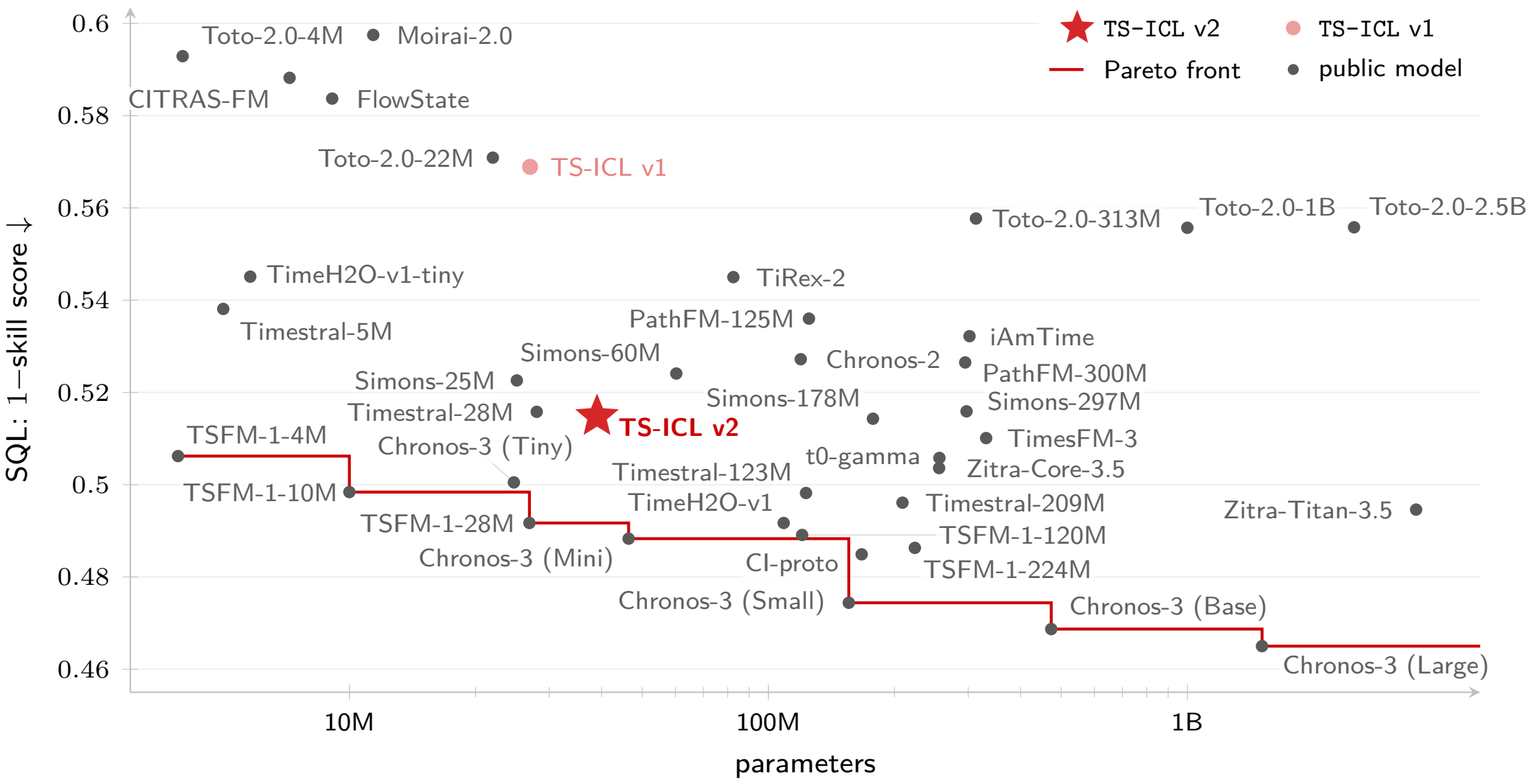}
\caption{SQL on \texttt{fev-bench}: forecast error (one minus the SQL skill score, lower is better) against parameter count. Solid curve: Pareto front. Open-weight models, latest version of each family and \texttt{Chronos-2}.}
\label{fig:fev-pareto-sql}
\end{figure}

\paragraph{Zero-shot forecasting accuracy.}
\texttt{TS-ICL} v2 achieves strong forecasting performance, with SQL and MASE skill scores of \fevSQL{} and \fevMASE{}, respectively.
It substantially improves over \texttt{TS-ICL} v1, reducing the aggregate SQL by \gainOverVoneFev{}, and remains competitive with recent forecasting foundation models (\cref{fig:fev-pareto-sql}; MASE results in \cref{tab:fc-benchmarks}).

\begin{figure}[h!]
\centering
% generated by scripts/make_model_figures.py epf (current forecaster checkpoint; numbers in the caption from its output)
\begin{tikzpicture}[font=\sffamily\scriptsize, every node/.style={anchor=west, inner sep=1pt}]
\draw[gray!70!black, thin] (0,0) -- (0.45,0); \node (a) at (0.52,0) {context};
\draw[black, densely dotted, semithick] ([xshift=0.55cm]a.east) -- ++(0.45,0) coordinate (b0); \node (b) at ([xshift=0.07cm]b0) {ground truth};
\fill[red!18] ([xshift=0.55cm, yshift=-0.08cm]b.east) rectangle ++(0.45,0.16);
\draw[red!80!black, thick] ([xshift=0.55cm]b.east) -- ++(0.45,0) coordinate (c0); \node (c) at ([xshift=0.07cm]c0) {TS-ICL v2 with covariates (median, 10--90\%)};
\draw[blue!60!black, densely dashed, semithick] ([xshift=0.55cm]c.east) -- ++(0.45,0) coordinate (d0); \node at ([xshift=0.07cm]d0) {TS-ICL v2 without covariates};
\end{tikzpicture}\\[3pt]
\resizebox{\linewidth}{!}{\input{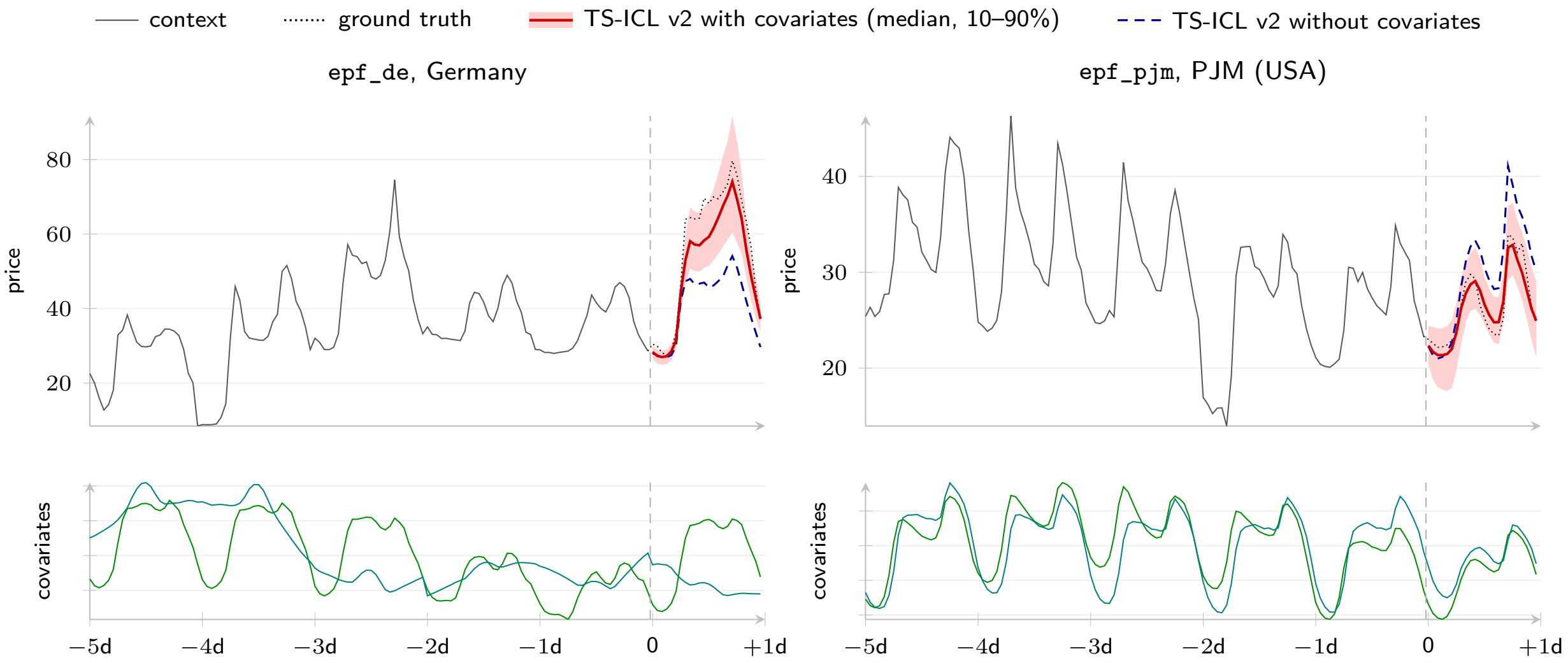}}
\caption{Day-ahead electricity price forecasts on two \texttt{fev-bench} tasks, \texttt{epf\_de} (left) and \texttt{epf\_pjm} (right), with load and generation forecasts as known covariates (bottom, standardized).}
\label{fig:fev-covariate-forecasts}
\end{figure}

\begin{figure}[h!]
\centering
% generated by scripts/make_model_figures.py retail (current forecaster checkpoint); data in data/fev_retail
\begin{tikzpicture}[font=\sffamily\scriptsize, every node/.style={anchor=west, inner sep=1pt}]
\draw[gray!70!black, thin] (0,0) -- (0.45,0); \node (a) at (0.52,0) {context};
\draw[black, densely dotted, semithick] ([xshift=0.55cm]a.east) -- ++(0.45,0) coordinate (b0); \node (b) at ([xshift=0.07cm]b0) {ground truth};
\fill[red!18] ([xshift=0.55cm, yshift=-0.08cm]b.east) rectangle ++(0.45,0.16);
\draw[red!80!black, thick] ([xshift=0.55cm]b.east) -- ++(0.45,0) coordinate (c0); \node (c) at ([xshift=0.07cm]c0) {TS-ICL v2 with covariates (median, 10--90\%)};
\draw[blue!60!black, densely dashed, semithick] ([xshift=0.55cm]c.east) -- ++(0.45,0) coordinate (d0); \node at ([xshift=0.07cm]d0) {TS-ICL v2 without covariates};
\end{tikzpicture}\\[3pt]
% generated by scripts/make_model_figures.py -- do not edit by hand
\begin{tikzpicture}
\begin{groupplot}[group style={group size=2 by 2, horizontal sep=1.7cm, vertical sep=0.62cm}, width=6.6cm, scale only axis, ymajorgrids, grid style={gray!12}, axis lines=left, axis line style={gray!50}, tick style={gray!50}, tick label style={font=\sffamily\scriptsize}, label style={font=\sffamily\scriptsize}, title style={font=\sffamily\footnotesize}, scaled y ticks=false, y tick label style={/pgf/number format/fixed}]
\nextgroupplot[height=3.4cm, xmin=-56.5, xmax=47.5, xtick=\empty, title={\texttt{rossmann\_1D}, store 974}, ylabel={sales ($\times 10^3$)}]
\addplot[fill=red!18, draw=none] coordinates {(0,0.35) (1,16.38) (2,15.54) (3,14.93) (4,14.28) (5,14.21) (6,11.26) (7,0.494) (8,13.08) (9,12.81) (10,12.46) (11,12.01) (12,12.43) (13,11.38) (14,0.561) (15,16.38) (16,15.65) (17,14.98) (18,14.33) (19,14.2) (20,11.46) (21,0.515) (22,13.09) (23,12.99) (24,12.46) (25,12.05) (26,12.44) (27,11.51) (28,0.471) (29,16.89) (30,15.98) (31,15.43) (32,14.68) (33,14.56) (34,11.83) (35,0.479) (36,13.33) (37,13.07) (38,12.49) (39,12.14) (40,12.72) (41,11.83) (42,0.535) (43,16.61) (44,15.76) (45,15.01) (46,14.36) (47,14.42) (47,12) (46,11.69) (45,12.07) (44,13.13) (43,14.24) (42,0) (41,8.748) (40,9.904) (39,9.552) (38,9.87) (37,10.18) (36,10.78) (35,0) (34,8.708) (33,12.06) (32,11.78) (31,12.36) (30,13.34) (29,14.42) (28,0) (27,8.704) (26,9.673) (25,9.548) (24,9.797) (23,10.15) (22,10.78) (21,0) (20,8.719) (19,11.99) (18,11.79) (17,12.27) (16,13.31) (15,14.27) (14,0) (13,8.82) (12,9.762) (11,9.637) (10,9.873) (9,10.06) (8,10.78) (7,0) (6,8.837) (5,12.36) (4,12.19) (3,12.57) (2,13.52) (1,14.59) (0,0)} -- cycle;
\addplot[gray!70!black, thin] coordinates {(-56,0) (-55,12.06) (-54,10.44) (-53,10.38) (-52,11.2) (-51,10.34) (-50,9.408) (-49,0) (-48,15.12) (-47,14.25) (-46,14.96) (-45,16.8) (-44,0) (-43,13.87) (-42,0) (-41,15.41) (-40,13.53) (-39,12.77) (-38,12.24) (-37,12.87) (-36,10.72) (-35,0) (-34,12.03) (-33,10.44) (-32,12.62) (-31,0) (-30,12.18) (-29,9.946) (-28,0) (-27,16.13) (-26,14.15) (-25,13) (-24,13.02) (-23,12.98) (-22,10.03) (-21,0) (-20,0) (-19,13.2) (-18,11.88) (-17,11.17) (-16,12.54) (-15,10.33) (-14,0) (-13,16.05) (-12,14.33) (-11,13.59) (-10,0) (-9,13.95) (-8,9.491) (-7,0) (-6,12.2) (-5,12.59) (-4,11.72) (-3,10.26) (-2,10.09) (-1,9.632)};
\addplot[black, thin, densely dotted] coordinates {(-1,9.632) (0,0) (1,15.36) (2,15.62) (3,13.72) (4,12.37) (5,13.03) (6,9.902) (7,0) (8,11.68) (9,11.48) (10,10.29) (11,10.56) (12,10.49) (13,10.1) (14,0) (15,17.41) (16,18.81) (17,12.99) (18,12.9) (19,12.39) (20,8.822) (21,0) (22,11.94) (23,10.43) (24,10.63) (25,10.91) (26,10.63) (27,9.968) (28,0) (29,15.96) (30,15.23) (31,13.66) (32,12.29) (33,11.14) (34,9.573) (35,0) (36,11.95) (37,11.3) (38,10.57) (39,11.31) (40,10.44) (41,9.831) (42,0) (43,15.76) (44,14.44) (45,14.01) (46,14.23) (47,14.83)};
\addplot[blue!60!black, densely dashed, semithick] coordinates {(0,0) (1,13.5) (2,12.94) (3,12.21) (4,11.12) (5,11.18) (6,9.888) (7,0.15) (8,13.77) (9,12.05) (10,12) (11,10.57) (12,10.96) (13,10.12) (14,0.176) (15,14.4) (16,13.21) (17,12.59) (18,11.57) (19,11.18) (20,10.26) (21,0.227) (22,13.52) (23,12.1) (24,12.07) (25,11.32) (26,11.2) (27,10.15) (28,0.199) (29,14.24) (30,13) (31,12.44) (32,11.57) (33,11.25) (34,10.31) (35,0.265) (36,14) (37,12.47) (38,12.27) (39,11.32) (40,11.58) (41,10.26) (42,0.259) (43,14.29) (44,13.24) (45,13.23) (46,12.25) (47,11.74)};
\addplot[red!80!black, thick] coordinates {(0,0) (1,15.35) (2,14.41) (3,13.53) (4,13.03) (5,13.08) (6,9.846) (7,0) (8,11.76) (9,11.18) (10,10.9) (11,10.61) (12,10.89) (13,9.893) (14,0) (15,15.17) (16,14.35) (17,13.39) (18,12.75) (19,12.83) (20,9.849) (21,0) (22,11.77) (23,11.36) (24,10.88) (25,10.59) (26,10.86) (27,9.854) (28,0) (29,15.47) (30,14.51) (31,13.67) (32,12.89) (33,13.01) (34,9.907) (35,0) (36,11.85) (37,11.38) (38,10.95) (39,10.64) (40,11.12) (41,10.01) (42,0) (43,15.26) (44,14.31) (45,13.25) (46,12.68) (47,12.96)};
\draw[gray!60, densely dashed] (axis cs:-0.5,\pgfkeysvalueof{/pgfplots/ymin}) -- (axis cs:-0.5,\pgfkeysvalueof{/pgfplots/ymax});
\nextgroupplot[height=3.4cm, xmin=-24.5, xmax=7.5, xtick=\empty, title={\texttt{rohlik\_sales\_1W}, radish, Prague}, ylabel={sales ($\times 10^3$)}]
\addplot[fill=red!18, draw=none] coordinates {(0,3.586) (1,3.961) (2,10.07) (3,4.29) (4,4.582) (5,19.38) (6,5.051) (7,5.275) (7,2.663) (6,2.491) (5,8.492) (4,2.41) (3,2.631) (2,5.665) (1,2.239) (0,2.481)} -- cycle;
\addplot[gray!70!black, thin] coordinates {(-24,4.19) (-23,9.434) (-22,4.744) (-21,4.237) (-20,8.98) (-19,3.485) (-18,3.413) (-17,2.517) (-16,3.699) (-15,3.618) (-14,3.625) (-13,3.767) (-12,3.593) (-11,3.377) (-10,6.702) (-9,3.342) (-8,3.252) (-7,3.437) (-6,3.258) (-5,0.7244) (-4,0) (-3,0.4702) (-2,3.1) (-1,2.931)};
\addplot[black, thin, densely dotted] coordinates {(-1,2.931) (0,2.824) (1,2.651) (2,7.592) (3,3.733) (4,4.299) (5,16.73) (6,4.04) (7,4.118)};
\addplot[blue!60!black, densely dashed, semithick] coordinates {(0,2.981) (1,3.075) (2,3.329) (3,3.293) (4,3.345) (5,3.629) (6,3.647) (7,3.86)};
\addplot[red!80!black, thick] coordinates {(0,2.982) (1,2.994) (2,7.647) (3,3.363) (4,3.298) (5,13.01) (6,3.555) (7,3.748)};
\draw[gray!60, densely dashed] (axis cs:-0.5,\pgfkeysvalueof{/pgfplots/ymin}) -- (axis cs:-0.5,\pgfkeysvalueof{/pgfplots/ymax});
\nextgroupplot[height=1.5cm, xmin=-56.5, xmax=47.5, xtick={-56,-28,0,28}, xticklabels={$-56$d,$-28$d,0,$+28$d}, ylabel={covariate}, yticklabels={}, ymin=0]
\addplot[ybar, bar width=1.6pt, fill=green!55!black, draw=none] coordinates {(-56,0) (-55,0) (-54,0) (-53,0) (-52,0) (-51,0) (-50,0) (-49,0) (-48,1) (-47,1) (-46,1) (-45,1) (-44,1) (-43,0) (-42,0) (-41,1) (-40,1) (-39,1) (-38,1) (-37,1) (-36,0) (-35,0) (-34,0) (-33,0) (-32,0) (-31,0) (-30,0) (-29,0) (-28,0) (-27,1) (-26,1) (-25,1) (-24,1) (-23,1) (-22,0) (-21,0) (-20,0) (-19,0) (-18,0) (-17,0) (-16,0) (-15,0) (-14,0) (-13,1) (-12,1) (-11,1) (-10,1) (-9,1) (-8,0) (-7,0) (-6,0) (-5,0) (-4,0) (-3,0) (-2,0) (-1,0) (0,0) (1,1) (2,1) (3,1) (4,1) (5,1) (6,0) (7,0) (8,0) (9,0) (10,0) (11,0) (12,0) (13,0) (14,0) (15,1) (16,1) (17,1) (18,1) (19,1) (20,0) (21,0) (22,0) (23,0) (24,0) (25,0) (26,0) (27,0) (28,0) (29,1) (30,1) (31,1) (32,1) (33,1) (34,0) (35,0) (36,0) (37,0) (38,0) (39,0) (40,0) (41,0) (42,0) (43,1) (44,1) (45,1) (46,1) (47,1)};
\node[font=\sffamily\tiny, text=gray!75!black, anchor=south west, inner sep=1pt] at (rel axis cs:0,1.02) {\textcolor{green!55!black}{\rule[0.2ex]{0.12cm}{0.9ex}}\,promotion (known on the horizon)};
\draw[gray!60, densely dashed] (axis cs:-0.5,\pgfkeysvalueof{/pgfplots/ymin}) -- (axis cs:-0.5,\pgfkeysvalueof{/pgfplots/ymax});
\nextgroupplot[height=1.5cm, xmin=-24.5, xmax=7.5, xtick={-24,-16,-8,0,8}, xticklabels={$-24$w,$-16$w,$-8$w,0,$+8$w}, ylabel={covariate}, yticklabels={}, ymin=0]
\addplot[ybar, bar width=1.6pt, fill=green!55!black, draw=none] coordinates {(-24,0) (-23,0.355) (-22,0) (-21,0) (-20,0.355) (-19,0) (-18,0) (-17,0) (-16,0) (-15,0) (-14,0) (-13,0) (-12,0) (-11,0) (-10,0.3832) (-9,0) (-8,0) (-7,0) (-6,0) (-5,0) (-4,0) (-3,0) (-2,0) (-1,0) (0,0) (1,0) (2,0.2798) (3,0) (4,0) (5,0.487) (6,0) (7,0)};
\node[font=\sffamily\tiny, text=gray!75!black, anchor=south west, inner sep=1pt] at (rel axis cs:0,1.02) {\textcolor{green!55!black}{\rule[0.2ex]{0.12cm}{0.9ex}}\,discount (known on the horizon)};
\draw[gray!60, densely dashed] (axis cs:-0.5,\pgfkeysvalueof{/pgfplots/ymin}) -- (axis cs:-0.5,\pgfkeysvalueof{/pgfplots/ymax});
\end{groupplot}
\end{tikzpicture}
\caption{Retail sales on \texttt{rossmann\_1D} (left) and \texttt{rohlik\_sales\_1W} (right), with promotions known in advance (bottom).}
\label{fig:fev-retail-forecasts}
\end{figure}
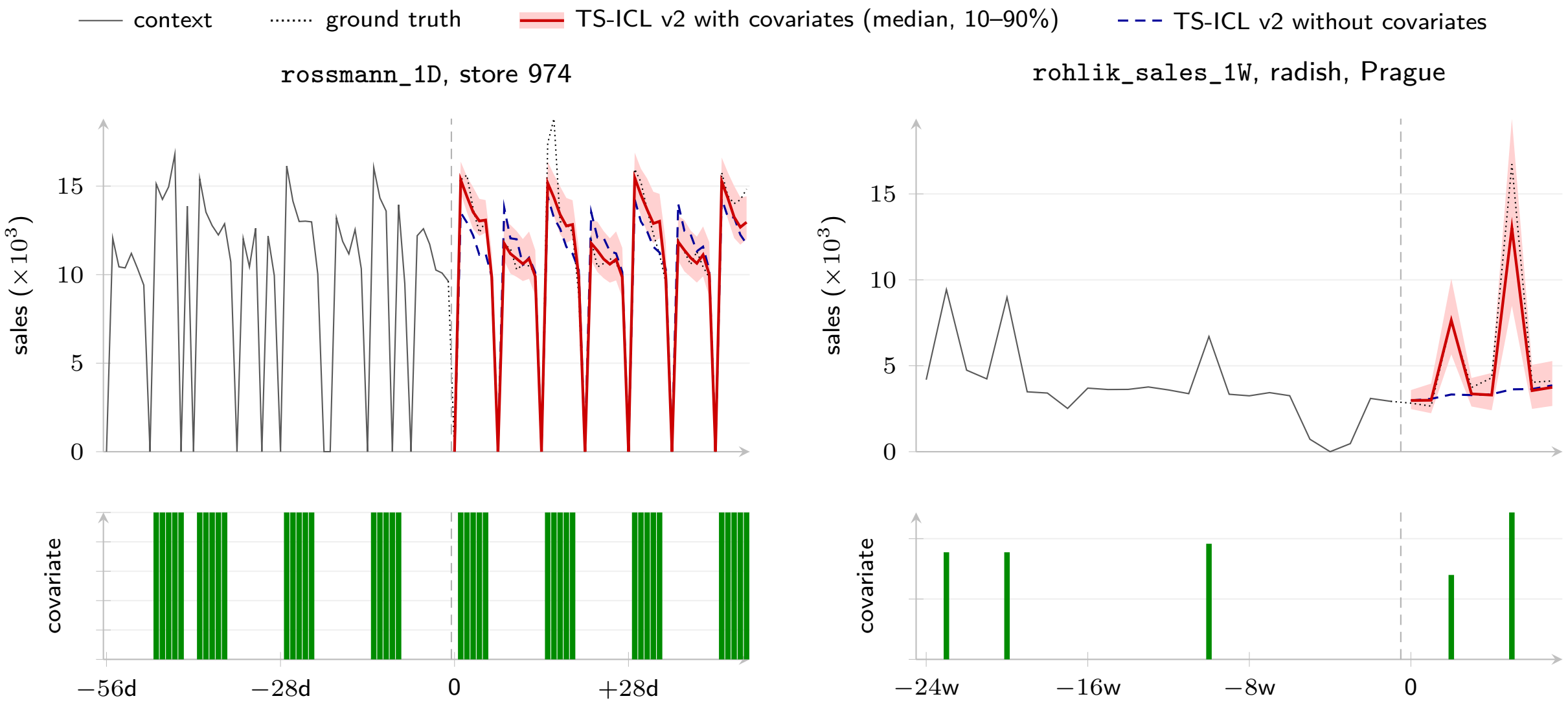

\begin{enumerate}[(i), leftmargin=0pt, labelsep=0.5em, itemindent=1.5em]
\item \textit{Univariate forecasting.}
On the 58 tasks without dynamic covariates, \texttt{TS-ICL} v2 reduces the SQL of v1 by \fc{fev-univariate-v1}\% and of \texttt{Chronos-2} by \fc{fev-univariate-chronos2}\%, and is within \fc{fev-univariate-timestral28m}\% and \fc{fev-univariate-timestral209m}\% of \texttt{Timestral-28M} and \texttt{-209M}.

\item \textit{Forecasting with covariates.}
On the 42 tasks with dynamic covariates, \texttt{TS-ICL} v2 handles both past-observed and known-future covariates with the same model.
The model adapts its forecasts to future covariate dynamics, as illustrated by electricity prices conditioned on load and generation forecasts (\cref{fig:fev-covariate-forecasts}) and retail sales conditioned on promotions (\cref{fig:fev-retail-forecasts}).
\end{enumerate}

A breakdown by covariate availability, sampling frequency and forecast horizon is provided in Appendix~\ref{app:fc-strengths}.

\paragraph{Robustness to missing observations.}
Following \texttt{TS-ICL} v1, robustness to missing observations is evaluated across all 100 tasks of fev-bench (\cref{tab:forecasting-with-missing}).
Between 30 and 90\% of the target observations are removed uniformly at random from each look-back window of 8192 steps, using identical masks across models and keeping numerical covariates fully observed.
All models receive the resulting incomplete inputs without prior imputation or additional textual conditioning.

\begin{table}[h!]
\centering
\caption{Zero-shot forecasting under increasing missingness in the look-back window on \texttt{fev-bench} (100 tasks, look-back of \maxContext{} steps): target values of the look-back window are removed at random, at the same positions for every model; covariates stay observed. Top: SQL skill score (higher is better). Bottom: relative increase of the geometric mean SQL over the complete look-back window (lower is better).}
\label{tab:forecasting-with-missing}
\scalebox{0.80}{
\begin{tabular}{lccccc}
\toprule
 & 0\% missing & 30\% missing & 50\% missing & 70\% missing & 90\% missing \\
\midrule
\multicolumn{6}{l}{\textit{SQL skill score} ($\uparrow$)} \\
\texttt{Chronos-2} & 0.467 & 0.395 & 0.348 & 0.290 & 0.054 \\
\texttt{t0-gamma} & 0.487 & 0.368 & 0.279 & 0.133 & $-$0.314 \\
\texttt{Timestral-209M} & \textbf{0.494} & \textbf{0.468} & 0.434 & 0.367 & 0.197 \\
\texttt{TS-ICL} v2 & 0.484 & 0.464 & \textbf{0.442} & \textbf{0.395} & \textbf{0.222} \\
\midrule
\multicolumn{6}{l}{\textit{Relative increase of the geometric mean SQL} ($\downarrow$)} \\
\texttt{Chronos-2} & -- & +13\% & +22\% & +33\% & +77\% \\
\texttt{t0-gamma} & -- & +23\% & +41\% & +71\% & +225\% \\
\texttt{Timestral-209M} & -- & +5\% & +12\% & +25\% & +59\% \\
\texttt{TS-ICL} v2 & -- & \textbf{+4\%} & \textbf{+8\%} & \textbf{+17\%} & \textbf{+51\%} \\
\bottomrule
\end{tabular}
}
\end{table}

\FloatBarrier

\texttt{TS-ICL} v2 is the most robust of the evaluated models and becomes the most accurate as observations become sparse.
With 50\% and 90\% of missing observations, its aggregate SQL increases by only 8\% and 51\%, against 12\% and 59\% for \texttt{Timestral-209M}, 22\% and 77\% for \texttt{Chronos-2}, and 41\% and 225\% for \texttt{t0-gamma}.
It achieves the highest SQL skill score from 50\% missingness onward.
With only 10\% of the target observations available, \texttt{TS-ICL} v2 retains a skill score of 0.222, against 0.197 for \texttt{Timestral-209M} and 0.054 for \texttt{Chronos-2}.

\paragraph{Robustness to irrelevant covariates.}
In controlled experiments on synthetic series, separate from \texttt{fev-bench} (Appendix~\ref{app:fc-irrelevant}), eight irrelevant covariates increase the error of \texttt{TS-ICL} v2 by only 14\%, against 69\% for \texttt{Chronos-2} and 11.7-fold for \texttt{Timestral-209M}; from two irrelevant covariates onward, \texttt{TS-ICL} v2 is the most accurate model, with a 6.0 times lower error than \texttt{Timestral-209M} at eight (\cref{fig:irrelevant-covariates}).
On real-world energy tasks with shifted decoys, its WQL increases by 2.5\%, against 97\% for v1, on par with \texttt{Chronos-2} and \texttt{t0-gamma} (\cref{tab:irrelevant-real}).

% ---------------------------------------------------------------------------------------------------------------------
\subsection{Additional forecasting results}
\label{sec:forecasting-more}

Appendix~\ref{app:forecasting} assesses accuracy, covariate-aware inference and robustness across a broader range of settings.

\begin{itemize}[leftmargin=*, itemsep=2pt, topsep=2pt]

\item \textbf{Generalization across benchmarks}
(Appendix~\ref{app:fc-benchmarks}).
\texttt{TS-ICL} v2 achieves CRPS skill scores of \timeCRPS{} on \texttt{TIME}~\citep{qiao2026sTIME} and \giftCRPS{} on \texttt{GIFT-Eval}~\citep{aksu2024gift}, and MASE skill scores of \fevMASE{}, \timeMASE{} and \giftMASE{} on \texttt{fev-bench}, \texttt{TIME} and \texttt{GIFT-Eval}, respectively.
It improves over \texttt{TS-ICL} v1 and is ahead of \texttt{Chronos-2}, but remains behind the most accurate recent models such as \texttt{Timestral} or \texttt{Chronos-3}.

\item \textbf{Strengths and limitations}
(Appendix~\ref{app:fc-strengths}).
Gains over \texttt{TS-ICL} v1 are largest on tasks with covariates and at sub-hourly frequency, while the remaining gaps concentrate on hourly series of \texttt{GIFT-Eval} and weekly to yearly series of \texttt{TIME}, with no specific effect of the forecast horizon.

\item \textbf{In-context learning of covariate dependencies (\cref{app:fc-dependencies}).}
In controlled experiments with known relations~\citep{berthelier2026simple}, \texttt{TS-ICL} v2 reduces the error of v1 by a factor of 9.5 and that of \texttt{Chronos-2} by a factor of 6.5.

\end{itemize}

\paragraph{Overall.}
\texttt{TS-ICL} v2 delivers strong zero-shot forecasting performance and substantially improves over v1.
Its robustness to missing observations and irrelevant covariates, together with its ability to infer nonlinear dependencies in context, makes it well suited to forecasting under complex and imperfect observation conditions.
\clearpage
% ---------------------------------------------------------------------------------------------------------------------
\section{Classification}
\label{sec:classification}

Beyond their predictive capabilities, TSFMs can provide general-purpose representations for downstream tasks~\citep{feofanov2025mantis,feofanov2026mantisv2,auer2025forecastingfeatures}.
This section investigates the classification potential of the representations learned by the \texttt{TS-ICL} v2 imputer, without task-specific training or fine-tuning of the network.
The evaluation addresses three aspects:
\begin{enumerate*}[(i)]
\item representation extraction from frozen TSFMs (\cref{sec:cls-representations});
\item classification accuracy and computational cost against state-of-the-art methods (\cref{sec:cls-sota}); and
\item the structure of the learned representations (\cref{sec:cls-tsne}).
\end{enumerate*}

% ---------------------------------------------------------------------------------------------------------------------
\subsection{Representations from frozen TSFMs}
\label{sec:cls-representations}

\subsubsection{Representation extraction and classification}
\label{sec:cls-method}

Three representation extraction strategies are evaluated across seven frozen TSFMs to investigate which layers and pooling operations yield the most informative features, which model provides the strongest representations, and whether random convolutions complement them.

\begin{figure}[H]
\centering
% How classification features are built from the frozen TS-ICL imputer (style of fig-architecture): the series is
% read once as an imputation task without missing values; only the hidden states of the context tokens are used.
% (a) last layer, (b) combined layers, (c) combined layers + random convolutions (the three families of the figure
% of the recipe). Hand-written TikZ (generated once by a small script, edit by hand).
\resizebox{0.9\linewidth}{!}{%
\begin{tikzpicture}[
    font=\sffamily\small,
    panel/.style={draw, dashed, rounded corners=3pt},
    title/.style={draw, thick, rounded corners=2pt, align=center, inner sep=3pt, font=\sffamily\bfseries\footnotesize},
    block/.style={draw, thick, rounded corners=2pt, align=center, inner sep=3pt, font=\sffamily\scriptsize},
    tok/.style={draw=red!70!black, fill=red!15, rounded corners=1.5pt, minimum width=0.46cm, minimum height=0.3cm, inner sep=0pt},
    sel/.style={tok, draw=blue!70!black, line width=1.1pt},
    off/.style={draw=gray!45, fill=gray!8, rounded corners=1.5pt, minimum width=0.46cm, minimum height=0.3cm, inner sep=0pt},
    lab/.style={font=\sffamily\scriptsize},
    arr/.style={-{Stealth[length=1.8mm]}, thick},
    fm/.style={draw=black!55, fill=blue!45, minimum width=0.2cm, minimum height=0.3cm, inner sep=0pt},
    fp/.style={draw=black!55, fill=orange!70, minimum width=0.2cm, minimum height=0.3cm, inner sep=0pt},
    fc/.style={draw=black!55, fill=violet!45, minimum width=0.2cm, minimum height=0.3cm, inner sep=0pt},
    fl/.style={draw=black!55, fill=red!35, minimum width=0.2cm, minimum height=0.3cm, inner sep=0pt},
]

% ---------------------------------------------------------------- (a) last layer
\draw[panel] (0.00,0) rectangle (6.30,8.75);
\node[title] at (3.15,8.35) {(a) last layer};
\draw[red!70!black, thick] (1.65,0.55) -- (2.25,0.85) -- (2.85,0.62) -- (3.45,0.95) -- (4.05,0.70) -- (4.65,0.90);
\foreach \x/\y in {1.65/0.55,2.25/0.85,2.85/0.62,3.45/0.95,4.05/0.70,4.65/0.90} \fill[red!75] (\x,\y) circle (1.6pt);
\node[lab, text=red!70!black, anchor=east] at (1.35,0.75) {series $x$};
\node[block, minimum width=3.9cm] (enc0) at (3.15,1.62) {frozen encoder $\mathcal{E}$};
\draw[arr] (3.15,1.15) -- (enc0.south);
\draw[dashed, gray, rounded corners=3pt] (1.30,2.25) rectangle (5.00,4.45);
\draw[arr] (enc0.north) -- (3.15,2.25);
\node[lab, anchor=east] at (1.28,2.55) {1};
\node[off] at (1.65,2.55) {};
\node[off] at (2.25,2.55) {};
\node[off] at (2.85,2.55) {};
\node[off] at (3.45,2.55) {};
\node[off] at (4.05,2.55) {};
\node[off] at (4.65,2.55) {};
\node[lab, anchor=east] at (1.28,3.00) {2};
\node[off] at (1.65,3.00) {};
\node[off] at (2.25,3.00) {};
\node[off] at (2.85,3.00) {};
\node[off] at (3.45,3.00) {};
\node[off] at (4.05,3.00) {};
\node[off] at (4.65,3.00) {};
\node[lab, anchor=east] at (1.28,3.45) {3};
\node[off] at (1.65,3.45) {};
\node[off] at (2.25,3.45) {};
\node[off] at (2.85,3.45) {};
\node[off] at (3.45,3.45) {};
\node[off] at (4.05,3.45) {};
\node[off] at (4.65,3.45) {};
\node[lab, anchor=east] at (1.28,4.15) {$L_{\mathcal{R}}$};
\node[tok] at (1.65,4.15) {};
\node[tok] at (2.25,4.15) {};
\node[tok] at (2.85,4.15) {};
\node[tok] at (3.45,4.15) {};
\node[tok] at (4.05,4.15) {};
\node[tok] at (4.65,4.15) {};
\node[lab] at (3.15,3.83) {$\vdots$};
\node[lab, anchor=east, rotate=90, font=\sffamily\tiny] at (0.50,3.95) {block of $\mathcal{R}$};
\node[block, minimum width=3.9cm] (pool0) at (3.15,5.05) {mean over time of the last layer};
\draw[arr] (3.15,4.45) -- (pool0.south);
\node[fl] at (2.45,5.95) {};
\node[fl] at (2.65,5.95) {};
\node[fl] at (2.85,5.95) {};
\node[fl] at (3.05,5.95) {};
\node[fl] at (3.25,5.95) {};
\node[fl] at (3.45,5.95) {};
\node[fl] at (3.65,5.95) {};
\node[fl] at (3.85,5.95) {};
\node[lab, anchor=west] at (4.05,5.95) {features};
\draw[arr] (pool0.north) -- (3.15,5.78);
\node[block, fill=gray!10, minimum width=2.6cm] (rg0) at (3.15,6.75) {\textbf{ridge classifier}};
\draw[arr] (3.15,6.12) -- (rg0.south);
\draw[arr] (rg0.north) -- (3.15,7.55) node[above, lab] {class $\hat{y}$};
% ---------------------------------------------------------------- (b) combined layers
\draw[panel] (6.60,0) rectangle (12.90,8.75);
\node[title] at (9.75,8.35) {(b) combined layers};
\draw[red!70!black, thick] (8.25,0.55) -- (8.85,0.85) -- (9.45,0.62) -- (10.05,0.95) -- (10.65,0.70) -- (11.25,0.90);
\foreach \x/\y in {8.25/0.55,8.85/0.85,9.45/0.62,10.05/0.95,10.65/0.70,11.25/0.90} \fill[red!75] (\x,\y) circle (1.6pt);
\node[lab, text=red!70!black, anchor=east] at (7.95,0.75) {series $x$};
\node[block, minimum width=3.9cm] (enc7) at (9.75,1.62) {frozen encoder $\mathcal{E}$};
\draw[arr] (9.75,1.15) -- (enc7.south);
\draw[dashed, gray, rounded corners=3pt] (7.90,2.25) rectangle (11.60,4.45);
\draw[arr] (enc7.north) -- (9.75,2.25);
\node[lab, anchor=east] at (7.88,2.55) {1};
\node[tok] at (8.25,2.55) {};
\node[tok] at (8.85,2.55) {};
\node[tok] at (9.45,2.55) {};
\node[tok] at (10.05,2.55) {};
\node[tok] at (10.65,2.55) {};
\node[tok] at (11.25,2.55) {};
\node[lab, anchor=east] at (7.88,3.00) {2};
\node[sel] at (8.25,3.00) {};
\node[sel] at (8.85,3.00) {};
\node[sel] at (9.45,3.00) {};
\node[sel] at (10.05,3.00) {};
\node[sel] at (10.65,3.00) {};
\node[sel] at (11.25,3.00) {};
\node[lab, anchor=east] at (7.88,3.45) {3};
\node[tok] at (8.25,3.45) {};
\node[tok] at (8.85,3.45) {};
\node[tok] at (9.45,3.45) {};
\node[tok] at (10.05,3.45) {};
\node[tok] at (10.65,3.45) {};
\node[tok] at (11.25,3.45) {};
\node[lab, anchor=east] at (7.88,4.15) {$L_{\mathcal{R}}$};
\node[sel] at (8.25,4.15) {};
\node[sel] at (8.85,4.15) {};
\node[sel] at (9.45,4.15) {};
\node[sel] at (10.05,4.15) {};
\node[sel] at (10.65,4.15) {};
\node[sel] at (11.25,4.15) {};
\node[lab] at (9.75,3.83) {$\vdots$};
\node[lab, anchor=east, rotate=90, font=\sffamily\tiny] at (7.10,3.95) {block of $\mathcal{R}$};
\draw[densely dashed, blue!60!black] (9.15,2.32) -- (9.15,4.38);
\draw[densely dashed, blue!60!black] (10.35,2.32) -- (10.35,4.38);
\node[block, minimum width=4.6cm] (pool7) at (9.75,5.05) {{\color{blue!70!black}means and segment means} at several depths\\{\color{orange!85!black}PPV and max} over time at every layer};
\draw[arr] (9.75,4.45) -- (pool7.south);
\node[fm] at (8.75,5.95) {};
\node[fm] at (8.95,5.95) {};
\node[fm] at (9.15,5.95) {};
\node[fm] at (9.35,5.95) {};
\node[fm] at (9.55,5.95) {};
\node[fp] at (9.75,5.95) {};
\node[fp] at (9.95,5.95) {};
\node[fp] at (10.15,5.95) {};
\node[fp] at (10.35,5.95) {};
\node[fp] at (10.55,5.95) {};
\node[fp] at (10.75,5.95) {};
\node[lab, anchor=west] at (10.95,5.95) {features};
\draw[arr] (pool7.north) -- (9.75,5.78);
\node[block, fill=gray!10, minimum width=2.6cm] (rg7) at (9.75,6.75) {\textbf{ridge classifier}};
\draw[arr] (9.75,6.12) -- (rg7.south);
\draw[arr] (rg7.north) -- (9.75,7.55) node[above, lab] {class $\hat{y}$};
% ---------------------------------------------------------------- (c) combined layers + random convolutions
\draw[panel] (13.20,0) rectangle (20.10,8.75);
\node[title] at (16.65,8.35) {(c) combined layers + random convolutions};
\draw[red!70!black, thick] (15.15,0.55) -- (15.75,0.85) -- (16.35,0.62) -- (16.95,0.95) -- (17.55,0.70) -- (18.15,0.90);
\foreach \x/\y in {15.15/0.55,15.75/0.85,16.35/0.62,16.95/0.95,17.55/0.70,18.15/0.90} \fill[red!75] (\x,\y) circle (1.6pt);
\node[lab, text=red!70!black, anchor=east] at (14.85,0.75) {series $x$};
\node[block, minimum width=2.7cm, minimum height=0.8cm] (tsb) at (15.05,2.0) {frozen \texttt{TS-ICL}\\combined layers (b)};
\node[block, minimum width=2.7cm, minimum height=0.8cm] (rcb) at (18.25,2.0) {random convolutions\\(\texttt{MiniRocket})};
\draw[arr] (15.80,1.15) -- (tsb.south);
\draw[arr] (17.50,1.15) -- (rcb.south);
\node[fm] at (14.25,3.05) {};
\node[fm] at (14.45,3.05) {};
\node[fm] at (14.65,3.05) {};
\node[fm] at (14.85,3.05) {};
\node[fp] at (15.05,3.05) {};
\node[fp] at (15.25,3.05) {};
\node[fp] at (15.45,3.05) {};
\node[fp] at (15.65,3.05) {};
\node[fp] at (15.85,3.05) {};
\node[fc] at (17.55,3.05) {};
\node[fc] at (17.75,3.05) {};
\node[fc] at (17.95,3.05) {};
\node[fc] at (18.15,3.05) {};
\node[fc] at (18.35,3.05) {};
\node[fc] at (18.55,3.05) {};
\node[fc] at (18.75,3.05) {};
\node[fc] at (18.95,3.05) {};
\draw[arr] (tsb.north) -- (15.05,2.88);
\draw[arr] (rcb.north) -- (18.25,2.88);
\node[lab] (k1) at (15.05,3.7) {kernel $K_{\texttt{TS-ICL}}$};
\node[lab] (k2) at (18.25,3.7) {kernel $K_{\mathrm{conv}}$};
\draw[arr] (15.05,3.22) -- (k1.south);
\draw[arr] (18.25,3.22) -- (k2.south);
\node[block, minimum width=3.2cm] (avg) at (16.65,4.6) {combination $\tfrac{1}{2}\,(K_{\texttt{TS-ICL}} + K_{\mathrm{conv}})$};
\draw[arr] (k1.north) -- (k1.north |- avg.south);
\draw[arr] (k2.north) -- (k2.north |- avg.south);
\node[block, minimum width=4.6cm] (lo) at (16.65,5.75) {selection by leave-one-out on the training split:\\combination, $K_{\texttt{TS-ICL}}$ or $K_{\mathrm{conv}}$};
\draw[arr] (avg.north) -- (lo.south);
\node[block, fill=gray!10, minimum width=2.6cm] (rgc) at (16.65,6.75) {\textbf{ridge classifier}};
\draw[arr] (lo.north) -- (rgc.south);
\draw[arr] (rgc.north) -- (16.65,7.55) node[above, lab] {class $\hat{y}$};
\end{tikzpicture}%
}
\caption{Three representations read from a frozen TSFM, here the \texttt{TS-ICL} v2 imputer (\cref{fig:TS-ICL-archi}): \textbf{(a)} last layer, \textbf{(b)} combined layers, \textbf{(c)} combined layers + random convolutions.}
\label{fig:cls-features}
\end{figure}
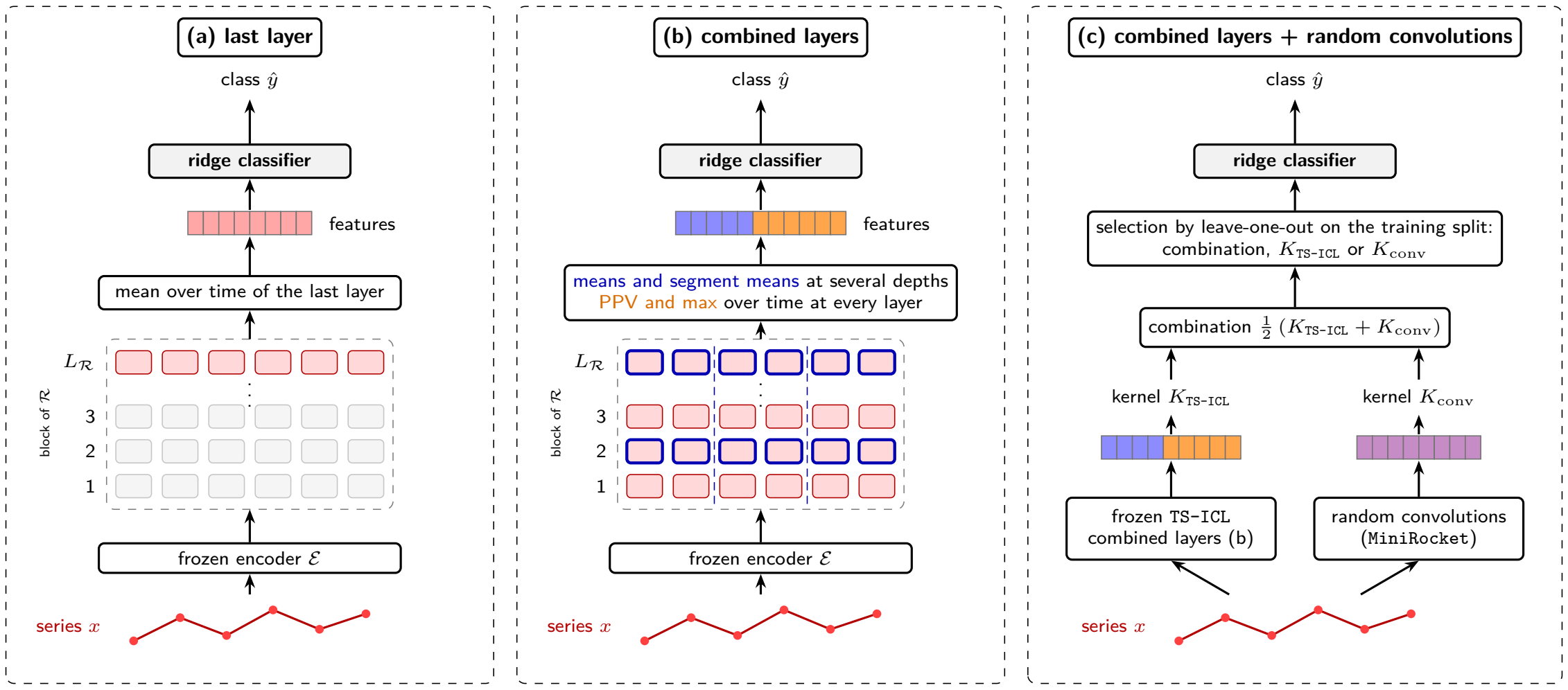

\paragraph{Representation extraction.}
Each TSFM processes each series in a single forward pass.
The \texttt{TS-ICL} v2 imputer processes the series without masking any observations, and representations are extracted from the context tokens at the output of the in-context regressor blocks.
Three extraction strategies are considered (\cref{fig:cls-features}):
\begin{enumerate*}[label=(\alph*)]
\item \textit{last layer}: temporal mean pooling of the last layer;
\item \textit{combined layers}: global and segment-wise means at multiple depths, extending the layer-wise mean pooling of~\citet{auer2025forecastingfeatures} to temporal structure, together with the proportion of positive values (PPV) and temporal maxima at every layer, capturing the occurrence and strength of patterns~\citep{dempster2021minirocket};
\item \textit{combined layers + random convolutions}: representation (b) augmented with \texttt{MiniRocket}~\citep{dempster2021minirocket} features.
\end{enumerate*}
With a hidden size of 512, the three strategies yield 512, approximately 32k and 42k features per channel, respectively.

\paragraph{Classification.}
A ridge classifier is fitted on each representation using its dual formulation with linear kernels.
Regularization is selected by exact leave-one-out cross-validation on the training split.
For (c), the normalized kernels of the two feature sets are averaged, unless a single component improves the leave-one-out accuracy by at least $\max(3, 0.05\,n)$ of the $n$ training series (Appendix~\ref{app:cls-protocol}).
%Multivariate series are processed channel by channel: \texttt{TS-ICL} v2 encodes each channel conditioned on the others as covariates, whereas the other TSFMs encode channels independently. 
%\nicolas{ça pénalise quand même beaucoup les TSFM qui supportent le multivariate comme chrono2 ?}

\subsubsection{Experimental evaluation}
\label{sec:cls-repr-experiments}

\paragraph{Models and evaluation protocol.}
The same extraction and classification pipeline is applied to seven frozen TSFMs: the \texttt{TS-ICL} v2 imputer, four forecasting models (\texttt{Chronos-2}~\citep{ansari2024chronos2}, \texttt{Chronos-3 (156M)}~\citep{chronos3}, \texttt{Timestral-209M}~\citep{petralia2026timestral} and \texttt{t0-gamma}~\citep{meyer2026t0}), as well as \texttt{MantisV2}~\citep{feofanov2026mantisv2} and \texttt{Tabby}~\citep{xie2026tabby}.
The main evaluation focuses on univariate time series classification, using the 128 datasets of the UCR archive~\citep{dau2019ucr}, a standard benchmark for representations extracted from frozen TSFMs~\citep{auer2025forecastingfeatures,feofanov2026mantisv2}.
Following \texttt{tsml-eval}~\citep{middlehurst2024bake}, each method is evaluated on the official train/test split and 29 stratified resamples, using the exact \texttt{tsml-eval} procedure to enable paired comparisons with published results.
Methods evaluated only on the official split are compared separately on that split.

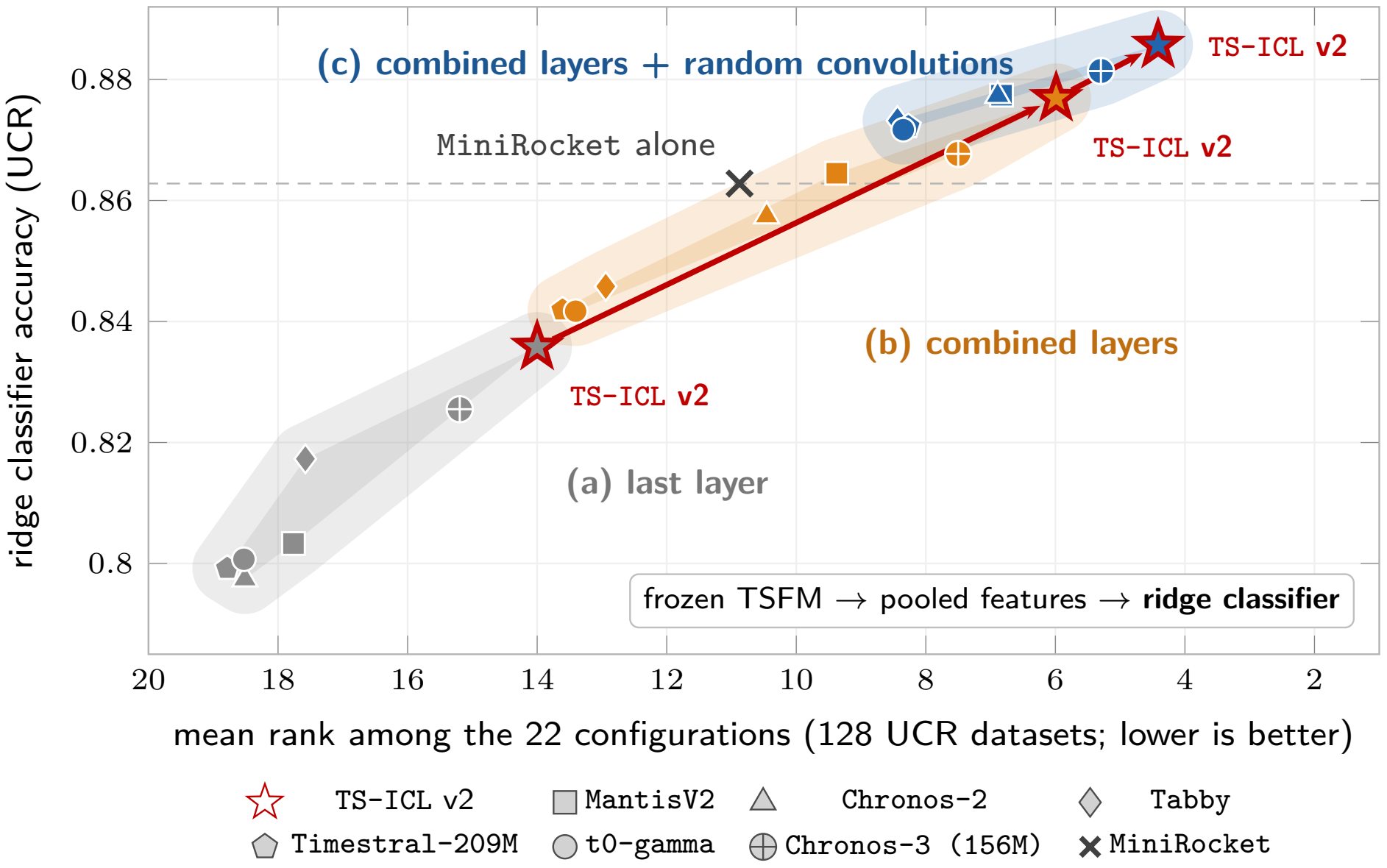
\begin{figure}[b!]
\centering
% generated by scripts/make_figures.py tsfm_recipe from data/cls_tsfm_per_dataset.csv (128 UCR datasets x 30 tsml-eval resamples, DGX; final imputer)
\resizebox{0.78\linewidth}{!}{% generated by scripts/make_figures.py -- do not edit by hand
\definecolor{famA}{HTML}{8C8C8C}\definecolor{famB}{HTML}{E08214}\definecolor{famC}{HTML}{2166AC}
\pgfdeclareplotmark{fstar}{\pgfpathmoveto{\pgfqpointpolar{90}{1.25\pgfplotmarksize}}\pgfpathlineto{\pgfqpointpolar{126}{0.5\pgfplotmarksize}}\pgfpathlineto{\pgfqpointpolar{162}{1.25\pgfplotmarksize}}\pgfpathlineto{\pgfqpointpolar{198}{0.5\pgfplotmarksize}}\pgfpathlineto{\pgfqpointpolar{234}{1.25\pgfplotmarksize}}\pgfpathlineto{\pgfqpointpolar{270}{0.5\pgfplotmarksize}}\pgfpathlineto{\pgfqpointpolar{306}{1.25\pgfplotmarksize}}\pgfpathlineto{\pgfqpointpolar{342}{0.5\pgfplotmarksize}}\pgfpathlineto{\pgfqpointpolar{378}{1.25\pgfplotmarksize}}\pgfpathlineto{\pgfqpointpolar{414}{0.5\pgfplotmarksize}}\pgfpathclose\pgfusepathqfillstroke}
\begin{tikzpicture}
\begin{axis}[width=11.5cm, height=6.8cm, xmin=1.0, xmax=20.0, ymin=0.785, ymax=0.892, x dir=reverse, xlabel={mean rank among the 22 configurations (128 UCR datasets; lower is better)}, ylabel={ridge classifier accuracy (UCR)}, label style={font=\sffamily\footnotesize}, tick label style={font=\sffamily\scriptsize}, grid=major, grid style={gray!12}, axis line style={gray!60}, yticklabel style={/pgf/number format/fixed, /pgf/number format/precision=2}, legend columns=4, legend style={font=\sffamily\scriptsize, at={(0.5,-0.18)}, anchor=north, draw=none, /tikz/every even column/.append style={column sep=6pt}}]
\fill[famA, opacity=0.16] (axis cs:14.000,0.8358) -- (axis cs:17.762,0.8033) -- (axis cs:18.512,0.7974) -- (axis cs:18.785,0.7992) -- (axis cs:17.578,0.8173) -- cycle;
\draw[famA, opacity=0.16, line width=16pt, line join=round, line cap=round] (axis cs:14.000,0.8358) -- (axis cs:17.762,0.8033) -- (axis cs:18.512,0.7974) -- (axis cs:18.785,0.7992) -- (axis cs:17.578,0.8173) -- cycle;
\fill[famB, opacity=0.16] (axis cs:5.988,0.8769) -- (axis cs:7.500,0.8677) -- (axis cs:13.406,0.8417) -- (axis cs:13.609,0.8419) -- (axis cs:12.941,0.8458) -- (axis cs:9.375,0.8645) -- cycle;
\draw[famB, opacity=0.16, line width=16pt, line join=round, line cap=round] (axis cs:5.988,0.8769) -- (axis cs:7.500,0.8677) -- (axis cs:13.406,0.8417) -- (axis cs:13.609,0.8419) -- (axis cs:12.941,0.8458) -- (axis cs:9.375,0.8645) -- cycle;
\fill[famC, opacity=0.16] (axis cs:4.414,0.8857) -- (axis cs:5.297,0.8814) -- (axis cs:8.348,0.8717) -- (axis cs:8.438,0.8732) -- cycle;
\draw[famC, opacity=0.16, line width=16pt, line join=round, line cap=round] (axis cs:4.414,0.8857) -- (axis cs:5.297,0.8814) -- (axis cs:8.348,0.8717) -- (axis cs:8.438,0.8732) -- cycle;
\addplot[densely dashed, gray!60, forget plot] coordinates {(1.0,0.8628) (20.0,0.8628)};
\draw[-{Stealth[length=4pt]}, red!75!black, line width=1.3pt, shorten >=4pt, shorten <=4pt] (axis cs:14.000,0.8358) -- (axis cs:5.988,0.8769);
\draw[-{Stealth[length=4pt]}, red!75!black, line width=1.3pt, shorten >=4pt, shorten <=4pt] (axis cs:5.988,0.8769) -- (axis cs:4.414,0.8857);
\addplot[only marks, mark=fstar, mark size=4.0pt, draw=red!75!black, line width=1.1pt, fill=famA, forget plot] coordinates {(14.000,0.8358)};
\addplot[only marks, mark=fstar, mark size=4.0pt, draw=red!75!black, line width=1.1pt, fill=famB, forget plot] coordinates {(5.988,0.8769)};
\addplot[only marks, mark=fstar, mark size=4.0pt, draw=red!75!black, line width=1.1pt, fill=famC, forget plot] coordinates {(4.414,0.8857)};
\addplot[only marks, mark=square*, mark size=2.6pt, draw=white, line width=0.5pt, fill=famA, forget plot] coordinates {(17.762,0.8033)};
\addplot[only marks, mark=square*, mark size=2.6pt, draw=white, line width=0.5pt, fill=famB, forget plot] coordinates {(9.375,0.8645)};
\addplot[only marks, mark=square*, mark size=2.6pt, draw=white, line width=0.5pt, fill=famC, forget plot] coordinates {(6.832,0.8774)};
\addplot[only marks, mark=triangle*, mark size=3.3pt, draw=white, line width=0.5pt, fill=famA, forget plot] coordinates {(18.512,0.7974)};
\addplot[only marks, mark=triangle*, mark size=3.3pt, draw=white, line width=0.5pt, fill=famB, forget plot] coordinates {(10.457,0.8574)};
\addplot[only marks, mark=triangle*, mark size=3.3pt, draw=white, line width=0.5pt, fill=famC, forget plot] coordinates {(6.891,0.8773)};
\addplot[only marks, mark=diamond*, mark size=3.3pt, draw=white, line width=0.5pt, fill=famA, forget plot] coordinates {(17.578,0.8173)};
\addplot[only marks, mark=diamond*, mark size=3.3pt, draw=white, line width=0.5pt, fill=famB, forget plot] coordinates {(12.941,0.8458)};
\addplot[only marks, mark=diamond*, mark size=3.3pt, draw=white, line width=0.5pt, fill=famC, forget plot] coordinates {(8.438,0.8732)};
\addplot[only marks, mark=pentagon*, mark size=3.0pt, draw=white, line width=0.5pt, fill=famA, forget plot] coordinates {(18.785,0.7992)};
\addplot[only marks, mark=pentagon*, mark size=3.0pt, draw=white, line width=0.5pt, fill=famB, forget plot] coordinates {(13.609,0.8419)};
\addplot[only marks, mark=pentagon*, mark size=3.0pt, draw=white, line width=0.5pt, fill=famC, forget plot] coordinates {(8.270,0.8722)};
\addplot[only marks, mark=*, mark size=2.7pt, draw=white, line width=0.5pt, fill=famA, forget plot] coordinates {(18.527,0.8007)};
\addplot[only marks, mark=*, mark size=2.7pt, draw=white, line width=0.5pt, fill=famB, forget plot] coordinates {(13.406,0.8417)};
\addplot[only marks, mark=*, mark size=2.7pt, draw=white, line width=0.5pt, fill=famC, forget plot] coordinates {(8.348,0.8717)};
\addplot[only marks, mark=oplus*, mark size=3.0pt, draw=white, line width=0.5pt, fill=famA, forget plot] coordinates {(15.195,0.8255)};
\addplot[only marks, mark=oplus*, mark size=3.0pt, draw=white, line width=0.5pt, fill=famB, forget plot] coordinates {(7.500,0.8677)};
\addplot[only marks, mark=oplus*, mark size=3.0pt, draw=white, line width=0.5pt, fill=famC, forget plot] coordinates {(5.297,0.8814)};
\addplot[only marks, mark=x, mark size=4pt, black!75, very thick, forget plot] coordinates {(10.875,0.8628)};
\node[font=\sffamily\footnotesize, anchor=south east, text=black!75] at (axis cs:10.875,0.8628) [xshift=-2pt, yshift=3pt] {\texttt{MiniRocket} alone};
\node[font=\sffamily\scriptsize\bfseries, text=red!75!black, anchor=north west, align=left] at (axis cs:14.000,0.8358) [xshift=4pt, yshift=-5pt] {\texttt{TS-ICL} v2};
\node[font=\sffamily\scriptsize\bfseries, text=red!75!black, anchor=north west, align=left] at (axis cs:5.988,0.8769) [xshift=5pt, yshift=-5pt] {\texttt{TS-ICL} v2};
\node[font=\sffamily\scriptsize\bfseries, text=red!75!black, anchor=west, align=left] at (axis cs:4.414,0.8857) [xshift=8pt] {\texttt{TS-ICL} v2};
\node[font=\sffamily\footnotesize\bfseries, text=famA!85!black, anchor=west] at (axis cs:13.8,0.813) {(a) last layer};
\node[font=\sffamily\footnotesize\bfseries, text=famB!85!black, anchor=west] at (axis cs:9.2,0.836) {(b) combined layers};
\node[font=\sffamily\footnotesize\bfseries, text=famC!85!black, anchor=east] at (axis cs:6.4,0.8822) {(c) combined layers + random convolutions};
\node[font=\sffamily\scriptsize, anchor=south east, draw=gray!50, fill=white, rounded corners=2pt, inner sep=3pt, align=left] at (rel axis cs:0.98,0.04) {frozen TSFM $\rightarrow$ pooled features $\rightarrow$ \textbf{ridge classifier}};
\addlegendimage{only marks, mark=fstar, mark size=3.4pt, draw=red!75!black, fill=white}\addlegendentry{\texttt{TS-ICL} v2}
\addlegendimage{only marks, mark=square*, mark size=2.6pt, draw=black!70, fill=gray!35}\addlegendentry{\texttt{MantisV2}}
\addlegendimage{only marks, mark=triangle*, mark size=3.3pt, draw=black!70, fill=gray!35}\addlegendentry{\texttt{Chronos-2}}
\addlegendimage{only marks, mark=diamond*, mark size=3.3pt, draw=black!70, fill=gray!35}\addlegendentry{\texttt{Tabby}}
\addlegendimage{only marks, mark=pentagon*, mark size=3.0pt, draw=black!70, fill=gray!35}\addlegendentry{\texttt{Timestral-209M}}
\addlegendimage{only marks, mark=*, mark size=2.7pt, draw=black!70, fill=gray!35}\addlegendentry{\texttt{t0-gamma}}
\addlegendimage{only marks, mark=oplus*, mark size=3.0pt, draw=black!70, fill=gray!35}\addlegendentry{\texttt{Chronos-3 (156M)}}
\addlegendimage{only marks, mark=x, mark size=3pt, black!75, very thick}\addlegendentry{\texttt{MiniRocket}}
\end{axis}
\end{tikzpicture}}
\caption{Ridge classifier accuracy \versus mean rank of seven frozen TSFMs with the representations (a)--(c) of \cref{fig:cls-features} (UCR, 128 datasets, 30 \texttt{tsml-eval} resamples). Shaded regions gather the seven TSFMs of each representation, the red arrows follow \texttt{TS-ICL} v2, and the mean rank is computed over the 21 TSFM--representation pairs and \texttt{MiniRocket} alone. Values in \cref{tab:cls-ablation-layers} (Appendix~\ref{app:classification}).}
\label{fig:cls-tsfm-recipe}
\end{figure}

\finding{Which layers and pooling operations yield the best representations?}
\emph{Combining layers consistently outperforms last-layer pooling.}
Combining representations across depths with complementary pooling operations improves every evaluated TSFM (\cref{fig:cls-tsfm-recipe}), increasing accuracy by 4.1 percentage points for \texttt{TS-ICL} v2 and by 2.8 to 6.1 points for the other models.
With last-layer mean pooling alone, all six other TSFMs fall substantially below \texttt{MiniRocket} (0.797--0.826 \versus 0.863).
These results suggest that information relevant to classification is distributed across network depths and is not fully retained by temporal averaging.
Last-layer mean pooling therefore underestimates the classification potential of frozen TSFMs.

\finding{Which TSFM provides the strongest representations?}
\emph{The \texttt{TS-ICL} v2 imputer, across all three extraction strategies.}
\texttt{TS-ICL} v2 achieves the highest accuracy and best mean rank with each extraction strategy (\cref{fig:cls-tsfm-recipe}).
Its advantage is largest with last-layer pooling (0.836 \versus 0.797--0.826) and remains statistically significant when combining layers and random convolutions, outperforming every other TSFM by 0.43 to 1.40 percentage points ($p < 10^{-4}$ for every pairwise Wilcoxon signed-rank test, uncorrected).

Two properties of \texttt{TS-ICL} v2 may contribute to this advantage:
(i) its time-indexed formulation preserves timestamp-level information rather than aggregating observations into patches; and
(ii) imputation pre-training encourages representations that integrate temporal information from both directions.

% Despite its timestamp-level granularity, representation extraction remains efficient: 1.9 ms per series on an H100, comparable to \texttt{t0-gamma} (1.1 ms), \texttt{Chronos-2} (1.7 ms) and \texttt{Timestral-209M} (1.8 ms), while \texttt{MantisV2} is faster (0.4 ms) and \texttt{Tabby} slower (13.5 ms).

\finding{Do random convolutions complement TSFM representations?}
\emph{Yes, they consistently improve classification accuracy.}
Random convolutions capture complementary information, including local patterns and potentially the level and scale removed by TSFM input normalization.
On UCR, \texttt{TS-ICL} v2 representations alone already outperform \texttt{MiniRocket} (0.877 \versus 0.863), winning on 90 of the 128 datasets.
Yet \texttt{MiniRocket} remains more accurate on 28 datasets.

Combining both feature sets increases accuracy to 0.884, and leave-one-out selection between the combined kernel and its individual components further improves it to 0.886.
Adding random convolutions improves every evaluated TSFM by 0.8 to 2.7 percentage points.
Representation (c), with leave-one-out kernel selection, is therefore retained for all TSFMs in the following experiments.

% ---------------------------------------------------------------------------------------------------------------------
% ---------------------------------------------------------------------------------------------------------------------
\subsection{Comparison with state-of-the-art classifiers}
\label{sec:cls-sota}

The classifier built on the frozen \texttt{TS-ICL} v2 imputer and representation (c) is evaluated against state-of-the-art time series classifiers in terms of accuracy and computational cost.

\paragraph{Compared methods.}
The comparison covers 33 classifiers on 112 common UCR datasets: the 25 classifiers from the \texttt{tsml-eval} bake-off~\citep{middlehurst2024bake}, the stacking ensemble \texttt{TIGER}~\citep{tiger2026}, and the seven frozen TSFMs from \cref{sec:cls-representations} using representation (c).
All results are obtained on the same 30 resamples.
Additional comparisons with classification foundation models use their published results on the official split.

\paragraph{Computational cost.}
Total fit and test time is measured on the official split of the 112 datasets, using one H100 GPU and eight CPU cores per method, a setting that favors GPU-based methods.
For frozen TSFMs, this includes representation extraction and ridge classification, but excludes pre-training.
Runtime estimation for methods without complete measurements is detailed in Appendix~\ref{app:cls-protocol}.

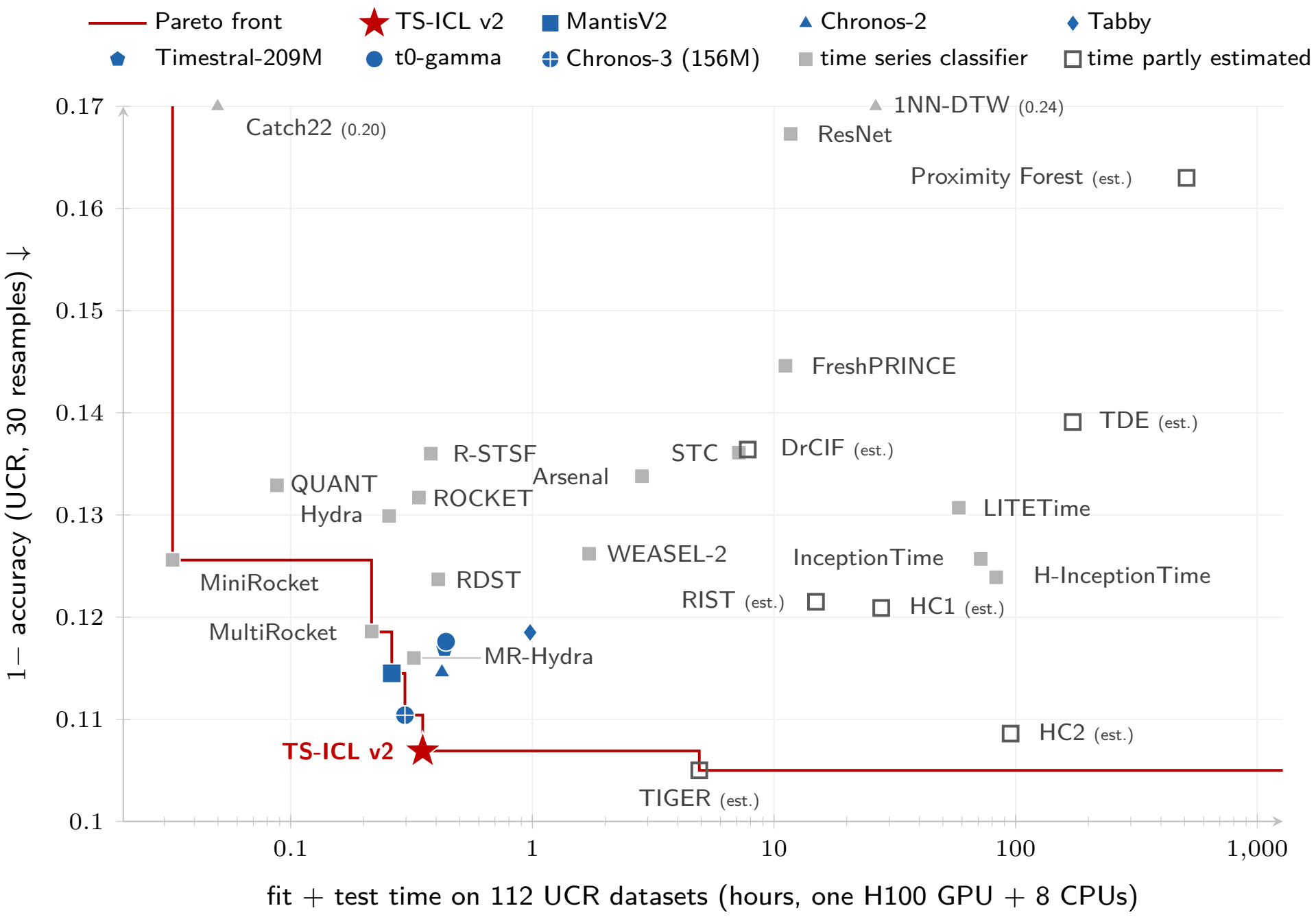
\begin{figure}[b!]
\centering
% generated by scripts/make_figures.py cls_pareto from data/cls_times_per_dataset.csv (DGX timings, tsicl_ucr_dgx collect_timing.py)
% TIGER: QUANT + RDST + WEASEL-2 measured times x TIGER_SCALE (2.2, TIGER Table 7); estimation of unfinished runs: Appendix B
\resizebox{0.8\linewidth}{!}{% generated by scripts/make_figures.py -- do not edit by hand
\definecolor{famC}{HTML}{2166AC}
\pgfdeclareplotmark{fstar}{\pgfpathmoveto{\pgfqpointpolar{90}{1.25\pgfplotmarksize}}\pgfpathlineto{\pgfqpointpolar{126}{0.5\pgfplotmarksize}}\pgfpathlineto{\pgfqpointpolar{162}{1.25\pgfplotmarksize}}\pgfpathlineto{\pgfqpointpolar{198}{0.5\pgfplotmarksize}}\pgfpathlineto{\pgfqpointpolar{234}{1.25\pgfplotmarksize}}\pgfpathlineto{\pgfqpointpolar{270}{0.5\pgfplotmarksize}}\pgfpathlineto{\pgfqpointpolar{306}{1.25\pgfplotmarksize}}\pgfpathlineto{\pgfqpointpolar{342}{0.5\pgfplotmarksize}}\pgfpathlineto{\pgfqpointpolar{378}{1.25\pgfplotmarksize}}\pgfpathlineto{\pgfqpointpolar{414}{0.5\pgfplotmarksize}}\pgfpathclose\pgfusepathqfillstroke}
\begin{tikzpicture}
\begin{axis}[scale only axis, width=12.0cm, height=7.4cm, xmode=log, xmin=0.02027, xmax=1276, log ticks with fixed point, ymin=0.1000, ymax=0.1700, xlabel={fit + test time on 112 UCR datasets (hours, one H100 GPU + 8 CPUs)}, ylabel={$1 -$ accuracy (UCR, 30 resamples) $\downarrow$}, label style={font=\sffamily\footnotesize}, tick label style={font=\sffamily\scriptsize}, axis lines=left, axis line style={gray!50}, tick style={gray!50}, grid=major, grid style={gray!12}, clip=false, yticklabel style={/pgf/number format/fixed, /pgf/number format/precision=3}, legend style={font=\sffamily\scriptsize, at={(0.5,1.03)}, anchor=south, draw=none, legend columns=5, legend cell align=left, /tikz/every even column/.append style={column sep=9pt}}]
\addplot[red!70!black, thick, forget plot] coordinates {(0.032438,0.17) (0.032438,0.12558) (0.21609,0.12558) (0.21609,0.11855) (0.26191,0.11855) (0.26191,0.11449) (0.29699,0.11449) (0.29699,0.11041) (0.35179,0.11041) (0.35179,0.10691) (4.9085,0.10691) (4.9085,0.105) (1275.9,0.105)};
\addlegendimage{red!70!black, thick}\addlegendentry{Pareto front}
\addlegendimage{only marks, mark=fstar, mark size=3.4pt, draw=red!75!black, fill=red!75!black}\addlegendentry{TS-ICL v2}
\addlegendimage{only marks, mark=square*, mark size=2.6pt, draw=white, fill=famC}\addlegendentry{MantisV2}
\addlegendimage{only marks, mark=triangle*, mark size=2.6pt, draw=white, fill=famC}\addlegendentry{Chronos-2}
\addlegendimage{only marks, mark=diamond*, mark size=2.6pt, draw=white, fill=famC}\addlegendentry{Tabby}
\addlegendimage{only marks, mark=pentagon*, mark size=2.6pt, draw=white, fill=famC}\addlegendentry{Timestral-209M}
\addlegendimage{only marks, mark=*, mark size=2.6pt, draw=white, fill=famC}\addlegendentry{t0-gamma}
\addlegendimage{only marks, mark=oplus*, mark size=2.6pt, draw=white, fill=famC}\addlegendentry{Chronos-3 (156M)}
\addlegendimage{only marks, mark=square*, mark size=2.2pt, fill=gray!60, draw=white}\addlegendentry{time series classifier}
\addlegendimage{only marks, mark=square, mark size=2.2pt, gray!70!black, thick}\addlegendentry{time partly estimated}
\addplot[only marks, mark=square*, mark size=2.2pt, draw=white, fill=gray!60, forget plot] coordinates {(0.032438,0.1256)};
\addplot[only marks, mark=triangle*, mark size=2.6pt, draw=white, fill=gray!60, forget plot] coordinates {(0.049828,0.1700)};
\addplot[only marks, mark=square*, mark size=2.2pt, draw=white, fill=gray!60, forget plot] coordinates {(0.087723,0.1329)};
\addplot[only marks, mark=square*, mark size=2.2pt, draw=white, fill=gray!60, forget plot] coordinates {(0.21609,0.1186)};
\addplot[only marks, mark=square*, mark size=2.2pt, draw=white, fill=gray!60, forget plot] coordinates {(0.25533,0.1299)};
\addplot[only marks, mark=square*, mark size=2.8pt, draw=white, fill=famC, forget plot] coordinates {(0.26191,0.1145)};
\addplot[only marks, mark=oplus*, mark size=2.8pt, draw=white, fill=famC, forget plot] coordinates {(0.29699,0.1104)};
\addplot[only marks, mark=square*, mark size=2.2pt, draw=white, fill=gray!60, forget plot] coordinates {(0.32325,0.1160)};
\addplot[only marks, mark=square*, mark size=2.2pt, draw=white, fill=gray!60, forget plot] coordinates {(0.33943,0.1317)};
\addplot[only marks, mark=fstar, mark size=4.6pt, draw=white, fill=red!75!black, forget plot] coordinates {(0.35179,0.1069)};
\addplot[only marks, mark=square*, mark size=2.2pt, draw=white, fill=gray!60, forget plot] coordinates {(0.37986,0.1360)};
\addplot[only marks, mark=square*, mark size=2.2pt, draw=white, fill=gray!60, forget plot] coordinates {(0.40793,0.1237)};
\addplot[only marks, mark=triangle*, mark size=2.8pt, draw=white, fill=famC, forget plot] coordinates {(0.42257,0.1146)};
\addplot[only marks, mark=pentagon*, mark size=2.8pt, draw=white, fill=famC, forget plot] coordinates {(0.43304,0.1169)};
\addplot[only marks, mark=*, mark size=2.8pt, draw=white, fill=famC, forget plot] coordinates {(0.43926,0.1176)};
\addplot[only marks, mark=diamond*, mark size=2.8pt, draw=white, fill=famC, forget plot] coordinates {(0.97912,0.1185)};
\addplot[only marks, mark=square*, mark size=2.2pt, draw=white, fill=gray!60, forget plot] coordinates {(1.7173,0.1262)};
\addplot[only marks, mark=square*, mark size=2.2pt, draw=white, fill=gray!60, forget plot] coordinates {(2.842,0.1338)};
\addplot[only marks, mark=square, mark size=2.2pt, gray!70!black, thick, forget plot] coordinates {(4.9085,0.1050)};
\addplot[only marks, mark=square*, mark size=2.2pt, draw=white, fill=gray!60, forget plot] coordinates {(7.1575,0.1361)};
\addplot[only marks, mark=square, mark size=2.2pt, gray!70!black, thick, forget plot] coordinates {(7.7926,0.1364)};
\addplot[only marks, mark=square*, mark size=2.2pt, draw=white, fill=gray!60, forget plot] coordinates {(11.153,0.1446)};
\addplot[only marks, mark=square*, mark size=2.2pt, draw=white, fill=gray!60, forget plot] coordinates {(11.722,0.1673)};
\addplot[only marks, mark=square, mark size=2.2pt, gray!70!black, thick, forget plot] coordinates {(14.922,0.1215)};
\addplot[only marks, mark=triangle*, mark size=2.6pt, draw=white, fill=gray!60, forget plot] coordinates {(26.372,0.1700)};
\addplot[only marks, mark=square, mark size=2.2pt, gray!70!black, thick, forget plot] coordinates {(27.797,0.1209)};
\addplot[only marks, mark=square*, mark size=2.2pt, draw=white, fill=gray!60, forget plot] coordinates {(58.185,0.1307)};
\addplot[only marks, mark=square*, mark size=2.2pt, draw=white, fill=gray!60, forget plot] coordinates {(71.727,0.1257)};
\addplot[only marks, mark=square*, mark size=2.2pt, draw=white, fill=gray!60, forget plot] coordinates {(83.12,0.1239)};
\addplot[only marks, mark=square, mark size=2.2pt, gray!70!black, thick, forget plot] coordinates {(95.363,0.1086)};
\addplot[only marks, mark=square, mark size=2.2pt, gray!70!black, thick, forget plot] coordinates {(172.39,0.1391)};
\addplot[only marks, mark=square, mark size=2.2pt, gray!70!black, thick, forget plot] coordinates {(510.37,0.1630)};
\node[font=\sffamily\scriptsize, text=black!75, inner sep=0.5pt] at (axis cs:0.074298,0.1234) {MiniRocket};
\node[font=\sffamily\scriptsize, text=black!75, inner sep=0.5pt] at (axis cs:0.1274,0.1678) {Catch22 {\tiny (0.20)}};
\node[font=\sffamily\scriptsize, text=black!75, inner sep=0.5pt] at (axis cs:0.15173,0.1329) {QUANT};
\node[font=\sffamily\scriptsize, text=black!75, inner sep=0.5pt] at (axis cs:0.084396,0.1186) {MultiRocket};
\node[font=\sffamily\scriptsize, text=black!75, inner sep=0.5pt] at (axis cs:0.14762,0.1299) {Hydra};
\draw[gray!60, thin] (axis cs:0.32325,0.1160) -- (axis cs:0.61291,0.1160);
\node[font=\sffamily\scriptsize, text=black!75, inner sep=0.5pt] at (axis cs:1.063,0.1160) {MR-Hydra};
\node[font=\sffamily\scriptsize, text=black!75, inner sep=0.5pt] at (axis cs:0.62674,0.1317) {ROCKET};
\node[font=\sffamily\scriptsize\bfseries, text=red!75!black, inner sep=0.5pt] at (axis cs:0.15659,0.1069) {TS-ICL v2};
\node[font=\sffamily\scriptsize, text=black!75, inner sep=0.5pt] at (axis cs:0.7014,0.1360) {R-STSF};
\node[font=\sffamily\scriptsize, text=black!75, inner sep=0.5pt] at (axis cs:0.6609,0.1237) {RDST};
\node[font=\sffamily\scriptsize, text=black!75, inner sep=0.5pt] at (axis cs:3.6139,0.1262) {WEASEL-2};
\node[font=\sffamily\scriptsize, text=black!75, inner sep=0.5pt] at (axis cs:1.4417,0.1338) {Arsenal};
\node[font=\sffamily\scriptsize, text=black!75, inner sep=0.5pt] at (axis cs:4.9085,0.1021) {TIGER {\tiny (est.)}};
\node[font=\sffamily\scriptsize, text=black!75, inner sep=0.5pt] at (axis cs:4.7163,0.1361) {STC};
\node[font=\sffamily\scriptsize, text=black!75, inner sep=0.5pt] at (axis cs:18.306,0.1364) {DrCIF {\tiny (est.)}};
\node[font=\sffamily\scriptsize, text=black!75, inner sep=0.5pt] at (axis cs:28.556,0.1446) {FreshPRINCE};
\node[font=\sffamily\scriptsize, text=black!75, inner sep=0.5pt] at (axis cs:21.644,0.1673) {ResNet};
\node[font=\sffamily\scriptsize, text=black!75, inner sep=0.5pt] at (axis cs:6.7813,0.1215) {RIST {\tiny (est.)}};
\node[font=\sffamily\scriptsize, text=black!75, inner sep=0.5pt] at (axis cs:70.607,0.1700) {1NN-DTW {\tiny (0.24)}};
\node[font=\sffamily\scriptsize, text=black!75, inner sep=0.5pt] at (axis cs:57.296,0.1209) {HC1 {\tiny (est.)}};
\node[font=\sffamily\scriptsize, text=black!75, inner sep=0.5pt] at (axis cs:122.44,0.1307) {LITETime};
\node[font=\sffamily\scriptsize, text=black!75, inner sep=0.5pt] at (axis cs:24.58,0.1257) {InceptionTime};
\node[font=\sffamily\scriptsize, text=black!75, inner sep=0.5pt] at (axis cs:276.43,0.1239) {H-InceptionTime};
\node[font=\sffamily\scriptsize, text=black!75, inner sep=0.5pt] at (axis cs:196.57,0.1086) {HC2 {\tiny (est.)}};
\node[font=\sffamily\scriptsize, text=black!75, inner sep=0.5pt] at (axis cs:355.34,0.1391) {TDE {\tiny (est.)}};
\node[font=\sffamily\scriptsize, text=black!75, inner sep=0.5pt] at (axis cs:105.84,0.1630) {Proximity Forest {\tiny (est.)}};
\end{axis}
\end{tikzpicture}}
\caption{Error \versus cost on the UCR archive (112 datasets, one H100 GPU and 8 CPU cores). Hollow markers: partly estimated times.}
\label{fig:cls-acc-vs-time}
\end{figure}

\paragraph{State-of-the-art classification accuracy.}
\texttt{TS-ICL} v2 achieves the best mean rank among the 33 classifiers (8.16, \cref{tab:cls-all}).
Its accuracy is comparable to that of \texttt{TIGER} (\accUCR{} \versus 0.8950, $p = 0.76$), and it significantly outperforms all 31 other competitors (Holm-corrected Wilcoxon signed-rank tests).
In particular, it surpasses \texttt{HIVE-COTE 2}~\citep{middlehurst2021hive}, winning on 61 datasets and losing on 39 (\accUCR{} \versus \accUCRHCtwo{}, Holm-corrected $p = 0.02$).
To the best of current knowledge, this is the first classification pipeline built on a frozen TSFM to significantly outperform \texttt{HIVE-COTE 2} on UCR.

\paragraph{Accuracy at a fraction of the cost.}
\texttt{TS-ICL} v2 processes all 112 datasets in just 21 minutes, placing it on the accuracy--cost Pareto front (\cref{fig:cls-acc-vs-time}).
This is approximately 14 and 270 times faster than the estimated runtimes of \texttt{TIGER} (4.9 hours) and \texttt{HIVE-COTE 2} (95 hours), respectively.

\paragraph{Comparison with classification foundation models.}
On the official split, \texttt{TS-ICL} v2 outperforms \texttt{MantisV2}~\citep{feofanov2026mantisv2} by 3.8 percentage points (0.874 \versus 0.836, 100 wins and 13 losses) and the in-context classifier \texttt{TimEE}~\citep{kuken2026timee} by 2.3 points (0.886 \versus 0.863, 64 wins and 20 losses on 99 datasets).
Additional comparisons with \texttt{RocketPFN}~\citep{rocketpfn2026} are reported in \cref{tab:cls-ucr-rocketpfn}.

\paragraph{Multivariate classification.}
On the multivariate UEA archive, \texttt{TS-ICL} v2 also achieves the best mean rank and highest mean accuracy among the evaluated classifiers. The experimental protocol and detailed results are reported in Appendix~\ref{app:cls-uea}.

\begin{table}[t]
\centering
\caption{UCR archive, 112 datasets, 30 \texttt{tsml-eval} resamples: mean accuracy, mean rank among the 33 methods, and win rate of \texttt{TS-ICL} v2 against each method (wins plus half the ties, per dataset), with wins / ties / losses and Holm-corrected Wilcoxon signed-rank $p$-values. TSFMs use representation (c) with the ridge classifier. Best results are in \textbf{bold}.}
\label{tab:cls-all}
\scalebox{0.78}{
\begin{tabular}{llccccc}
\toprule
\textbf{Method} & \textbf{Family} & \textbf{Accuracy} & \textbf{Mean rank} & \textbf{Win rate of \texttt{TS-ICL} v2} & \textbf{W / T / L} & $p$ (Holm) \\
\midrule
\rowcolor{oursrow} \texttt{TS-ICL} v2 & TSFM + ridge (c) & 0.8931 & \textbf{8.16} & -- & -- & -- \\
\texttt{TIGER} & hybrid & \textbf{0.8950} & 9.02 & 0.52 & 52 / 12 / 48 & 0.76 \\
\texttt{Chronos-3 (156M)} & TSFM + ridge (c) & 0.8896 & 9.99 & 0.60 & 58 / 18 / 36 & $<10^{-2}$ \\
\texttt{HC2} & hybrid & 0.8914 & 10.09 & 0.60 & 61 / 12 / 39 & 0.02 \\
\texttt{MR-Hydra} & convolution & 0.8840 & 11.81 & 0.67 & 64 / 21 / 27 & $<10^{-4}$ \\
\texttt{MantisV2} & TSFM + ridge (c) & 0.8855 & 11.83 & 0.69 & 70 / 14 / 28 & $<10^{-4}$ \\
\texttt{Chronos-2} & TSFM + ridge (c) & 0.8854 & 12.37 & 0.71 & 69 / 20 / 23 & $<10^{-6}$ \\
\texttt{MultiRocket} & convolution & 0.8814 & 12.75 & 0.67 & 69 / 13 / 30 & $<10^{-5}$ \\
\texttt{Timestral-209M} & TSFM + ridge (c) & 0.8831 & 13.74 & 0.72 & 74 / 13 / 25 & $<10^{-5}$ \\
\texttt{t0-gamma} & TSFM + ridge (c) & 0.8824 & 13.75 & 0.73 & 73 / 17 / 22 & $<10^{-7}$ \\
\texttt{Tabby} & TSFM + ridge (c) & 0.8815 & 14.89 & 0.77 & 81 / 11 / 20 & $<10^{-9}$ \\
\texttt{H-InceptionTime} & deep learning & 0.8761 & 15.75 & 0.74 & 79 / 8 / 25 & $<10^{-5}$ \\
\texttt{RIST} & hybrid & 0.8785 & 16.23 & 0.75 & 80 / 7 / 25 & $<10^{-5}$ \\
\texttt{LITETime} & deep learning & 0.8693 & 16.61 & 0.77 & 81 / 11 / 20 & $<10^{-7}$ \\
\texttt{InceptionTime} & deep learning & 0.8743 & 16.66 & 0.77 & 84 / 4 / 24 & $<10^{-6}$ \\
\texttt{RDST} & shapelet & 0.8763 & 16.67 & 0.76 & 82 / 6 / 24 & $<10^{-8}$ \\
\texttt{MiniRocket} & convolution & 0.8744 & 17.23 & 0.83 & 88 / 9 / 15 & $<10^{-11}$ \\
\texttt{Hydra} & convolution & 0.8701 & 17.32 & 0.79 & 85 / 6 / 21 & $<10^{-8}$ \\
\texttt{ROCKET} & convolution & 0.8683 & 17.58 & 0.88 & 95 / 7 / 10 & $<10^{-14}$ \\
\texttt{WEASEL-2} & dictionary & 0.8738 & 17.58 & 0.78 & 82 / 10 / 20 & $<10^{-8}$ \\
\texttt{HC1} & hybrid & 0.8791 & 17.60 & 0.75 & 80 / 7 / 25 & $<10^{-5}$ \\
\texttt{Arsenal} & convolution & 0.8662 & 17.75 & 0.84 & 91 / 6 / 15 & $<10^{-13}$ \\
\texttt{QUANT} & interval & 0.8671 & 17.96 & 0.79 & 85 / 8 / 19 & $<10^{-9}$ \\
\texttt{DrCIF} & interval & 0.8636 & 18.87 & 0.76 & 81 / 9 / 22 & $<10^{-7}$ \\
\texttt{R-STSF} & interval & 0.8640 & 19.36 & 0.76 & 82 / 6 / 24 & $<10^{-8}$ \\
\texttt{MrSQM} & dictionary & 0.8627 & 20.02 & 0.79 & 85 / 7 / 20 & $<10^{-9}$ \\
\texttt{TDE} & dictionary & 0.8609 & 20.62 & 0.81 & 88 / 5 / 19 & $<10^{-8}$ \\
\texttt{FreshPRINCE} & feature & 0.8554 & 21.29 & 0.85 & 93 / 5 / 14 & $<10^{-12}$ \\
\texttt{ResNet} & deep learning & 0.8327 & 21.81 & 0.86 & 93 / 7 / 12 & $<10^{-13}$ \\
\texttt{STC} & shapelet & 0.8639 & 22.50 & 0.87 & 96 / 3 / 13 & $<10^{-11}$ \\
\texttt{Proximity Forest} & distance & 0.8370 & 23.25 & 0.89 & 95 / 9 / 8 & $<10^{-13}$ \\
\texttt{Catch22} & feature & 0.7951 & 29.64 & 0.96 & 107 / 2 / 3 & $<10^{-17}$ \\
\texttt{1NN-DTW} & distance & 0.7555 & 30.30 & 0.95 & 105 / 3 / 4 & $<10^{-17}$ \\
\bottomrule
\end{tabular}
}
\end{table}

% ---------------------------------------------------------------------------------------------------------------------
\clearpage

\subsection{What do the representations capture?}
\label{sec:cls-tsne}

\begin{figure}[h!]
\centering
% generated by scripts/make_figures.py tsne2 from data/cls_tsne*.csv (final imputer final_imputation.pt, 'combined' blocks of tsicl-v2-classification, 02/12)
\resizebox{\linewidth}{!}{\input{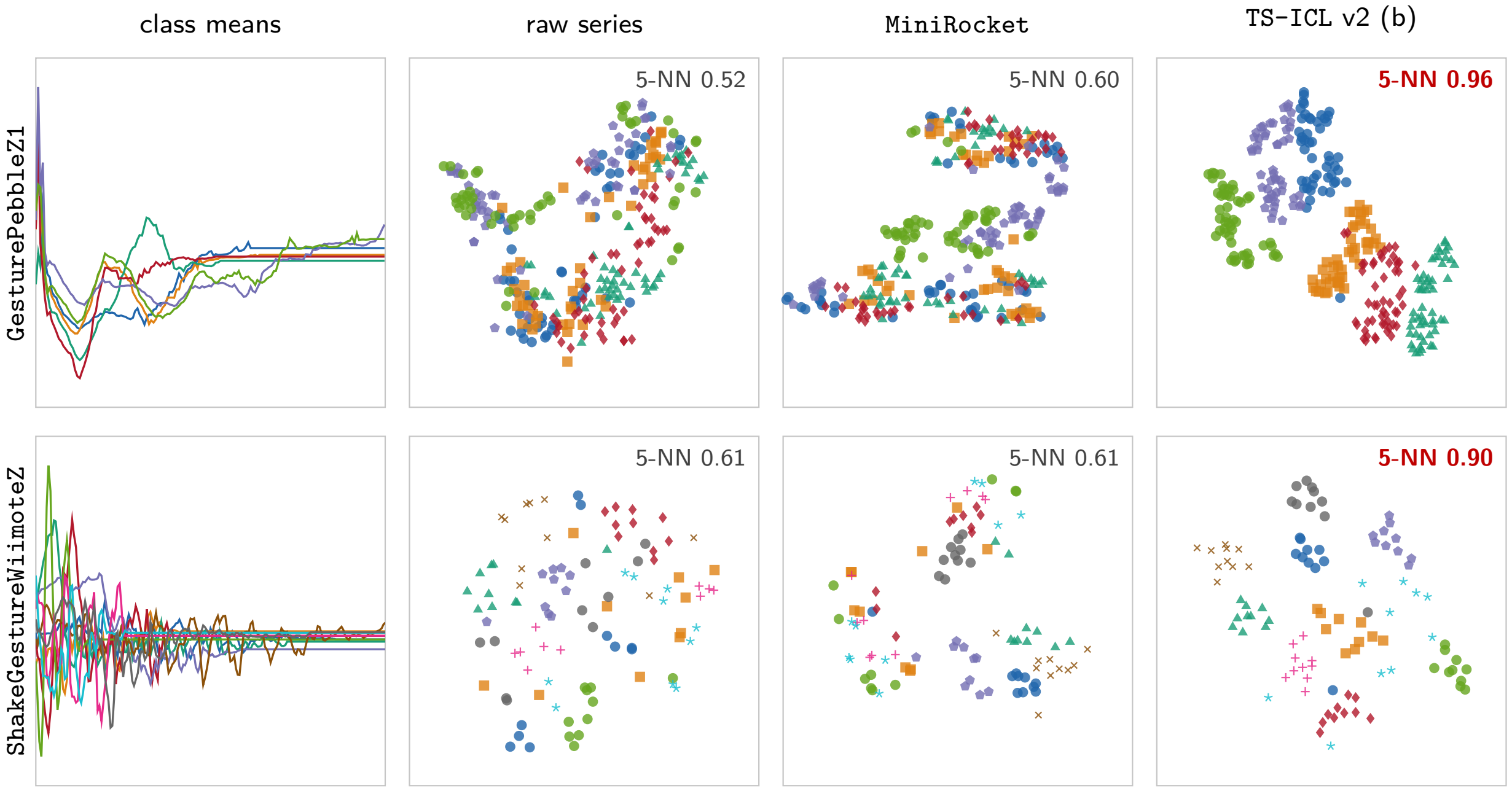}}
\caption{t-SNE maps of all the series of two UCR gesture datasets, coloured and shaped by class (left: class means). 5-NN: accuracy of the 5 nearest neighbours in the map.}
\label{fig:cls-tsne}
\end{figure}

Beyond classification accuracy, the geometry of the learned representations provides insight into the information captured during pre-training.
This is illustrated on two UCR gesture datasets (\cref{fig:cls-tsne}): \texttt{GesturePebbleZ1}, containing six gestures recorded by a smartwatch, and \texttt{ShakeGestureWiimoteZ}, containing ten gestures recorded by a game controller.

\paragraph{Representation maps.}
Training and test series are jointly projected into two dimensions using t-SNE~\citep{vandermaaten2008tsne}, based on three representations:
\begin{enumerate*}[(i)]
\item z-normalized raw series;
\item \texttt{MiniRocket} features;
\item frozen \texttt{TS-ICL} v2 representations (b), without random convolutions.
\end{enumerate*}
Features are standardized and reduced to 50 dimensions using principal component analysis before applying t-SNE with a perplexity of 30.
Class labels are not used to construct the maps, but only to visualize and quantify class separation through cross-validated 5-nearest-neighbour accuracy on the projected coordinates.

\finding{Do frozen representations exhibit class structure?}
\emph{The imputer organizes gestures by class without classification supervision.}
While classes overlap in the raw-series and \texttt{MiniRocket} projections, frozen \texttt{TS-ICL} v2 representations exhibit substantially clearer class separation (\cref{fig:cls-tsne}).
The corresponding 5-NN accuracy on the projected coordinates reaches 0.96 on \texttt{GesturePebbleZ1}, compared with 0.52 and 0.60, and 0.90 on \texttt{ShakeGestureWiimoteZ}, compared with 0.61 for both alternatives.

These gestures exhibit substantial variability in duration and temporal alignment, with series lengths ranging from 40 to 455 steps.
Unlike the padded inputs used for the raw-series and \texttt{MiniRocket} representations, \texttt{TS-ICL} v2 processes each series at its original length, contextualizing each timestamp using the entire series.
This property may contribute to representations that are less sensitive to variations in gesture duration.

\paragraph{Overall.}
The frozen \texttt{TS-ICL} v2 imputer provides the strongest representations among the evaluated TSFMs.
Combined with random convolutions and a ridge classifier, these representations achieve the best mean rank on UCR and comparable accuracy to \texttt{TIGER}, and significantly outperform \texttt{HIVE-COTE 2} at a fraction of its computational cost.
These results highlight the potential of imputation pre-training for learning general-purpose time series representations.
Per-dataset results are reported in Appendix~\ref{app:classification}.
\clearpage
% ---------------------------------------------------------------------------------------------------------------------
\section{Imputation}
\label{sec:imputation}

The time-indexed formulation of \texttt{TS-ICL} naturally supports imputation: any timestamp can be queried, regardless of the missingness pattern.
Building on the state-of-the-art zero-shot imputation performance of \texttt{TS-ICL} v1~\citep{lenaour2026tsicl}, this section evaluates v2 on a large-scale imputation benchmark (\cref{sec:imputation-fm}), investigates the reconstruction of long missing periods using covariates (\cref{sec:imputation-long-gap}), and summarizes additional results, including applications to counterfactual estimation (\cref{sec:imputation-more}).

% ---------------------------------------------------------------------------------------------------------------------
\subsection{fm-impute-bench}
\label{sec:imputation-fm}

\paragraph{Setting.}
\texttt{fm-impute-bench}~\citep{TSFMImputationBenchmark} comprises 33 datasets across multiple domains and four masking scenarios (50\% and 70\% pointwise missingness, two and four disjoint one-day gaps), yielding 132 imputation tasks and approximately 1.3M windows.
Performance is measured using the Normalized Mean Absolute Error (NMAE) of the median for point estimates and the Continuous Ranked Probability Score (CRPS), approximated by the weighted quantile loss (WQL) over nine quantile levels, for probabilistic estimates; point imputations are replicated across quantile levels.

\paragraph{Baselines.}
Four groups of methods are considered:
\begin{enumerate*}[(i)]
\item \texttt{TS-ICL} v1~\citep{lenaour2026tsicl};
\item tabular foundation models adapted to time series: \texttt{TabPFNv2.5-TS}~\citep{hoo2024tables2time} and \texttt{TabICLv2-TS}~\citep{qu2026tabiclv2} supplemented with the more recent \texttt{KumoTabular-S}~\citep{qu2026nvidia}, \texttt{Causilo-1.5-Light}~\citep{cho2026causilo}, \texttt{TabPFNv3.5-Fast}~\citep{jager2026tabpfn} and \texttt{Seldon-mini}~\citep{angebault2026seldon};
\item supervised imputation models trained per dataset: \texttt{SAITS}~\citep{du2023saits} and \texttt{BRITS}~\citep{cao2018brits};
\item classical methods: \texttt{Linear Interpolation}, \texttt{Seasonal Naive} and \texttt{LOCF}.
\end{enumerate*}
All tabular foundation models follow the time series adaptation of~\citet{lenaour2026tsicl}.

\begin{figure}[h!]
\centering
% generated by scripts/make_figures.py imputation (natural size, full text width); data: _fmimpute_methods (TS-ICL v2:
% data/fmimpute_v2.csv; recent tabular FMs: data/fmimpute_tfm; TS-ICL v1 and older baselines: TS-ICL v1 paper).
% generated by scripts/make_figures.py -- do not edit by hand
\begin{tikzpicture}
\definecolor{cfblue}{RGB}{31,119,180}\definecolor{cforange}{RGB}{255,127,14}\definecolor{cfgreen}{RGB}{44,160,44}\definecolor{cfred}{RGB}{214,39,40}\definecolor{cfpurple}{RGB}{148,103,189}
\begin{axis}[name=a, scale only axis, width=4.1cm, height=4.5cm, xmin=0, xmax=0.88, ymin=-0.6, ymax=12.6, y dir=reverse, ytick={0,1,2,3,4,5,6,7,8,9,10,11,12}, yticklabels={{\texttt{TS-ICL} v2},{\texttt{TS-ICL} v1},{\texttt{Causilo-1.5-Light}},{\texttt{Seldon-mini}},{\texttt{KumoTabular-S}},{\texttt{TabPFNv3.5-Fast}},{\texttt{TabICLv2-TS}},{\texttt{TabPFNv2.5-TS}},{\texttt{SAITS}},{\texttt{BRITS}},{\texttt{Linear Interpolation}},{\texttt{Seasonal Naive}},{\texttt{LOCF}}}, y tick label style={font=\sffamily\scriptsize}, major y tick style={draw=none}, xtick={0,0.2,0.4,0.6,0.8}, xticklabels={0,0.2,0.4,0.6,0.8}, axis lines*=left, axis line style={black!45}, tick style={black!45}, xmajorgrids, grid style={black!7}, clip=false, tick label style={font=\sffamily\scriptsize}, label style={font=\sffamily\scriptsize}, title style={font=\sffamily\small}, xlabel={CRPS (lower is better)}, title={(a) Imputation accuracy}]
\fill[cfred] (axis cs:0,-0.34) rectangle (axis cs:0.2448,0.34);
\node[font=\sffamily\scriptsize\bfseries, text=red!80!black, anchor=west, inner sep=1.5pt] at (axis cs:0.2448,0) {0.245};
\fill[cfred!45] (axis cs:0,0.6599999999999999) rectangle (axis cs:0.2550,1.34);
\node[font=\sffamily\scriptsize, text=black!75, anchor=west, inner sep=1.5pt] at (axis cs:0.2550,1) {0.255};
\fill[cfblue!55] (axis cs:0,1.66) rectangle (axis cs:0.2654,2.34);
\node[font=\sffamily\scriptsize, text=black!75, anchor=west, inner sep=1.5pt] at (axis cs:0.2654,2) {0.265};
\fill[cfblue!55] (axis cs:0,2.66) rectangle (axis cs:0.2654,3.34);
\node[font=\sffamily\scriptsize, text=black!75, anchor=west, inner sep=1.5pt] at (axis cs:0.2654,3) {0.265};
\fill[cfblue!55] (axis cs:0,3.66) rectangle (axis cs:0.2709,4.34);
\node[font=\sffamily\scriptsize, text=black!75, anchor=west, inner sep=1.5pt] at (axis cs:0.2709,4) {0.271};
\fill[cfblue!55] (axis cs:0,4.66) rectangle (axis cs:0.2764,5.34);
\node[font=\sffamily\scriptsize, text=black!75, anchor=west, inner sep=1.5pt] at (axis cs:0.2764,5) {0.276};
\fill[cfblue!55] (axis cs:0,5.66) rectangle (axis cs:0.3010,6.34);
\node[font=\sffamily\scriptsize, text=black!75, anchor=west, inner sep=1.5pt] at (axis cs:0.3010,6) {0.301};
\fill[cfblue!55] (axis cs:0,6.66) rectangle (axis cs:0.3030,7.34);
\node[font=\sffamily\scriptsize, text=black!75, anchor=west, inner sep=1.5pt] at (axis cs:0.3030,7) {0.303};
\fill[black!62] (axis cs:0,7.66) rectangle (axis cs:0.5030,8.34);
\node[font=\sffamily\scriptsize, text=black!75, anchor=west, inner sep=1.5pt] at (axis cs:0.5030,8) {0.503};
\fill[black!62] (axis cs:0,8.66) rectangle (axis cs:0.6050,9.34);
\node[font=\sffamily\scriptsize, text=black!75, anchor=west, inner sep=1.5pt] at (axis cs:0.6050,9) {0.605};
\fill[black!25] (axis cs:0,9.66) rectangle (axis cs:0.6580,10.34);
\node[font=\sffamily\scriptsize, text=black!75, anchor=west, inner sep=1.5pt] at (axis cs:0.6580,10) {0.658};
\fill[black!25] (axis cs:0,10.66) rectangle (axis cs:0.7500,11.34);
\node[font=\sffamily\scriptsize, text=black!75, anchor=west, inner sep=1.5pt] at (axis cs:0.7500,11) {0.750};
\fill[black!25] (axis cs:0,11.66) rectangle (axis cs:0.7930,12.34);
\node[font=\sffamily\scriptsize, text=black!75, anchor=west, inner sep=1.5pt] at (axis cs:0.7930,12) {0.793};
\end{axis}
\begin{axis}[at={($(a.south east)+(2.05cm,0)$)}, anchor=south west, scale only axis, width=6.55cm, height=4.5cm, xmode=log, xmin=0.08, xmax=1200, xtick={0.1,1,10,100,1000}, xticklabels={0.1 ms,1 ms,10 ms,100 ms,1 s}, ymin=0.2, ymax=0.85, ytick={0.2,0.3,0.4,0.5,0.6,0.7,0.8}, axis lines*=left, axis line style={black!45}, tick style={black!45}, grid=major, grid style={black!7}, clip=false, tick label style={font=\sffamily\scriptsize}, label style={font=\sffamily\scriptsize}, title style={font=\sffamily\small}, yticklabels={0.2,0.3,0.4,0.5,0.6,0.7,0.8}, xlabel={median inference time per window (log scale)}, ylabel={CRPS (lower is better)}, title={(b) Accuracy--efficiency trade-off}]
\addplot[cfred!80!black, thick, opacity=0.55, forget plot] coordinates {(0.161,0.85) (0.161,0.658) (1.3,0.658) (1.3,0.2448) (1200,0.2448)};
\addplot[only marks, mark=*, mark size=1.60pt, cfblue!80, mark options={draw=white, line width=0.3pt}, forget plot] coordinates {(62.536,0.2654)};
\addplot[only marks, mark=*, mark size=1.60pt, cfblue!80, mark options={draw=white, line width=0.3pt}, forget plot] coordinates {(107.34,0.2654)};
\addplot[only marks, mark=*, mark size=1.60pt, cfblue!80, mark options={draw=white, line width=0.3pt}, forget plot] coordinates {(62.958,0.2709)};
\addplot[only marks, mark=*, mark size=1.60pt, cfblue!80, mark options={draw=white, line width=0.3pt}, forget plot] coordinates {(135.81,0.2764)};
\addplot[only marks, mark=*, mark size=1.60pt, cfblue!80, mark options={draw=white, line width=0.3pt}, forget plot] coordinates {(307,0.3010)};
\addplot[only marks, mark=*, mark size=1.60pt, cfblue!80, mark options={draw=white, line width=0.3pt}, forget plot] coordinates {(280,0.3030)};
\addplot[only marks, mark=*, mark size=1.60pt, black!62, mark options={draw=white, line width=0.3pt}, forget plot] coordinates {(13.3,0.5030)};
\addplot[only marks, mark=*, mark size=1.60pt, black!62, mark options={draw=white, line width=0.3pt}, forget plot] coordinates {(452,0.6050)};
\addplot[only marks, mark=*, mark size=1.60pt, black!35, mark options={draw=white, line width=0.3pt}, forget plot] coordinates {(0.161,0.6580)};
\addplot[only marks, mark=*, mark size=1.60pt, black!35, mark options={draw=white, line width=0.3pt}, forget plot] coordinates {(0.754,0.7500)};
\addplot[only marks, mark=*, mark size=1.60pt, black!35, mark options={draw=white, line width=0.3pt}, forget plot] coordinates {(0.558,0.7930)};
\addplot[only marks, mark=*, mark size=2.00pt, cfred!45, mark options={draw=white, line width=0.3pt}, forget plot] coordinates {(6.51,0.2550)};
\node[star, star points=5, star point ratio=2.25, fill=cfred, draw=white, line width=0.3pt, inner sep=1.70pt] at (axis cs:1.2997,0.2448) {};
\node[font=\sffamily\scriptsize\bfseries, text=red!80!black, anchor=south east, inner sep=0.6pt] at ([xshift=-3pt, yshift=2pt]axis cs:1.2997,0.2448) {\texttt{TS-ICL} v2};
\node[font=\sffamily\scriptsize, text=black!75, anchor=south, inner sep=0.6pt] at ([xshift=0pt, yshift=2.5pt]axis cs:6.51,0.2550) {\texttt{TS-ICL} v1};
\draw[black!35, very thin] (axis cs:62.536,0.2654) -- (axis cs:30,0.3450);
\node[font=\sffamily\scriptsize, text=black!75, anchor=south east, inner sep=0.8pt] at (axis cs:30,0.3450) {\texttt{Causilo-1.5-Light}};
\draw[black!35, very thin] (axis cs:107.34,0.2654) -- (axis cs:125,0.3450);
\node[font=\sffamily\scriptsize, text=black!75, anchor=south west, inner sep=0.8pt] at (axis cs:125,0.3450) {\texttt{Seldon-mini}};
\node[font=\sffamily\scriptsize, text=black!75, anchor=west, inner sep=0.6pt] at ([xshift=2.5pt, yshift=0pt]axis cs:13.3,0.5030) {\texttt{SAITS}};
\node[font=\sffamily\scriptsize, text=black!75, anchor=south, inner sep=0.6pt] at ([xshift=0pt, yshift=2.5pt]axis cs:452,0.6050) {\texttt{BRITS}};
\node[font=\sffamily\scriptsize, text=black!75, anchor=south west, inner sep=0.6pt] at ([xshift=1.5pt, yshift=1.5pt]axis cs:0.161,0.6580) {\texttt{Linear Interpolation}};
\node[font=\sffamily\scriptsize, text=black!75, anchor=west, inner sep=0.6pt] at ([xshift=2.5pt, yshift=0pt]axis cs:0.754,0.7500) {\texttt{Seasonal Naive}};
\node[font=\sffamily\scriptsize, text=black!75, anchor=east, inner sep=0.6pt] at ([xshift=-2.5pt, yshift=0pt]axis cs:0.558,0.7930) {\texttt{LOCF}};
\end{axis}
\node[anchor=north, font=\sffamily\scriptsize] at ([yshift=-3pt]current bounding box.south) {\tikz\node[star, star points=5, star point ratio=2.25, fill=cfred, inner sep=1.2pt]{};~\texttt{TS-ICL} v2\quad\tikz\fill[cfred!45] (0,0) rectangle (0.24,0.15);~\texttt{TS-ICL} v1\quad\tikz\fill[cfblue!55] (0,0) rectangle (0.24,0.15);~tabular foundation models\quad\tikz\fill[black!62] (0,0) rectangle (0.24,0.15);~supervised, trained per dataset\quad\tikz\fill[black!25] (0,0) rectangle (0.24,0.15);~classical methods\quad\tikz\draw[cfred!80!black, thick, opacity=0.55] (0,0) -- (0.45,0);~Pareto front};
\end{tikzpicture}
\caption{Imputation performance on \texttt{fm-impute-bench}, averaged over the 132 tasks: (a) aggregate CRPS; (b) CRPS against median inference time per window on a single H100, with the accuracy--efficiency Pareto front (solid); unlabeled points: other tabular foundation models. Detailed results in \cref{tab:imputation-aggregate}.}
\label{fig:imputation-fm}
\end{figure}
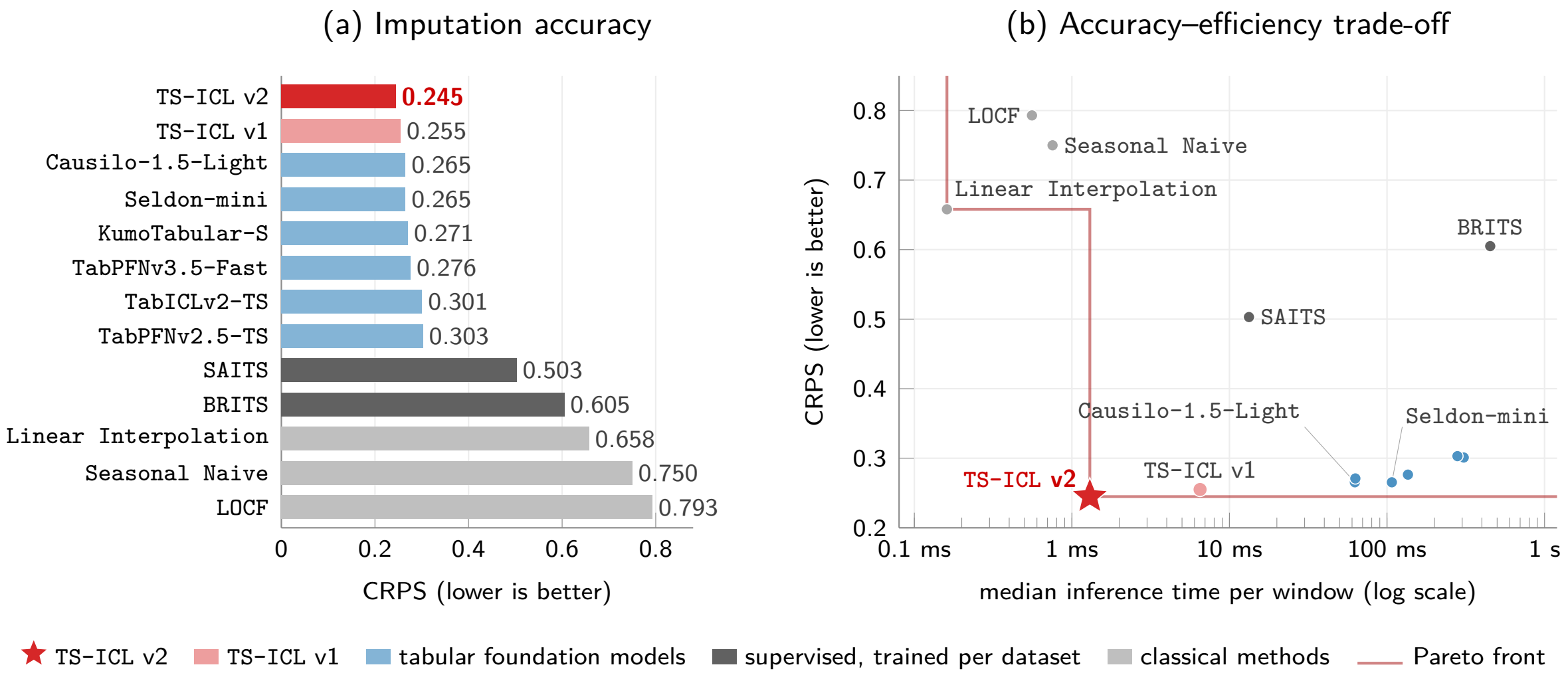

\paragraph{State-of-the-art zero-shot imputation.}
\texttt{TS-ICL} v2 achieves a CRPS of \fmImputeCRPS{} and an NMAE of \fmImputeNMAE{}, improving both metrics by \fmImputeGainVone{} over its predecessor (\cref{fig:imputation-fm}).
Both versions outperform all evaluated tabular foundation models in aggregate CRPS.
Compared with the strongest competitors, \texttt{Causilo-1.5-Light} and \texttt{Seldon-mini} (CRPS of 0.265), \texttt{TS-ICL} v2 reduces the CRPS by 8\%, winning on 128 and 127 of the 132 tasks, respectively.

\paragraph{Performance across missingness patterns.}
The advantage of \texttt{TS-ICL} v2 is largest on contiguous gaps: it outperforms each of the four recent tabular foundation models on all 66 tasks in this setting.
Its CRPS is 10\% lower than that of the strongest baseline (\texttt{Causilo-1.5-Light}), compared with 3\% under pointwise missingness (\texttt{Seldon-mini}).
Detailed results are provided in Appendix~\ref{app:fmimpute-details}.

\paragraph{Computational efficiency.}
With a median inference time of 1.3\,ms per window on a single H100, \texttt{TS-ICL} v2 is five times faster than v1 and 48 to 236 times faster than the evaluated tabular foundation models (\cref{fig:imputation-fm}).

% ---------------------------------------------------------------------------------------------------------------------
\subsection{Covariate-aware imputation of long missing periods}
\label{sec:imputation-long-gap}

Long missing periods are particularly challenging when surrounding observations provide little information about the dynamics within the gap.
Informative covariates can substantially reduce this uncertainty.

On the French regional energy data introduced in Appendix~\ref{app:fc-irrelevant}, an entire week of wind power production is masked within a three-month series.
Across 60 randomly selected weeks, conditioning on wind speed at 100\,m reduces the NMAE of \texttt{TS-ICL} v2 from 0.65 to 0.22, compared with 0.25 for \texttt{TS-ICL} v1 using the same covariate.
The predicted 10--90\% interval covers 82\% of the masked observations.

\begin{figure}[h!]
\centering
% generated by scripts/make_figures.py long_gap from data/long_gap_example.json (scripts/long_gap_example.py, final imputer;
% example = case whose NMAE with the covariate is closest to the median of the 60)
\input{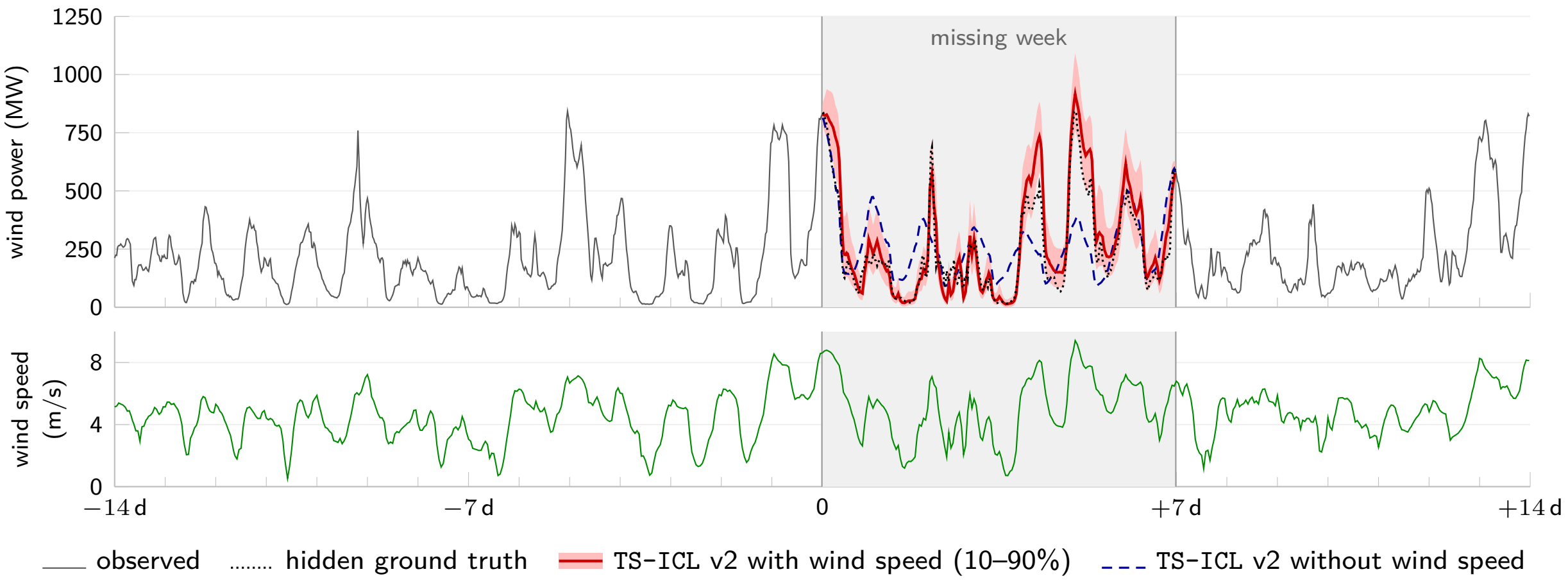}
\caption{A missing week of hourly wind power production in Nouvelle-Aquitaine (shaded), imputed by \texttt{TS-ICL} v2 with and without the wind speed at 100\,m (bottom). Median case of the 60 weeks by NMAE with the covariate: 0.21, against 0.40 without (\texttt{TS-ICL} v1 with the covariate: 0.23).}
\label{fig:imputation-long-gap}
\end{figure}

Without wind speed, the predicted median primarily reflects the typical production level.
Conditioning on wind speed enables the model to reconstruct the wind-driven dynamics throughout the missing week (\cref{fig:imputation-long-gap}).

% ---------------------------------------------------------------------------------------------------------------------
\subsection{Additional imputation results}
\label{sec:imputation-more}

Additional experiments in Appendix~\ref{app:imputation} investigate imputation performance across datasets and masking scenarios, and extend imputation to counterfactual estimation.

\begin{itemize}[leftmargin=*, itemsep=1pt, topsep=2pt]

\item \textbf{Dataset-level performance and missingness patterns} (Appendix~\ref{app:fmimpute-details}).
The CRPS ranges from below 0.14 on aggregated electricity loads and traffic to approximately 0.5 on household consumption, where individual consumption events are difficult to infer from the observed context.

\item \textbf{Counterfactual estimation} (Appendix~\ref{sec:imputation-counterfactual}).
Beyond missing data reconstruction, imputation can estimate what a time series would have been in the absence of an event, a central problem in energy applications such as power generation curtailment or demand response.
On masked periods of French regional energy data, \texttt{TS-ICL} v2 reduces the NMAE from 0.240 to 0.197 for wind production, relative to a power curve, and from 0.024 to 0.013 for evening load peaks, relative to an adjusted load baseline.
It also outperforms forecasts that use the same covariates but only the observations preceding the masked period.

\item \textbf{Probabilistic imputation examples} (Appendix~\ref{app:imputation-examples}).
The predicted distributions reflect the uncertainty associated with missing observations: narrow prediction intervals on the regular daily cycles of road occupancy, and wider intervals on individual household series with less predictable consumption events.

\end{itemize}

\paragraph{Overall.}
\texttt{TS-ICL} v2 advances the state of the art in zero-shot imputation, combining consistent gains across masking scenarios with low inference cost.
Its ability to condition on informative covariates extends its applicability to long missing periods and to retrospective estimation in energy systems, evaluated on masked periods with known ground truth.

\section{Conclusion}
\label{sec:conclusion}

\texttt{TS-ICL} v2 advances time-indexed in-context learning as a unified framework for time series modeling.
It delivers competitive zero-shot forecasting performance across benchmarks, exhibits strong robustness to incomplete observations and irrelevant covariates, and sets a new state of the art in zero-shot imputation.
Beyond these tasks, its frozen representations, combined with random convolutions and a ridge classifier, achieve the best mean rank among 33 classifiers on the UCR time series classification archive and significantly outperform \texttt{HIVE-COTE 2} at a fraction of its computational cost.
These results highlight the potential of time-indexed in-context learning not only for predicting unobserved values, but also for learning general-purpose time series representations.

\paragraph{Limitations.}
Despite these advances, several limitations remain:
\begin{enumerate*}[(i)]
    \item \textit{Forecasting accuracy.}
    State-of-the-art patch-based models remain ahead on several long-horizon forecasting tasks at hourly frequency, particularly in energy, transport and cloud operations (Appendix~\ref{app:fc-strengths}).
    \item \textit{Representation generalization.}
    Frozen representations remain less effective on long spectral series and potentially on high-dimensional multivariate series, where covariate selection limits the cross-channel information available to the model (Appendix~\ref{app:classification}).
    \item \textit{Task unification.}
    Forecasting and imputation share the same architecture and formulation but still rely on separately trained models.
    \item \textit{Irregular sampling.}
    Although the time-indexed formulation naturally accommodates arbitrary timestamps, its evaluation is restricted to regularly sampled series with missing observations.
    Generalization to genuinely irregular and event-based series remains unexplored.
    \item \textit{Context scalability.}
    The timestamp-level tokenization preserves temporal granularity but incurs quadratic attention cost in the context length, limiting computational efficiency relative to patch-based models on long sequences.
    Training contexts are currently capped at \maxContext{} steps.
\end{enumerate*}

\paragraph{Future work.}
Three directions emerge from these results:
\begin{enumerate*}[(i)]
    \item enriching the synthetic prior, particularly the mechanisms governing cross-variate dependencies, to further improve zero-shot generalization;
    \item developing more efficient in-context regressors, potentially leveraging subquadratic architectures recently explored for tabular foundation models, to scale timestamp-level modeling to substantially longer contexts;
    \item extending the use of frozen time series representations to downstream tasks beyond classification, including extrinsic regression, anomaly detection and segmentation.
\end{enumerate*}
\section*{Acknowledgements}

The authors thank the creators and maintainers of \texttt{fev-bench}~\citep{shchur2025fev}, \texttt{GIFT-Eval}~\citep{aksu2024gift}, \texttt{TIME}~\citep{qiao2026sTIME}, \texttt{fm-impute-bench}, the UCR~\citep{dau2019ucr} and UEA~\citep{bagnall2018uea} archives, \texttt{tsml-eval}~\citep{middlehurst2024bake}, \texttt{aeon}~\citep{middlehurst2024aeon}, \texttt{PyTorch}~\citep{paszke2019pytorch} and \texttt{scikit-learn}~\citep{scikit-learn}.

Special thanks go to Adrien Petralia for his contributions to the original \texttt{TS-ICL} and to Mariia Baranova for her careful review of this report.

% \vspace{\stretch{1}}
% \begin{center}
% \includegraphics[width=0.4\linewidth]{Materials/figures/logo_tsicl_v2.png}   % code/linkedin_gif/logo.py
% \end{center}
% \vspace{\stretch{1}}
\clearpage

\bibliography{references}

\begin{thebibliography}{96}
\providecommand{\natexlab}[1]{#1}
\providecommand{\url}[1]{\texttt{#1}}
\expandafter\ifx\csname urlstyle\endcsname\relax
  \providecommand{\doi}[1]{doi: #1}\else
  \providecommand{\doi}{doi: \begingroup \urlstyle{rm}\Url}\fi

\bibitem[{Abel AI Lab}(2026)]{simons2026}
{Abel AI Lab}.
\newblock Simons: Building open time series foundation models through auto-research, 2026.
\newblock URL \url{https://github.com/Abel-ai-lab/Simons}.

\bibitem[Aksu et~al.(2024)Aksu, Woo, Liu, Liu, Liu, Savarese, Xiong, and Sahoo]{aksu2024gift}
Taha Aksu, Gerald Woo, Juncheng Liu, Xu~Liu, Chenghao Liu, Silvio Savarese, Caiming Xiong, and Doyen Sahoo.
\newblock {GIFT-Eval}: A benchmark for general time series forecasting model evaluation.
\newblock In \emph{NeurIPS Workshop on Time Series in the Age of Large Models}, 2024.
\newblock URL \url{https://openreview.net/forum?id=Z2cMOOANFX}.

\bibitem[Allioux \& Goude(2026)Allioux and Goude]{force2026}
Yann Allioux and Yannig Goude.
\newblock {FORCE} dataset: {French} open research catalogue of energy, 2026 snapshot.
\newblock Zenodo, 2026.
\newblock URL \url{https://doi.org/10.5281/zenodo.21109134}.

\bibitem[Angebault et~al.(2026)Angebault, Atienza, Cancedda, Fouch{\'e}, Gobbi, Iakovleva, Makaroff, Nahmias, Novello, and Pasquiou]{angebault2026seldon}
Stanislas Angebault, Nicolas Atienza, Nicola Cancedda, Aziz Fouch{\'e}, Salom{\'e} Gobbi, Ekaterina Iakovleva, Nicolas Makaroff, Arthur Nahmias, Paul Novello, and Alexandre Pasquiou.
\newblock {Seldon TFM family: Seldon-Mini, Seldon and Seldon+}.
\newblock \emph{arXiv preprint arXiv:2611.32257}, 2026.

\bibitem[Ansari et~al.(2024)Ansari, Stella, T{\"{u}}rkmen, Zhang, Mercado, Shen, Shchur, Rangapuram, Pineda{-}Arango, Kapoor, et~al.]{Chronosv1}
Abdul~Fatir Ansari, Lorenzo Stella, Ali~Caner T{\"{u}}rkmen, Xiyuan Zhang, Pedro Mercado, Huibin Shen, Oleksandr Shchur, Syama~Sundar Rangapuram, Sebastian Pineda{-}Arango, Shubham Kapoor, et~al.
\newblock Chronos: Learning the language of time series.
\newblock \emph{Transactions on Machine Learning Research}, 2024.

\bibitem[Ansari et~al.(2025)Ansari, Shchur, K{\"u}ken, Auer, Han, Mercado, Rangapuram, Shen, Stella, Zhang, et~al.]{ansari2024chronos2}
Abdul~Fatir Ansari, Oleksandr Shchur, Jaris K{\"u}ken, Andreas Auer, Boran Han, Pedro Mercado, Syama~Sundar Rangapuram, Huibin Shen, Lorenzo Stella, Xiyuan Zhang, et~al.
\newblock Chronos-2: From univariate to universal forecasting.
\newblock \emph{arXiv preprint arXiv:2510.15821}, 2025.

\bibitem[Ashok et~al.(2026)Ashok, Parmar, Goyal, Mishra, Li, Rish, Drouin, and Yoon]{ashok2026whatif}
Arjun Ashok, Mihir Parmar, Palash Goyal, Bhavana~Dalvi Mishra, Chun-Liang Li, Irina Rish, Alexandre Drouin, and Jinsung Yoon.
\newblock {WhatIf-Bench}: Benchmarking intervention-aware time series forecasting.
\newblock \emph{arXiv preprint arXiv:2610.26582}, 2026.

\bibitem[Auer et~al.(2025{\natexlab{a}})Auer, Klotz, B{\"o}ck, and Hochreiter]{auer2025forecastingfeatures}
Andreas Auer, Daniel Klotz, Sebastian B{\"o}ck, and Sepp Hochreiter.
\newblock Pre-trained forecasting models: Strong zero-shot feature extractors for time series classification.
\newblock In \emph{NeurIPS 2025 Workshop on Recent Advances in Time Series Foundation Models (BERT$^2$S)}, 2025{\natexlab{a}}.
\newblock URL \url{https://arxiv.org/abs/2510.26777}.

\bibitem[Auer et~al.(2025{\natexlab{b}})Auer, Podest, Klotz, B{\"o}ck, Klambauer, and Hochreiter]{auer2025tirex}
Andreas Auer, Patrick Podest, Daniel Klotz, Sebastian B{\"o}ck, G{\"u}nter Klambauer, and Sepp Hochreiter.
\newblock {TiRex}: Zero-shot forecasting across long and short horizons with enhanced in-context learning.
\newblock In \emph{The Thirty-ninth Annual Conference on Neural Information Processing Systems}, 2025{\natexlab{b}}.

\bibitem[Bagnall et~al.(2018)Bagnall, Dau, Lines, Flynn, Large, Bostrom, Southam, and Keogh]{bagnall2018uea}
Anthony Bagnall, Hoang~Anh Dau, Jason Lines, Michael Flynn, James Large, Aaron Bostrom, Paul Southam, and Eamonn Keogh.
\newblock The {UEA} multivariate time series classification archive, 2018.
\newblock \emph{arXiv preprint arXiv:1811.00075}, 2018.

\bibitem[Bengio et~al.(2009)Bengio, Louradour, Collobert, and Weston]{bengio2009curriculum}
Yoshua Bengio, J{\'e}r{\^o}me Louradour, Ronan Collobert, and Jason Weston.
\newblock Curriculum learning.
\newblock In \emph{Proceedings of the 26th International Conference on Machine Learning}, pp.\  41--48, 2009.

\bibitem[Berndt et~al.(2026)Berndt, Yang, Nardi, Lim, Shears, and Walker]{ciproto}
Torben Berndt, Lingyi Yang, Federico Nardi, Yi~Heng Lim, AJ~Shears, and Benjamin Walker.
\newblock Time flies when you parallelise: {Pareto}-efficient time series foundation models with linear recurrences.
\newblock \emph{arXiv preprint arXiv:2611.16934}, 2026.

\bibitem[Berthelier et~al.(2026)Berthelier, Baranova, Pantea, Naour, Petralia, Nabil, and Palpanas]{berthelier2026simple}
Gaspard Berthelier, Mariia Baranova, Andrei-Tiberiu Pantea, Etienne~Le Naour, Adrien Petralia, Tahar Nabil, and Themis Palpanas.
\newblock Investigating simple target-covariate relationships for {Chronos-2} and {TabPFN-TS}.
\newblock \emph{arXiv preprint arXiv:2605.12200}, 2026.

\bibitem[Cabello et~al.(2024)Cabello, Naghizade, Qi, and Kulik]{cabello2024rstsf}
Nestor Cabello, Elham Naghizade, Jianzhong Qi, and Lars Kulik.
\newblock Fast, accurate and explainable time series classification through randomization.
\newblock \emph{Data Mining and Knowledge Discovery}, 38:\penalty0 748--811, 2024.

\bibitem[Cao et~al.(2018)Cao, Wang, Li, Zhou, Li, and Li]{cao2018brits}
Wei Cao, Dong Wang, Jian Li, Hao Zhou, Yitan Li, and Lei Li.
\newblock {BRITS}: bidirectional recurrent imputation for time series.
\newblock In \emph{Advances in Neural Information Processing Systems}, volume~31, 2018.

\bibitem[{CelMind Labs}(2026)]{tsfmone}
{CelMind Labs}.
\newblock {Predict.ai TSFM-1}.
\newblock Hugging Face model card, 2026.
\newblock URL \url{https://huggingface.co/CelMind/predict-ai-tsfm-1}.

\bibitem[Cho et~al.(2026)Cho, Jeong, Lee, Lee, and Yoo]{cho2026causilo}
Minyong Cho, Minho Jeong, Dooho Lee, Jinmo Lee, and Jaemin Yoo.
\newblock Causilo technical report.
\newblock \emph{arXiv preprint arXiv:2609.22866}, 2026.

\bibitem[{Chronos Team}(2026)]{chronos3}
{Chronos Team}.
\newblock Introducing {Chronos-3}: Steering forecasts with natural language.
\newblock Amazon Science blog, December 2026.
\newblock URL \url{https://www.amazon.science/blog/introducing-chronos-3-steering-forecasts-with-natural-language}.

\bibitem[Cohen et~al.(2025)Cohen, Khwaja, Doubli, Lemaachi, Lettieri, Masson, Miccinilli, Ram{\'e}, Ren, Rostamizadeh, et~al.]{TOTO2025}
Ben Cohen, Emaad Khwaja, Youssef Doubli, Salahidine Lemaachi, Chris Lettieri, Charles Masson, Hugo Miccinilli, Elise Ram{\'e}, Qiqi Ren, Afshin Rostamizadeh, et~al.
\newblock This time is different: An observability perspective on time series foundation models.
\newblock In \emph{The Thirty-ninth Annual Conference on Neural Information Processing Systems}, 2025.

\bibitem[Cupr(2026)]{zitra}
Tomas Cupr.
\newblock {Zitra-Core-3.5}: Compact {256M} {Apache-2.0} distilled zero-shot probabilistic time-series forecaster, 2026.
\newblock URL \url{https://huggingface.co/tomcupr/Zitra-Core-3.5}.

\bibitem[Das et~al.(2024)Das, Kong, Sen, and Zhou]{TimesFM}
Abhimanyu Das, Weihao Kong, Rajat Sen, and Yichen Zhou.
\newblock A decoder-only foundation model for time-series forecasting.
\newblock In \emph{Proceedings of the 41st International Conference on Machine Learning}, 2024.

\bibitem[Dau et~al.(2019)Dau, Bagnall, Kamgar, Yeh, Zhu, Gharghabi, Ratanamahatana, and Keogh]{dau2019ucr}
Hoang~Anh Dau, Anthony~J. Bagnall, Kaveh Kamgar, Chin{-}Chia~Michael Yeh, Yan Zhu, Shaghayegh Gharghabi, Chotirat~Ann Ratanamahatana, and Eamonn~J. Keogh.
\newblock The {UCR} time series archive.
\newblock \emph{{IEEE/CAA} Journal of Automatica Sinica}, 6\penalty0 (6):\penalty0 1293--1305, 2019.
\newblock \doi{10.1109/jas.2019.1911747}.

\bibitem[Dempster et~al.(2020)Dempster, Petitjean, and Webb]{DBLP:journals/datamine/DempsterPW20}
Angus Dempster, Fran{\c{c}}ois Petitjean, and Geoffrey~I. Webb.
\newblock {ROCKET:} exceptionally fast and accurate time series classification using random convolutional kernels.
\newblock \emph{Data Mining and Knowledge Discovery}, 34\penalty0 (5):\penalty0 1454--1495, 2020.
\newblock \doi{10.1007/s10618-020-00701-z}.

\bibitem[Dempster et~al.(2021)Dempster, Schmidt, and Webb]{dempster2021minirocket}
Angus Dempster, Daniel~F. Schmidt, and Geoffrey~I. Webb.
\newblock {MiniRocket}: A very fast (almost) deterministic transform for time series classification.
\newblock In \emph{Proceedings of the 27th ACM SIGKDD Conference on Knowledge Discovery and Data Mining}, pp.\  248--257, 2021.

\bibitem[Dempster et~al.(2023)Dempster, Schmidt, and Webb]{dempster2023hydra}
Angus Dempster, Daniel~F Schmidt, and Geoffrey~I Webb.
\newblock {Hydra}: Competing convolutional kernels for fast and accurate time series classification.
\newblock \emph{Data Mining and Knowledge Discovery}, 37\penalty0 (5):\penalty0 1779--1805, 2023.

\bibitem[Dempster et~al.(2024)Dempster, Schmidt, and Webb]{dempster2024quant}
Angus Dempster, Daniel~F. Schmidt, and Geoffrey~I. Webb.
\newblock {QUANT}: a minimalist interval method for time series classification.
\newblock \emph{Data Mining and Knowledge Discovery}, 38:\penalty0 2377--2402, 2024.

\bibitem[Du et~al.(2023)Du, C{\^o}t{\'e}, and Liu]{du2023saits}
Wenjie Du, David C{\^o}t{\'e}, and Yan Liu.
\newblock {SAITS}: Self-attention-based imputation for time series.
\newblock \emph{Expert Systems with Applications}, 219:\penalty0 119619, 2023.
\newblock \doi{10.1016/j.eswa.2023.119619}.

\bibitem[Fang et~al.(2026)Fang, Xie, Cai, Zheng, Li, Zhang, Pan, Palpanas, and Hao]{chorustic2026}
Juntao Fang, Shifeng Xie, Ruichu Cai, Shengji Zheng, Zijian Li, Keli Zhang, Lujia Pan, Themis Palpanas, and Zhifeng Hao.
\newblock {ChorusTIC}: Training-free multivariate time series classification via chorus in-context learning.
\newblock \emph{arXiv preprint arXiv:2608.24033}, 2026.

\bibitem[Faouzi(2026)]{tiger2026}
Johann Faouzi.
\newblock {TIGER}: Time-series classification with in-context-learning gated ensemble of representations.
\newblock \emph{arXiv preprint arXiv:2610.06156}, 2026.

\bibitem[Feofanov et~al.(2026{\natexlab{a}})]{feofanov2025mantis}
Vasilii Feofanov et~al.
\newblock {Mantis}: Lightweight foundation model for time series classification.
\newblock In \emph{Proceedings of the 43rd International Conference on Machine Learning}, volume 306 of \emph{Proceedings of Machine Learning Research}, 2026{\natexlab{a}}.

\bibitem[Feofanov et~al.(2026{\natexlab{b}})]{feofanov2026mantisv2}
Vasilii Feofanov et~al.
\newblock {MantisV2}: Closing the zero-shot gap in time series classification with synthetic data and test-time strategies.
\newblock \emph{arXiv preprint arXiv:2602.17868}, 2026{\natexlab{b}}.

\bibitem[Garg et~al.(2022)Garg, Tsipras, Liang, and Valiant]{garg2022what}
Shivam Garg, Dimitris Tsipras, Percy~S Liang, and Gregory Valiant.
\newblock What can transformers learn in-context? {A} case study of simple function classes.
\newblock In \emph{Advances in Neural Information Processing Systems}, volume~35, pp.\  30583--30598, 2022.

\bibitem[Graf et~al.(2026)Graf, Ortner, Wo{\'z}niak, and Pantazi]{graf2026flowstate}
Lars Graf, Thomas Ortner, Stanis{\l}aw Wo{\'z}niak, and Angeliki Pantazi.
\newblock {FlowState}: Sampling-rate-equivariant time-series forecasting.
\newblock In \emph{Proceedings of the 43rd International Conference on Machine Learning}, volume 306 of \emph{Proceedings of Machine Learning Research}, pp.\  36584--36609, 2026.

\bibitem[Guillaume et~al.(2022)Guillaume, Vrain, and Elloumi]{guillaume2022rdst}
Antoine Guillaume, Christel Vrain, and Wael Elloumi.
\newblock Random dilated shapelet transform: A new approach for time series shapelets.
\newblock In \emph{Pattern Recognition and Artificial Intelligence (ICPRAI)}, pp.\  653--664, 2022.

\bibitem[{H2O.ai}(2026)]{timeh2o2026}
{H2O.ai}.
\newblock {TimeH2O}: Compact foundation models for time series forecasting.
\newblock H2O.ai blog, October 2026.
\newblock URL \url{https://h2o.ai/blog/2026/timeh2o-foundation-models}.

\bibitem[Hersbach et~al.(2020)Hersbach, Bell, Berrisford, Hirahara, Hor{\'a}nyi, Mu{\~n}oz-Sabater, et~al.]{hersbach2020era5}
Hans Hersbach, Bill Bell, Paul Berrisford, Shoji Hirahara, Andr{\'a}s Hor{\'a}nyi, Joaqu{\'\i}n Mu{\~n}oz-Sabater, et~al.
\newblock The {ERA5} global reanalysis.
\newblock \emph{Quarterly Journal of the Royal Meteorological Society}, 146\penalty0 (730):\penalty0 1999--2049, 2020.

\bibitem[Hills et~al.(2014)Hills, Lines, Baranauskas, Mapp, and Bagnall]{hills2014shapelet}
Jon Hills, Jason Lines, Edgaras Baranauskas, James Mapp, and Anthony Bagnall.
\newblock Classification of time series by shapelet transformation.
\newblock \emph{Data Mining and Knowledge Discovery}, 28\penalty0 (4):\penalty0 851--881, 2014.

\bibitem[Hollmann et~al.(2023)Hollmann, M{\"u}ller, Eggensperger, and Hutter]{hollmann2022tabpfn}
Noah Hollmann, Samuel M{\"u}ller, Katharina Eggensperger, and Frank Hutter.
\newblock {TabPFN}: A transformer that solves small tabular classification problems in a second.
\newblock In \emph{The Eleventh International Conference on Learning Representations}, 2023.

\bibitem[Hollmann et~al.(2025)Hollmann, M{\"u}ller, Purucker, Krishnakumar, K{\"o}rfer, Hoo, Schirrmeister, and Hutter]{hollmann2025accurate}
Noah Hollmann, Samuel M{\"u}ller, Lennart Purucker, Arjun Krishnakumar, Max K{\"o}rfer, Shi~Bin Hoo, Robin~Tibor Schirrmeister, and Frank Hutter.
\newblock Accurate predictions on small data with a tabular foundation model.
\newblock \emph{Nature}, 637\penalty0 (8045):\penalty0 319--326, 2025.

\bibitem[Hoo et~al.(2025)Hoo, M{\"u}ller, Salinas, and Hutter]{hoo2024tables2time}
Shi~Bin Hoo, Samuel M{\"u}ller, David Salinas, and Frank Hutter.
\newblock From tables to time: Extending {TabPFN-v2} to time series forecasting.
\newblock \emph{arXiv preprint arXiv:2501.02945}, 2025.

\bibitem[Hu et~al.(2024)]{hu2024minicpm}
Shengding Hu et~al.
\newblock {MiniCPM}: Unveiling the potential of small language models with scalable training strategies.
\newblock \emph{arXiv preprint arXiv:2404.06395}, 2024.

\bibitem[Ismail-Fawaz et~al.(2022)Ismail-Fawaz, Devanne, Weber, and Forestier]{ismailfawaz2022hinception}
Ali Ismail-Fawaz, Maxime Devanne, Jonathan Weber, and Germain Forestier.
\newblock Deep learning for time series classification using new hand-crafted convolution filters.
\newblock In \emph{IEEE International Conference on Big Data}, pp.\  972--981, 2022.

\bibitem[Ismail-Fawaz et~al.(2023)Ismail-Fawaz, Devanne, Berretti, Weber, and Forestier]{ismailfawaz2023lite}
Ali Ismail-Fawaz, Maxime Devanne, Stefano Berretti, Jonathan Weber, and Germain Forestier.
\newblock {LITE}: Light inception with boosting techniques for time series classification.
\newblock In \emph{IEEE International Conference on Data Science and Advanced Analytics (DSAA)}, 2023.

\bibitem[Ismail~Fawaz et~al.(2020)Ismail~Fawaz, Lucas, Forestier, Pelletier, Schmidt, Weber, Webb, Idoumghar, Muller, and Petitjean]{ismail2020inceptiontime}
Hassan Ismail~Fawaz, Benjamin Lucas, Germain Forestier, Charlotte Pelletier, Daniel~F Schmidt, Jonathan Weber, Geoffrey~I Webb, Lhassane Idoumghar, Pierre-Alain Muller, and Fran{\c{c}}ois Petitjean.
\newblock {InceptionTime}: Finding {AlexNet} for time series classification.
\newblock \emph{Data Mining and Knowledge Discovery}, 34\penalty0 (6):\penalty0 1936--1962, 2020.

\bibitem[Jaegle et~al.(2021)Jaegle, Gimeno, Brock, Vinyals, Zisserman, and Carreira]{jaegle2021perceiver}
Andrew Jaegle, Felix Gimeno, Andy Brock, Oriol Vinyals, Andrew Zisserman, and Joao Carreira.
\newblock Perceiver: General perception with iterative attention.
\newblock In \emph{International Conference on Machine Learning}, pp.\  4651--4664, 2021.

\bibitem[J{\"a}ger et~al.(2026)J{\"a}ger, Erickson, Grinsztajn, Birkel, Fl{\"o}ge, Key, Kaya, K{\"u}bler, Frankel, Schr{\"o}der, et~al.]{jager2026tabpfn}
Benjamin J{\"a}ger, Nick Erickson, L{\'e}o Grinsztajn, Felix Birkel, Klemens Fl{\"o}ge, Oscar Key, K{\"u}r{\c{s}}at Kaya, Jonas K{\"u}bler, Ad{\`e}le Frankel, Tobias Schr{\"o}der, et~al.
\newblock {TabPFN-3.5}: Technical report.
\newblock \emph{arXiv preprint arXiv:2609.17895}, 2026.

\bibitem[Jain \& Sen(2026)Jain and Sen]{timesfm3}
Ayush Jain and Rajat Sen.
\newblock {TimesFM-3}: A zero-shot foundation model for multivariate forecasting.
\newblock Google Research blog, August 2026.
\newblock URL \url{https://research.google/blog/timesfm-3-a-zero-shot-foundation-model-for-multivariate-forecasting/}.

\bibitem[Jordan et~al.(2024)Jordan, Jin, Boza, You, Cesista, Newhouse, and Bernstein]{jordan2024muon}
Keller Jordan, Yuchen Jin, Vlado Boza, Jiacheng You, Franz Cesista, Laker Newhouse, and Jeremy Bernstein.
\newblock Muon: An optimizer for hidden layers in neural networks, 2024.
\newblock URL \url{https://kellerjordan.github.io/posts/muon/}.

\bibitem[Khwaja et~al.(2026)Khwaja, Lettieri, Woo, Belouadah, Cenac, Jarry, Paquin, Zhao, Zhukov, Abou-Amal, et~al.]{toto2}
Emaad Khwaja, Chris Lettieri, Gerald Woo, Eden Belouadah, Marc Cenac, Guillaume Jarry, Enguerrand Paquin, Xunyi Zhao, Viktoriya Zhukov, Othmane Abou-Amal, et~al.
\newblock {Toto 2.0}: Time series forecasting enters the scaling era.
\newblock \emph{arXiv preprint arXiv:2605.20119}, 2026.

\bibitem[K{\"u}ken et~al.(2026)K{\"u}ken, Hoo, Mr{\'a}z, Hutter, and Purucker]{kuken2026timee}
Jaris K{\"u}ken, Shi~Bin Hoo, Martin Mr{\'a}z, Frank Hutter, and Lennart Purucker.
\newblock {TimEE}: End-to-end time series classification via in-context learning.
\newblock \emph{arXiv preprint arXiv:2607.07500}, 2026.

\bibitem[Lam et~al.(2015)Lam, Pitrou, and Seibert]{lam2015numba}
Siu~Kwan Lam, Antoine Pitrou, and Stanley Seibert.
\newblock Numba: A {LLVM}-based {Python} {JIT} compiler.
\newblock In \emph{Proceedings of the Second Workshop on the LLVM Compiler Infrastructure in HPC}, pp.\  1--6, 2015.

\bibitem[Le~Naour et~al.(2024)Le~Naour, Serrano, Migus, Yin, Agoua, Baskiotis, Gallinari, and Guigue]{naour2023time}
Etienne Le~Naour, Louis Serrano, L{\'e}on Migus, Yuan Yin, Ghislain Agoua, Nicolas Baskiotis, Patrick Gallinari, and Vincent Guigue.
\newblock Time series continuous modeling for imputation and forecasting with implicit neural representations.
\newblock \emph{Transactions on Machine Learning Research}, 2024.
\newblock URL \url{https://openreview.net/forum?id=P1vzXDklar}.

\bibitem[Le~Naour et~al.(2026{\natexlab{a}})Le~Naour, Nabil, and Petralia]{lenaour2026tsicl}
Etienne Le~Naour, Tahar Nabil, and Adrien Petralia.
\newblock {TS-ICL}: A flexible time-indexed foundation model for time series via in-context learning.
\newblock In \emph{Advances in Neural Information Processing Systems}, 2026{\natexlab{a}}.

\bibitem[Le~Naour et~al.(2026{\natexlab{b}})Le~Naour, Nabil, Petralia, and Agoua]{TSFMImputationBenchmark}
Etienne Le~Naour, Tahar Nabil, Adrien Petralia, and Ghislain Agoua.
\newblock Are time-indexed foundation models the future of time series imputation?
\newblock \emph{Transactions on Machine Learning Research}, 2026{\natexlab{b}}.
\newblock URL \url{https://openreview.net/forum?id=cTk56KpsP5}.

\bibitem[Li et~al.(2026)Li, Liu, Liang, Chen, and Zhao]{li2025normuon}
Zichong Li, Liming Liu, Chen Liang, Weizhu Chen, and Tuo Zhao.
\newblock {NorMuon}: Making {Muon} more efficient and scalable.
\newblock In \emph{Proceedings of the 43rd International Conference on Machine Learning}, volume 306 of \emph{Proceedings of Machine Learning Research}, pp.\  68514--68533, 2026.

\bibitem[Lines et~al.(2018)Lines, Taylor, and Bagnall]{lines2018hive}
Jason Lines, Sarah Taylor, and Anthony Bagnall.
\newblock Time series classification with {HIVE-COTE}: The hierarchical vote collective of transformation-based ensembles.
\newblock \emph{ACM Transactions on Knowledge Discovery from Data}, 12\penalty0 (5):\penalty0 52, 2018.

\bibitem[Liu et~al.(2025)Liu, Aksu, Liu, Liu, Yan, Pham, Savarese, Sahoo, Xiong, and Li]{liu2025moirai}
Chenghao Liu, Taha Aksu, Juncheng Liu, Xu~Liu, Hanshu Yan, Quang Pham, Silvio Savarese, Doyen Sahoo, Caiming Xiong, and Junnan Li.
\newblock Moirai 2.0: When less is more for time series forecasting.
\newblock \emph{arXiv preprint arXiv:2511.11698}, 2025.

\bibitem[Loshchilov \& Hutter(2019)Loshchilov and Hutter]{loshchilov2019adamw}
Ilya Loshchilov and Frank Hutter.
\newblock Decoupled weight decay regularization.
\newblock In \emph{International Conference on Learning Representations}, 2019.

\bibitem[Lubba et~al.(2019)Lubba, Sethi, Knaute, Schultz, Fulcher, and Jones]{lubba2019catch22}
Carl~H. Lubba, Sarab~S. Sethi, Philip Knaute, Simon~R. Schultz, Ben~D. Fulcher, and Nick~S. Jones.
\newblock catch22: {CAnonical} time-series {CHaracteristics}.
\newblock \emph{Data Mining and Knowledge Discovery}, 33\penalty0 (6):\penalty0 1821--1852, 2019.

\bibitem[Lucas et~al.(2019)Lucas, Shifaz, Pelletier, O'Neill, Zaidi, Goethals, Petitjean, and Webb]{lucas2019proximity}
Benjamin Lucas, Ahmed Shifaz, Charlotte Pelletier, Lachlan O'Neill, Nayyar Zaidi, Bart Goethals, Fran{\c{c}}ois Petitjean, and Geoffrey~I. Webb.
\newblock Proximity forest: an effective and scalable distance-based classifier for time series.
\newblock \emph{Data Mining and Knowledge Discovery}, 33\penalty0 (3):\penalty0 607--635, 2019.

\bibitem[Mathieu et~al.(2011)Mathieu, Price, Kiliccote, and Piette]{mathieu2011quantifying}
Johanna~L. Mathieu, Phillip~N. Price, Sila Kiliccote, and Mary~Ann Piette.
\newblock Quantifying changes in building electricity use, with application to demand response.
\newblock \emph{IEEE Transactions on Smart Grid}, 2\penalty0 (3):\penalty0 507--518, 2011.

\bibitem[Meyer et~al.(2026)Meyer, Sole, Xiang, Li, Franceschino, Quera-Bofarull, Scholl, Fainberg, and N{\'e}giar]{meyer2026t0}
Lucas Meyer, Claudio Sole, Huikan Xiang, Nicolas Li, Lucas Franceschino, Arnau Quera-Bofarull, Maarten~P. Scholl, Joachim Fainberg, and Geoffrey N{\'e}giar.
\newblock $t_0$: A time-series foundation model for forecasting with context.
\newblock \emph{arXiv preprint arXiv:2609.24559}, 2026.

\bibitem[Middlehurst \& Bagnall(2022)Middlehurst and Bagnall]{middlehurst2022freshprince}
Matthew Middlehurst and Anthony Bagnall.
\newblock The {FreshPRINCE}: A simple transformation based pipeline time series classifier.
\newblock In \emph{Pattern Recognition and Artificial Intelligence (ICPRAI)}, pp.\  150--161, 2022.

\bibitem[Middlehurst et~al.(2020{\natexlab{a}})Middlehurst, Large, and Bagnall]{middlehurst2020cif}
Matthew Middlehurst, James Large, and Anthony Bagnall.
\newblock The canonical interval forest ({CIF}) classifier for time series classification.
\newblock In \emph{IEEE International Conference on Big Data}, pp.\  188--195, 2020{\natexlab{a}}.

\bibitem[Middlehurst et~al.(2020{\natexlab{b}})Middlehurst, Large, Cawley, and Bagnall]{middlehurst2020tde}
Matthew Middlehurst, James Large, Gavin Cawley, and Anthony Bagnall.
\newblock The temporal dictionary ensemble ({TDE}) classifier for time series classification.
\newblock In \emph{Machine Learning and Knowledge Discovery in Databases (ECML PKDD)}, pp.\  660--676, 2020{\natexlab{b}}.

\bibitem[Middlehurst et~al.(2021)Middlehurst, Large, Flynn, Lines, Bostrom, and Bagnall]{middlehurst2021hive}
Matthew Middlehurst, James Large, Michael Flynn, Jason Lines, Aaron Bostrom, and Anthony Bagnall.
\newblock {HIVE-COTE 2.0}: a new meta ensemble for time series classification.
\newblock \emph{Machine Learning}, 110\penalty0 (11):\penalty0 3211--3243, 2021.

\bibitem[Middlehurst et~al.(2024{\natexlab{a}})Middlehurst, Ismail-Fawaz, Guillaume, Holder, Guijo-Rubio, Bulatova, Tsaprounis, Mentel, Walter, Sch{\"a}fer, et~al.]{middlehurst2024aeon}
Matthew Middlehurst, Ali Ismail-Fawaz, Antoine Guillaume, Christopher Holder, David Guijo-Rubio, Guzal Bulatova, Leonidas Tsaprounis, Lukasz Mentel, Martin Walter, Patrick Sch{\"a}fer, et~al.
\newblock aeon: a {Python} toolkit for learning from time series.
\newblock \emph{Journal of Machine Learning Research}, 25\penalty0 (289):\penalty0 1--10, 2024{\natexlab{a}}.

\bibitem[Middlehurst et~al.(2024{\natexlab{b}})Middlehurst, Sch{\"a}fer, and Bagnall]{middlehurst2024bake}
Matthew Middlehurst, Patrick Sch{\"a}fer, and Anthony Bagnall.
\newblock Bake off redux: a review and experimental evaluation of recent time series classification algorithms.
\newblock \emph{Data Mining and Knowledge Discovery}, pp.\  1--74, 2024{\natexlab{b}}.

\bibitem[Mildenhall et~al.(2021)Mildenhall, Srinivasan, Tancik, Barron, Ramamoorthi, and Ng]{mildenhall2021nerf}
Ben Mildenhall, Pratul~P Srinivasan, Matthew Tancik, Jonathan~T Barron, Ravi Ramamoorthi, and Ren Ng.
\newblock {NeRF}: Representing scenes as neural radiance fields for view synthesis.
\newblock \emph{Communications of the ACM}, 65\penalty0 (1):\penalty0 99--106, 2021.

\bibitem[Moroshan et~al.(2025)Moroshan, Siems, Zela, Carstensen, and Hutter]{moroshan2025tempopfn}
Vladyslav Moroshan, Julien Siems, Arber Zela, Timur Carstensen, and Frank Hutter.
\newblock {TempoPFN}: Towards synthetic pre-training of linear {RNN}s for zero-shot time series forecasting.
\newblock In \emph{EurIPS 2025 Workshop: AI for Tabular Data}, 2025.
\newblock URL \url{https://openreview.net/forum?id=Iqex1gfnvc}.

\bibitem[Nguyen \& Ifrim(2021)Nguyen and Ifrim]{nguyen2021mrsqm}
Thach~Le Nguyen and Georgiana Ifrim.
\newblock {MrSQM}: Fast time series classification with symbolic representations.
\newblock \emph{arXiv preprint arXiv:2109.01036}, 2021.

\bibitem[O'Rourke et~al.(2026)O'Rourke, Trisovic, and Bertsimas]{rocketpfn2026}
Franco~Martino O'Rourke, Ana Trisovic, and Dimitris Bertsimas.
\newblock {RocketPFN}: Accurate time series classification via in-context learning.
\newblock \emph{arXiv preprint arXiv:2606.21786}, 2026.

\bibitem[Paszke et~al.(2019)Paszke, Gross, Massa, Lerer, Bradbury, Chanan, Killeen, Lin, Gimelshein, Antiga, et~al.]{paszke2019pytorch}
Adam Paszke, Sam Gross, Francisco Massa, Adam Lerer, James Bradbury, Gregory Chanan, Trevor Killeen, Zeming Lin, Natalia Gimelshein, Luca Antiga, et~al.
\newblock {PyTorch}: An imperative style, high-performance deep learning library.
\newblock In \emph{Advances in Neural Information Processing Systems}, volume~32, 2019.

\bibitem[Pedregosa et~al.(2011)Pedregosa, Varoquaux, Gramfort, Michel, Thirion, Grisel, Blondel, Prettenhofer, Weiss, Dubourg, et~al.]{scikit-learn}
Fabian Pedregosa, Ga{\"{e}}l Varoquaux, Alexandre Gramfort, Vincent Michel, Bertrand Thirion, Olivier Grisel, Mathieu Blondel, Peter Prettenhofer, Ron Weiss, Vincent Dubourg, et~al.
\newblock Scikit-learn: Machine learning in {Python}.
\newblock \emph{Journal of Machine Learning Research}, 12:\penalty0 2825--2830, 2011.

\bibitem[Peters et~al.(2017)Peters, Janzing, and Sch{\"o}lkopf]{peters2017elements}
Jonas Peters, Dominik Janzing, and Bernhard Sch{\"o}lkopf.
\newblock \emph{Elements of causal inference: foundations and learning algorithms}.
\newblock MIT Press, 2017.

\bibitem[Petralia et~al.(2026)]{petralia2026timestral}
Adrien Petralia et~al.
\newblock Timestral.
\newblock \emph{arXiv preprint arXiv:2610.37585}, 2026.

\bibitem[Podest et~al.(2026)Podest, Pichler, B{\"u}rger, Z{\'o}lyomi, Voggenberger, Berghammer, Klotz, B{\"o}ck, Klambauer, and Hochreiter]{tirex2}
Patrick Podest, Marco Pichler, Elias B{\"u}rger, Levente Z{\'o}lyomi, Bernhard Voggenberger, Wilhelm Berghammer, Daniel Klotz, Sebastian B{\"o}ck, G{\"u}nter Klambauer, and Sepp Hochreiter.
\newblock {TiRex-2}: Generalizing {TiRex} to multivariate data and streaming.
\newblock In \emph{Advances in Neural Information Processing Systems}, 2026.

\bibitem[Qiao et~al.(2026)Qiao, Pan, Wang, Zhukova, Liu, Jiang, Wen, Long, Jin, and Liu]{qiao2026sTIME}
Zhongzheng Qiao, Sheng Pan, Anni Wang, Viktoriya Zhukova, Yong Liu, Xudong Jiang, Qingsong Wen, Mingsheng Long, Ming Jin, and Chenghao Liu.
\newblock It's {TIME}: Towards the next generation of time series forecasting benchmarks.
\newblock In \emph{Proceedings of the 43rd International Conference on Machine Learning}, 2026.

\bibitem[Qu et~al.(2026{\natexlab{a}})Qu, Holzm{\"u}ller, Varoquaux, and Le~Morvan]{qu2026tabiclv2}
Jingang Qu, David Holzm{\"u}ller, Ga{\"e}l Varoquaux, and Marine Le~Morvan.
\newblock {TabICLv2}: A better, faster, scalable, and open tabular foundation model.
\newblock In \emph{Proceedings of the 43rd International Conference on Machine Learning}, 2026{\natexlab{a}}.

\bibitem[Qu et~al.(2026{\natexlab{b}})Qu, Hudovernik, Jurkovi{\v{c}}, Lorenz, Holzm{\"u}ller, Lopez, Gordeev, Nitta, Bendias, Wong, et~al.]{qu2026nvidia}
Jingang Qu, Valter Hudovernik, Martin Jurkovi{\v{c}}, Cedric Lorenz, David Holzm{\"u}ller, Federico Lopez, Dmitry Gordeev, Akihiro Nitta, Ramona Bendias, Ardrian Wong, et~al.
\newblock {NVIDIA Kumo Tabular}: Pushing the accuracy-efficiency frontier for tabular prediction.
\newblock \emph{arXiv preprint arXiv:2611.23001}, 2026{\natexlab{b}}.

\bibitem[Sakoe \& Chiba(1978)Sakoe and Chiba]{sakoe1978dynamic}
Hiroaki Sakoe and Seibi Chiba.
\newblock Dynamic programming algorithm optimization for spoken word recognition.
\newblock \emph{IEEE Transactions on Acoustics, Speech, and Signal Processing}, 26\penalty0 (1):\penalty0 43--49, 1978.

\bibitem[Sch{\"a}fer \& Leser(2023)Sch{\"a}fer and Leser]{schafer2023weasel2}
Patrick Sch{\"a}fer and Ulf Leser.
\newblock {WEASEL 2.0}: a random dilated dictionary transform for fast, accurate and memory constrained time series classification.
\newblock \emph{Machine Learning}, 112:\penalty0 4763--4788, 2023.

\bibitem[Serrano et~al.(2024)Serrano, Wang, Le~Naour, Vittaut, and Gallinari]{serrano2024aroma}
Louis Serrano, Thomas~X Wang, Etienne Le~Naour, Jean-No{\"e}l Vittaut, and Patrick Gallinari.
\newblock {AROMA}: Preserving spatial structure for latent {PDE} modeling with local neural fields.
\newblock \emph{Advances in Neural Information Processing Systems}, 37:\penalty0 13489--13521, 2024.

\bibitem[Shchur et~al.(2026)Shchur, Ansari, Turkmen, Stella, Erickson, Guerron, Bohlke-Schneider, and Wang]{shchur2025fev}
Oleksandr Shchur, Abdul~Fatir Ansari, Caner Turkmen, Lorenzo Stella, Nick Erickson, Pablo Guerron, Michael Bohlke-Schneider, and Yuyang Wang.
\newblock {fev-bench}: A realistic benchmark for time series forecasting.
\newblock In \emph{Advances in Neural Information Processing Systems, Evaluations and Datasets Track}, 2026.

\bibitem[Shokoohi-Yekta et~al.(2017)Shokoohi-Yekta, Hu, Jin, Wang, and Keogh]{shokoohi2017dtwd}
Mohammad Shokoohi-Yekta, Bing Hu, Hongxia Jin, Jun Wang, and Eamonn Keogh.
\newblock Generalizing {DTW} to the multi-dimensional case requires an adaptive approach.
\newblock \emph{Data Mining and Knowledge Discovery}, 31\penalty0 (1):\penalty0 1--31, 2017.

\bibitem[Si-Salem et~al.(2026)Si-Salem, Doroch, Michiardi, and Rossi]{sisalem2026tafsut}
Tareq Si-Salem, Michel Doroch, Pietro Michiardi, and Simone Rossi.
\newblock {Tafsut}: Temporal abstractions for forecasting through syntheticity, universality, and transfer.
\newblock \emph{arXiv preprint arXiv:2611.38847}, 2026.

\bibitem[Steinwart \& Christmann(2011)Steinwart and Christmann]{steinwart2011estimating}
Ingo Steinwart and Andreas Christmann.
\newblock Estimating conditional quantiles with the help of the pinball loss.
\newblock \emph{Bernoulli}, 17\penalty0 (1), 2011.
\newblock \doi{10.3150/10-BEJ267}.

\bibitem[Su et~al.(2024)Su, Ahmed, Lu, Pan, Bo, and Liu]{su2024roformer}
Jianlin Su, Murtadha Ahmed, Yu~Lu, Shengfeng Pan, Wen Bo, and Yunfeng Liu.
\newblock {RoFormer}: Enhanced transformer with rotary position embedding.
\newblock \emph{Neurocomputing}, 568:\penalty0 127063, 2024.

\bibitem[Tan et~al.(2022)Tan, Dempster, Bergmeir, and Webb]{tan2022multirocket}
Chang~Wei Tan, Angus Dempster, Christoph Bergmeir, and Geoffrey~I. Webb.
\newblock {MultiRocket}: multiple pooling operators and transformations for fast and effective time series classification.
\newblock \emph{Data Mining and Knowledge Discovery}, 36:\penalty0 1623--1646, 2022.

\bibitem[van~der Maaten \& Hinton(2008)van~der Maaten and Hinton]{vandermaaten2008tsne}
Laurens van~der Maaten and Geoffrey Hinton.
\newblock Visualizing data using t-{SNE}.
\newblock \emph{Journal of Machine Learning Research}, 9:\penalty0 2579--2605, 2008.

\bibitem[Von~Oswald et~al.(2023)Von~Oswald, Niklasson, Randazzo, Sacramento, Mordvintsev, Zhmoginov, and Vladymyrov]{vanoswald2023transformers}
Johannes Von~Oswald, Eyvind Niklasson, Ettore Randazzo, Jo\~{a}o Sacramento, Alexander Mordvintsev, Andrey Zhmoginov, and Max Vladymyrov.
\newblock Transformers learn in-context by gradient descent.
\newblock In \emph{Proceedings of the 40th International Conference on Machine Learning}, 2023.

\bibitem[Wang et~al.(2017)Wang, Yan, and Oates]{wang2017resnet}
Zhiguang Wang, Weizhong Yan, and Tim Oates.
\newblock Time series classification from scratch with deep neural networks: A strong baseline.
\newblock In \emph{International Joint Conference on Neural Networks (IJCNN)}, pp.\  1578--1585, 2017.

\bibitem[Xie et~al.(2026)Xie, Abdessalem, Xiao, Attia El~Hili, Odonnat, Dong, Zan, Palpanas, Zhang, Pan, et~al.]{xie2026tabby}
Shifeng Xie, Bahaeddine Abdessalem, Zehao Xiao, Youssef Attia El~Hili, Ambroise Odonnat, Zhiwei Dong, Lei Zan, Themis Palpanas, Jianfeng Zhang, Lujia Pan, et~al.
\newblock {Tabby}: An open pretraining recipe for time series foundation models.
\newblock \emph{arXiv preprint arXiv:2609.13956}, 2026.

\bibitem[Yamaguchi et~al.(2026)Yamaguchi, Suemitsu, Kajihara, and Wei]{yamaguchi2026citrasfm}
Yosuke Yamaguchi, Issei Suemitsu, Yuki Kajihara, and Wenpeng Wei.
\newblock {CITRAS-FM}: Tiny time series foundation model for covariate-informed zero-shot forecasting.
\newblock In \emph{European Signal Processing Conference (EUSIPCO)}, 2026.

\bibitem[Yao et~al.(2026)Yao, Zhang, Yu, Han, Ansari, Zhang, Bohlke-Schneider, and Wang]{pathfm}
Jiachen Yao, Xiyuan Zhang, Annan Yu, Boran Han, Abdul~Fatir Ansari, Shuai Zhang, Michael Bohlke-Schneider, and Bernie Wang.
\newblock {PathFM}: Fast generative forecasting of multivariate trajectories.
\newblock \emph{arXiv preprint arXiv:2610.22358}, 2026.

\bibitem[Yue et~al.(2022)Yue, Wang, Duan, Yang, Huang, Tong, and Xu]{DBLP:conf/aaai/YueWDYHTX22}
Zhihan Yue, Yujing Wang, Juanyong Duan, Tianmeng Yang, Congrui Huang, Yunhai Tong, and Bixiong Xu.
\newblock {TS2Vec}: Towards universal representation of time series.
\newblock In \emph{Thirty-Sixth {AAAI} Conference on Artificial Intelligence}, pp.\  8980--8987, 2022.

\end{thebibliography}
\bibliographystyle{tmlr}

\clearpage
\appendix
\appendixpage
\addappheadtotoc
\startcontents[sections]
\printcontents[sections]{l}{1}{\setcounter{tocdepth}{2}}
\clearpage
\section{Training Details}
\label{app:training}
% Moved from Section 3.3 (05/12) to save a page in the main text.
Each training example is a forecasting or imputation task drawn from the prior of \cref{sec:prior-training}.
\Cref{tab:hyperparameters} details the architecture and training hyperparameters, while \cref{tab:v1-vs-v15} summarizes the main changes from \texttt{TS-ICL} v1.

\begin{table}[ht]
\centering
\caption{Hyperparameters of \texttt{TS-ICL} v2 (forecaster; the imputer has the same architecture).}
\label{tab:hyperparameters}
\scalebox{0.80}{
\begin{tabular}{ll}
\toprule
\textbf{Hyperparameter} & \textbf{Value} \\
\midrule
Hidden dimension $d$ (regressor) & 512 \\
Encoder: learnable tokens $M$ / layers / heads & 32 / 3 / 8 \\
Regressor: blocks / time heads / variate heads & 12 / 8 / 4 \\
Quantile levels & 99 (0.01 to 0.99) \\
Parameters per network & 38.9M ($\approx$ 34.8M regressor + 3.8M encoder + 0.4M projection) \\
Parameters used on univariate inputs & 26.3M (cross-variate attention skipped) \\
Phases: context length & 2048 / 4096 / \maxContext \\
Phases: optimizer updates & 449k / 199k / 189k (\nTrainSteps{} in total) \\
Batch size & 96 series (4 GPUs $\times$ 2 accumulation steps $\times$ 12) \\
\bottomrule
\end{tabular}
}
\end{table}

\begin{table}[ht]
\centering
\caption{Main differences between \texttt{TS-ICL} v1~\citep{lenaour2026tsicl} and \texttt{TS-ICL} v2 (forecasting checkpoints).}
\label{tab:v1-vs-v15}
\resizebox{\linewidth}{!}{
\begin{tabular}{lll}
\toprule
 & \textbf{\texttt{TS-ICL} v1} & \textbf{\texttt{TS-ICL} v2} \\
\midrule
Encoder & Perceiver + channel mixer & channel-independent Perceiver \\
Covariate interactions & channel mixer + cross-attention in the regressor & variate attention in every regressor block \\
Positional information & frequency encoding of timestamps & frequency encoding + time-aware RoPE \\
Parameters & \nParamsVone & \nParams \\
Maximum context & 4096 & \maxContext \\
Maximum horizon & 672 & 720 \\
Optimization & Muon + AdamW, cosine decay, 650k updates & NorMuon + AdamW, warmup--stable--decay, \nTrainSteps{} updates \\
Training schedule & single phase & three-phase curriculum over context lengths \\
Synthetic prior & real series, synthetic generators, DAG covariates & many univariate families + new causal covariate generator \\
\bottomrule
\end{tabular}
}
\end{table}

\paragraph{Model size and computational cost.}
Unlike patch-based TSFMs, \texttt{TS-ICL} operates at the timestamp level, so that the cost of its temporal attention grows quadratically with the context length.
Its compact architecture (\nParams{} parameters) keeps training and inference tractable on contexts of up to \maxContext{} steps.
The cross-variate attention layers (12.6M parameters) are only activated when covariates are provided.
The forecaster and imputer are trained separately.

\paragraph{Optimization.}
Matrix parameters are optimized with NorMuon~\citep{li2025normuon}, a normalized variant of Muon~\citep{jordan2024muon}, and the remaining parameters with AdamW~\citep{loshchilov2019adamw}.
Both parameter groups follow a warmup--stable--decay schedule~\citep{hu2024minicpm}, with a short warmup at the beginning of each phase and a decay to zero at the end of the last phase.
Training uses four H100 GPUs, with the three forecasting phases lasting approximately three, two and three days.

\paragraph{Numerical precision.}
Training uses bfloat16 with fp32 master weights to preserve small parameter updates.
In a simulation without master weights, on a $512 \times 512$ bfloat16 weight matrix with standard deviation 0.044 and NorMuon updates, only 24\% and 2.5\% of the update survives rounding at learning rates of $10^{-4}$ and $10^{-5}$, respectively; in the same setting, AdamW updates at a learning rate of $3 \times 10^{-4}$ leave normalization gains equal to one unchanged.

\paragraph{Training curriculum.}
Training follows a three-stage curriculum~\citep{bengio2009curriculum} with increasing context lengths (2048, 4096 and \maxContext{} steps).
Each phase starts from the previous checkpoint with its own learning-rate schedule.
Forecast horizons extend to 720 steps, and high-frequency series more often receive their full available context.
For imputation, the proportion of missing observations, the number of gaps and their lengths increase across phases.

\section{Additional Forecasting Results}
\label{app:forecasting}
This appendix complements \cref{sec:forecasting} with additional benchmark results, an analysis of performance across forecasting settings, and controlled and real-world experiments on covariate-aware inference.
Benchmark evaluations (\cref{app:fc-benchmarks,app:fc-strengths}) use a context of up to \maxContext{} steps, an encoding of categorical covariates, and a lightweight post-processing of the predicted quantiles: sorting, clipping at zero for non-negative series and rounding for integer-valued series.
In the controlled and real-world experiments (\cref{app:fc-dependencies,app:fc-irrelevant}), every model is applied with its own test-time post-processing.
\subsection{Cross-benchmark forecasting performance}
\label{app:fc-benchmarks}

\paragraph{Evaluation protocol.}
Beyond \texttt{fev-bench}, \texttt{TS-ICL} v2 is evaluated on two forecasting benchmarks:
(i) \texttt{TIME}~\citep{qiao2026sTIME}, comprising 98 configurations from 39 datasets, and
(ii) \texttt{GIFT-Eval}~\citep{aksu2024gift}, comprising 97 configurations from 23 datasets across seven domains.
Performance is reported as CRPS and MASE skill scores, computed from the geometric mean of configuration-level errors relative to \texttt{Seasonal Naive}, following the aggregation used on \texttt{fev-bench}.
Baseline results are taken from the official leaderboards, excluding models flagged for test-data leakage.
For each model family, \cref{tab:fc-benchmarks} reports the largest released checkpoint and the one closest in size to \texttt{TS-ICL} v2, together with the previous generation (\texttt{Chronos-2}, \texttt{TiRex}) when the latest one is not evaluated on \texttt{TIME} or \texttt{GIFT-Eval}.

\begin{table}[!hb]
\centering
\caption{Zero-shot skill scores on \texttt{fev-bench} (100 tasks), \texttt{TIME} (98 configurations) and \texttt{GIFT-Eval} (97 configurations): one minus the geometric mean over the tasks of the error relative to \texttt{Seasonal Naive} (higher is better). Probabilistic metric: SQL on \texttt{fev-bench}, CRPS on \texttt{TIME} and \texttt{GIFT-Eval}. For each model family of \cref{sec:forecasting}, the largest checkpoint and the one closest in size to \texttt{TS-ICL} v2 are shown; --: not evaluated on the benchmark. Best results are in \textbf{bold}, second best \underline{underlined}.}
\label{tab:fc-benchmarks}
\scalebox{0.80}{
\begin{tabular}{lccccccc}
\toprule
 & & \multicolumn{2}{c}{\texttt{fev-bench}} & \multicolumn{2}{c}{\texttt{TIME}} & \multicolumn{2}{c}{\texttt{GIFT-Eval}} \\
\cmidrule(lr){3-4}\cmidrule(lr){5-6}\cmidrule(lr){7-8}
\textbf{Model} & \textbf{Parameters} & \textbf{SQL} & \textbf{MASE} & \textbf{CRPS} & \textbf{MASE} & \textbf{CRPS} & \textbf{MASE} \\
\midrule
\rowcolor{oursrow} \texttt{TS-ICL} v2 & 39M & 0.485 & 0.363 & 0.450 & 0.348 & 0.527 & 0.308 \\
\midrule
\texttt{TS-ICL} v1 & 27M & 0.431 & 0.311 & 0.419 & 0.306 & -- & -- \\
\texttt{Chronos-3 (Large)} & 1.5B & \textbf{0.535} & \textbf{0.430} & -- & -- & -- & -- \\
\texttt{Chronos-3 (Mini)} & 46M & 0.512 & 0.403 & -- & -- & -- & -- \\
\texttt{Chronos-2} & 120M & 0.473 & 0.355 & 0.444 & 0.338 & 0.515 & 0.302 \\
\texttt{TSFM-1-224M} & 224M & 0.514 & \underline{0.409} & -- & -- & -- & -- \\
\texttt{TSFM-1-28M} & 27M & 0.508 & 0.403 & -- & -- & -- & -- \\
\texttt{TiRex-2} & 82M & 0.455 & 0.337 & -- & -- & 0.522 & 0.303 \\
\texttt{TiRex} & 35M & 0.427 & 0.301 & 0.427 & 0.317 & -- & -- \\
\texttt{Toto-2.0-2.5B} & 2.5B & 0.444 & 0.325 & 0.461 & 0.358 & 0.524 & 0.304 \\
\texttt{Toto-2.0-22M} & 22M & 0.429 & 0.306 & 0.438 & 0.330 & 0.504 & 0.281 \\
\texttt{Timestral-209M} & 209M & 0.504 & 0.395 & \textbf{0.478} & \textbf{0.374} & \underline{0.554} & \underline{0.342} \\
\texttt{Timestral-28M} & 28M & 0.484 & 0.373 & 0.466 & 0.362 & 0.539 & 0.322 \\
\texttt{t0-gamma} & 256M & 0.494 & 0.380 & 0.466 & 0.363 & 0.548 & 0.339 \\
\texttt{TimesFM-3} & 331M & 0.490 & 0.378 & 0.464 & 0.360 & 0.544 & 0.333 \\
\texttt{CI-proto} & 167M & \underline{0.515} & 0.408 & 0.468 & 0.366 & -- & -- \\
\texttt{PathFM-300M} & 295M & 0.474 & 0.360 & -- & -- & -- & -- \\
\texttt{PathFM-125M} & 125M & 0.464 & 0.348 & -- & -- & -- & -- \\
\texttt{Zitra-Titan-3.5} & 3.5B & 0.505 & 0.395 & \underline{0.471} & \underline{0.369} & -- & -- \\
\texttt{Zitra-Core-3.5} & 256M & 0.496 & 0.383 & 0.465 & 0.360 & -- & -- \\
\texttt{Moirai-2.0} & 11M & 0.402 & 0.280 & 0.412 & 0.297 & 0.484 & 0.272 \\
\texttt{FlowState} & 9.1M & 0.416 & 0.298 & -- & -- & 0.513 & 0.299 \\
\texttt{TimeH2O-v1} & 109M & 0.508 & 0.400 & -- & -- & \textbf{0.559} & \textbf{0.346} \\
\texttt{Simons-297M} & 297M & 0.484 & 0.378 & 0.466 & 0.363 & 0.543 & 0.327 \\
\texttt{Simons-60M} & 60M & 0.476 & 0.363 & 0.461 & 0.357 & 0.535 & 0.319 \\
\texttt{CITRAS-FM} & 7.2M & 0.412 & 0.293 & -- & -- & -- & -- \\
\bottomrule
\end{tabular}
}
\end{table}

\paragraph{Consistent improvements over v1.}
\texttt{TS-ICL} v2 improves over its predecessor across all available benchmark--metric pairs, reducing probabilistic errors by \fc{fev-all-v1}\% on \texttt{fev-bench} and \fc{time-all-v1}\% on \texttt{TIME}.
The improvements extend to point forecasting, with respective MASE reductions of \fc{fev-mase-v1}\% and \fc{time-mase-v1}\%.

\paragraph{Comparison with recent TSFMs.}
\texttt{TS-ICL} v2 achieves comparable or slightly better probabilistic accuracy than \texttt{Chronos-2} across the three benchmarks, with similar point forecasting accuracy.
A gap remains to more recent models, including \texttt{Timestral-28M} and \texttt{Timestral-209M}, whose probabilistic errors on \texttt{TIME} are lower by \fc{time-all-timestral28m}\% and \fc{time-all-timestral209m}\%, respectively.
This gap is smallest on \texttt{fev-bench}, where \texttt{TS-ICL} v2 matches \texttt{Timestral-28M} on tasks with dynamic covariates (\cref{app:fc-strengths}).

% ---------------------------------------------------------------------------------------------------------------------
\subsection{Performance across forecasting settings}
\label{app:fc-strengths}
\Cref{tab:fc-groups} compares forecasting performance across covariate availability, sampling frequencies and forecast horizons.
Relative error differences are computed from the geometric mean of task-level error ratios within each group.

\begin{table}[t]
\centering
\caption{Performance of \texttt{TS-ICL} v2 by group of tasks: number of tasks or configurations ($n$), skill score of \texttt{TS-ICL} v2, and relative difference of its error against \texttt{TS-ICL} v1, \texttt{Chronos-2}, \texttt{Timestral-28M} and \texttt{Timestral-209M}, $100\,(\bar e_{\text{v2}} / \bar e_{\text{ref}} - 1)$, where $\bar e$ is the geometric mean over the group of the task-level error relative to \texttt{Seasonal Naive} (negative: \texttt{TS-ICL} v2 is more accurate). Dynamic covariates on \texttt{fev-bench}: past-only or known on the horizon. --: reference not evaluated on the benchmark.}
\label{tab:fc-groups}
\scalebox{0.80}{
\begin{tabular}{lccccccc}
\toprule
 & & & \multicolumn{4}{c}{\textbf{Relative error difference (\%)}} \\
\cmidrule(lr){4-7}
\textbf{Group} & $n$ & \textbf{Skill} & \textbf{vs \texttt{TS-ICL} v1} & \textbf{vs \texttt{Chronos-2}} & \textbf{vs \texttt{Timestral-28M}} & \textbf{vs \texttt{Timestral-209M}} \\
\midrule
\multicolumn{7}{l}{\textit{\texttt{fev-bench} (SQL)}} \\
all tasks & 100 & 0.485 & -9.5 & -2.4 & -0.2 & +3.8 \\
univariate & 58 & 0.484 & -7.9 & -1.8 & +1.0 & +3.4 \\
with dynamic covariates & 42 & 0.487 & -11.6 & -3.1 & -1.8 & +4.2 \\
\midrule
\multicolumn{7}{l}{\textit{\texttt{TIME} (CRPS)}} \\
all configurations & 98 & 0.450 & -5.3 & -1.2 & +2.9 & +5.2 \\
short horizon & 50 & 0.503 & -4.7 & -0.3 & +4.0 & +6.8 \\
medium horizon & 24 & 0.384 & -5.8 & -2.2 & +1.7 & +3.4 \\
long horizon & 24 & 0.396 & -6.1 & -2.2 & +1.5 & +3.9 \\
sub-hourly & 48 & 0.477 & -8.3 & -2.0 & +2.8 & +5.7 \\
hourly & 24 & 0.363 & -1.9 & -2.5 & +1.3 & +2.0 \\
daily & 11 & 0.555 & -2.6 & +0.2 & +2.0 & +3.8 \\
weekly to yearly & 15 & 0.404 & -3.0 & +2.6 & +6.5 & +10.2 \\
hourly, long horizon & 8 & 0.398 & -1.8 & -3.4 & +0.7 & +1.5 \\
\midrule
\multicolumn{7}{l}{\textit{\texttt{GIFT-Eval} (CRPS)}} \\
all configurations & 97 & 0.527 & -- & -2.6 & +2.6 & +6.0 \\
short horizon & 55 & 0.510 & -- & -1.2 & +2.6 & +5.4 \\
medium horizon & 21 & 0.548 & -- & -4.0 & +3.5 & +7.4 \\
long horizon & 21 & 0.550 & -- & -4.7 & +1.8 & +6.4 \\
sub-hourly & 36 & 0.514 & -- & -3.3 & +3.2 & +6.4 \\
hourly & 31 & 0.571 & -- & -2.5 & +4.2 & +9.6 \\
daily & 15 & 0.604 & -- & -3.4 & +0.1 & +1.4 \\
weekly to yearly & 15 & 0.354 & -- & -0.2 & +0.5 & +2.6 \\
hourly, long horizon & 9 & 0.656 & -- & -2.7 & +4.8 & +10.0 \\
\bottomrule
\end{tabular}
}
\end{table}

\paragraph{Largest gains with covariates and at sub-hourly frequencies.}
The improvements over \texttt{TS-ICL} v1 are particularly pronounced on \texttt{fev-bench} tasks with dynamic covariates (\fc{fev-covariates-v1}\% lower error, against \fc{fev-univariate-v1}\% without) and on sub-hourly \texttt{TIME} configurations (\fc{time-subhourly-v1}\%).
On these tasks, \texttt{TS-ICL} v2 also matches the accuracy of \texttt{Timestral-28M}.

\paragraph{Benchmark-specific performance gaps.}
The remaining gaps to \texttt{Timestral-209M} are largest on weekly to yearly series in \texttt{TIME} (\fc{time-weekly-timestral209m}\% higher error, against \fc{time-all-timestral209m}\% overall) and on hourly series in \texttt{GIFT-Eval} (\fc{gift-hourly-timestral209m}\%, against \fc{gift-all-timestral209m}\%).
Relative performance varies less across forecast horizons, including within hourly configurations (\fc{gift-hourlylong-timestral209m}\% at long horizons on \texttt{GIFT-Eval}), suggesting that the observed gaps are more closely associated with sampling frequency than with horizon length.

% ---------------------------------------------------------------------------------------------------------------------
\subsection{In-context learning of covariate dependencies}
\label{app:fc-dependencies}
Standard forecasting benchmarks do not isolate the ability to infer target--covariate dependencies~\citep{ashok2026whatif}.
This ability is evaluated in a controlled setting where the underlying relations are known, allowing their recovery from the observed context and their generalization over the forecast horizon to be assessed directly.

\begin{table}[t]
\centering
\caption{Known relations~\citep{berthelier2026simple}: normalized MSE of the median forecast (autoregressive relation with $\varphi = 0.4$) with covariates known on the context and the horizon (geometric mean over 30 series per row, context 2688, horizon 168; lower is better). Each model is applied with its own test-time post-processing. Best results are in \textbf{bold}.}
\label{tab:whatif}
\scalebox{0.80}{
\begin{tabular}{llcccccc}
\toprule
\textbf{Covariates} & \textbf{Relation} & \textbf{\texttt{TS-ICL} v2} & \textbf{\texttt{Timestral-209M}} & \textbf{\texttt{t0-gamma}} & \textbf{\texttt{Timestral-28M}} & \textbf{\texttt{TS-ICL} v1} & \textbf{\texttt{Chronos-2}} \\
 & Parameters & \nParams & 209M & 256M & 28M & 27M & 120M \\
\midrule
\multirow{3}{*}{GP} & Sum & \textbf{0.0011} & 0.0016 & 0.0024 & 0.0116 & 0.0060 & 0.0076 \\
 & Quadratic & \textbf{0.0022} & 0.0023 & 0.0032 & 0.0178 & 0.0225 & 0.0288 \\
 & Autoregressive & 0.0082 & \textbf{0.0051} & 0.0075 & 0.0328 & 0.0338 & 0.1167 \\
\midrule
\multirow{3}{*}{Random walk} & Sum & 0.0032 & \textbf{0.0011} & 0.0013 & 0.0080 & 0.0224 & 0.0039 \\
 & Quadratic & 0.0038 & \textbf{0.0020} & 0.0029 & 0.0100 & 0.1008 & 0.0264 \\
 & Autoregressive & 0.0120 & \textbf{0.0033} & 0.0082 & 0.0223 & 0.2140 & 0.0879 \\
\midrule
\multicolumn{2}{l}{All (180 series)} & 0.0038 & \textbf{0.0022} & 0.0035 & 0.0151 & 0.0361 & 0.0247 \\
\bottomrule
\end{tabular}
}
\end{table}

\paragraph{Setting.}
Following \citet{berthelier2026simple}, two independent covariates $u$ and $v$ are sampled from either Gaussian processes with radial basis, periodic or rational quadratic kernels, as in KernelSynth~\citep{Chronosv1}, or random walks.
The target follows one of three relations:
(i) \textit{linear}, $x(t)=u(t)+v(t)$;
(ii) \textit{quadratic}, $x(t)=5+10\,u(t)+20\,v(t)^2$;
or (iii) \textit{autoregressive}, obtained by adding $\varphi\, x(t-1)$ to the quadratic relation, with $\varphi=0.4$.
Each configuration is sampled 30 times, yielding 180 series with 2688 context steps and a 168-step horizon.
Both covariates are observed throughout the context and horizon.
The error of a series is the MSE of the median forecast over the horizon divided by the variance of the target over the context, \ie the MSE after standardization with the context mean and standard deviation; errors are aggregated with a geometric mean over series.

\paragraph{Learning target--covariate dependencies.}
\texttt{TS-ICL} v2 substantially improves over v1, reducing the aggregate error by a factor of 9.5, and outperforms \texttt{Chronos-2} by a factor of 6.5 (\cref{tab:whatif}).
\texttt{Timestral-209M} and \texttt{t0-gamma}, with 5.4 and 6.6 times more parameters, achieve lower aggregate errors (0.0022 and 0.0035, against 0.0038), and \texttt{TS-ICL} v2 is more accurate than \texttt{t0-gamma} on 81 of the 180 series.

\begin{figure}[t]
\centering
% generated by scripts/make_model_figures.py known (current forecaster checkpoint)
\resizebox{\linewidth}{!}{\begin{tikzpicture}[font=\sffamily\scriptsize, every node/.style={anchor=west, inner sep=1pt}]
\draw[gray!70!black, thin] (0,0) -- (0.45,0); \node (a) at (0.52,0) {context};
\draw[black, densely dotted, semithick] ([xshift=0.55cm]a.east) -- ++(0.45,0) coordinate (b0); \node (b) at ([xshift=0.07cm]b0) {ground truth};
\fill[red!18] ([xshift=0.55cm, yshift=-0.08cm]b.east) rectangle ++(0.45,0.16);
\draw[red!80!black, thick] ([xshift=0.55cm]b.east) -- ++(0.45,0) coordinate (c0); \node (c) at ([xshift=0.07cm]c0) {TS-ICL v2 with covariates (median, 10--90\%)};
\draw[blue!60!black, densely dashed, semithick] ([xshift=0.55cm]c.east) -- ++(0.45,0) coordinate (d0); \node (d) at ([xshift=0.07cm]d0) {TS-ICL v2 without covariates};
\draw[green!55!black, thin] ([xshift=0.55cm]d.east) -- ++(0.45,0) coordinate (e0); \node (e) at ([xshift=0.07cm]e0) {$u$};
\draw[teal, thin, densely dashed] ([xshift=0.35cm]e.east) -- ++(0.45,0) coordinate (f0); \node at ([xshift=0.07cm]f0) {$v$};
\end{tikzpicture}}\\[3pt]
\resizebox{\linewidth}{!}{\input{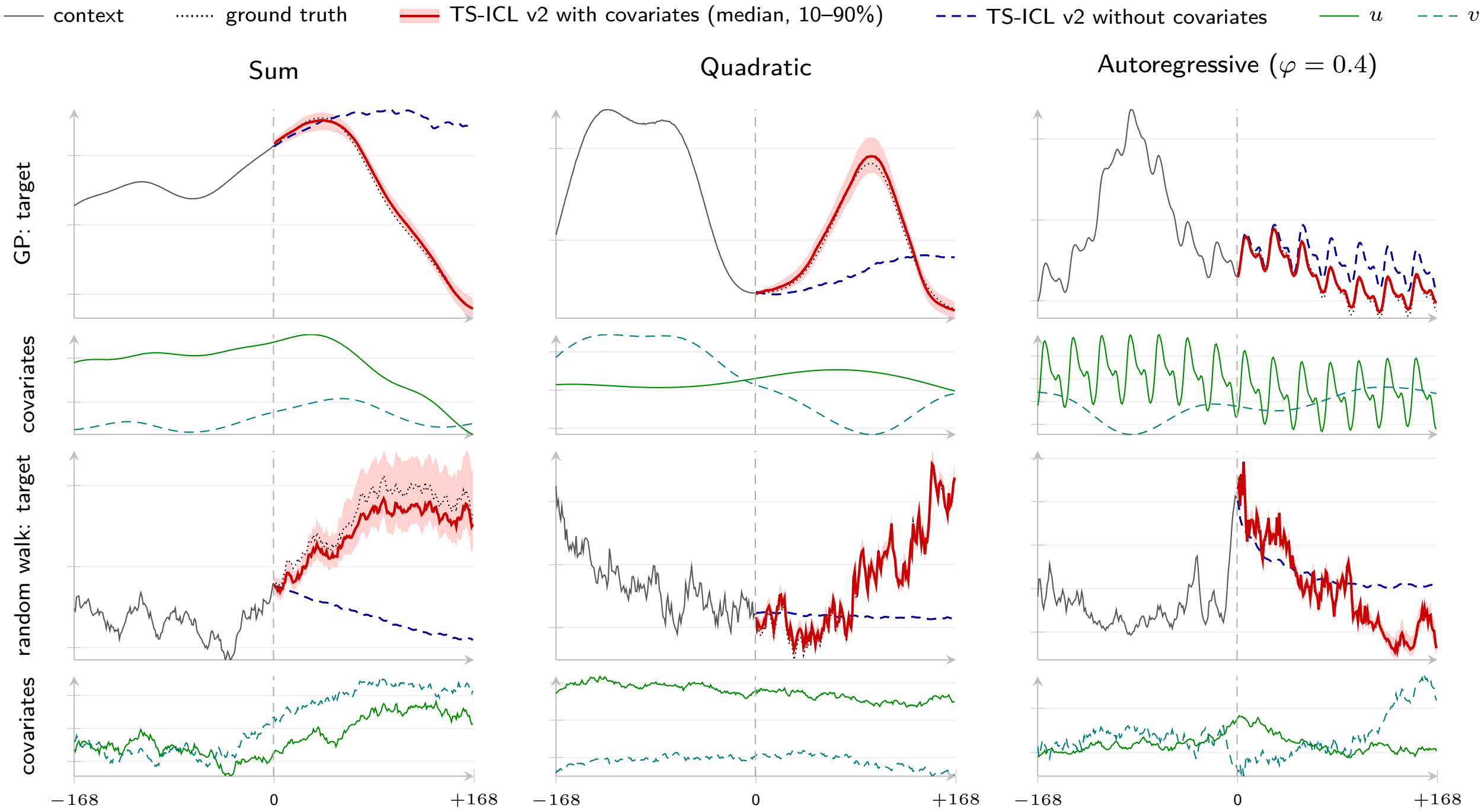}}
\caption{Known relations with covariates $u$ and $v$ drawn from Gaussian processes (top) or random walks (bottom): last week of the 2688-step context and one-week horizon (hours). For each case, the draw with the median error of \texttt{TS-ICL} v2 among five is shown.}
\label{fig:known-relations}
\end{figure}

\paragraph{Accurate interpolation, limited extrapolation.}
With Gaussian-process covariates, \texttt{TS-ICL} v2 matches the aggregate accuracy of \texttt{Timestral-209M} (0.0028 \versus 0.0026) and is the most accurate model on the linear and quadratic relations.
Extrapolation remains more challenging: with random-walk covariates, unseen values occur over the horizon in 50\% of the series, and the error of \texttt{TS-ICL} v2 is 2.8 times that of \texttt{Timestral-209M} (0.0053 \versus 0.0019; \cref{fig:known-relations}).
These experiments assess predictive dependency learning rather than causal identification.

% ---------------------------------------------------------------------------------------------------------------------
\subsection{Robustness to irrelevant covariates}
\label{app:fc-irrelevant}
In real-world forecasting, the relevance of available covariates is often unknown.
Robustness is assessed through the ratio of forecasting errors with and without irrelevant covariates, with a value of one indicating no degradation.

\paragraph{Controlled setting.}
The 180 series of \cref{app:fc-dependencies} are augmented with $k\in\{1,2,4,8\}$ irrelevant covariates, taken from other series of the same generator as the two informative covariates.
Their marginal distributions therefore provide no indication of their relevance to the target.

\begin{figure}[t]
\centering
% generated by scripts/make_figures.py irrelevant (data/irrelevant_covariates.csv; current forecaster checkpoint)
% generated by scripts/make_figures.py -- do not edit by hand
\begin{tikzpicture}
\begin{axis}[width=9.5cm, height=6cm, ymode=log, xmin=-0.2, xmax=4.2, xtick={0,1,2,3,4}, xticklabels={0,1,2,4,8}, xlabel={number of irrelevant covariates added next to $u$ and $v$}, ylabel={normalized MSE (geometric mean)}, label style={font=\sffamily\footnotesize}, tick label style={font=\sffamily\scriptsize}, grid=major, grid style={gray!12}, axis line style={gray!60}, clip=false]
\addplot[red!80!black, very thick, mark=*, mark size=2pt] coordinates {(0,0.0038175) (1,0.0040255) (2,0.0040719) (3,0.0040536) (4,0.0043348)};
\node[font=\sffamily\scriptsize\bfseries, anchor=west, text=red!80!black] at (axis cs:4.22,0.0043348) {\texttt{TS-ICL} v2};
\addplot[blue!70!black, thick, mark=square*, mark size=1.6pt] coordinates {(0,0.0022438) (1,0.0037352) (2,0.0053805) (3,0.011165) (4,0.02623)};
\node[font=\sffamily\scriptsize, anchor=west, text=blue!70!black] at (axis cs:4.22,0.02623) {\texttt{Timestral-209M}};
\addplot[green!55!black, thick, mark=triangle*, mark size=2pt] coordinates {(0,0.0034779) (1,0.0046727) (2,0.0057834) (3,0.0090773) (4,0.012831)};
\node[font=\sffamily\scriptsize, anchor=west, text=green!55!black] at (axis cs:4.22,0.012831) {\texttt{t0-gamma}};
\addplot[orange!85!black, thick, mark=diamond*, mark size=2pt] coordinates {(0,0.02473) (1,0.024424) (2,0.027153) (3,0.03366) (4,0.041887)};
\node[font=\sffamily\scriptsize, anchor=west, text=orange!85!black] at (axis cs:4.22,0.041887) {\texttt{Chronos-2}};
\addplot[blue!45, thick, densely dashed, mark=square*, mark size=1.6pt] coordinates {(0,0.015147) (1,0.028944) (2,0.036327) (3,0.049084) (4,0.065363)};
\node[font=\sffamily\scriptsize, anchor=west, text=blue!45] at (axis cs:4.22,0.065363) {\texttt{Timestral-28M}};
\addplot[gray!70!black, thick, densely dashed, mark=*, mark size=1.6pt] coordinates {(0,0.036134) (1,0.13321) (2,0.17353) (3,0.25444) (4,0.30829)};
\node[font=\sffamily\scriptsize, anchor=west, text=gray!70!black] at (axis cs:4.22,0.30829) {\texttt{TS-ICL} v1};
\end{axis}
\end{tikzpicture}
\caption{Irrelevant covariates: normalized MSE on the 180 series of \cref{app:fc-dependencies} (geometric mean, context 2688, horizon 168) as $k$ irrelevant covariates, drawn from the same generator, are added next to the informative covariates $u$ and $v$.}
\label{fig:irrelevant-covariates}
\end{figure}
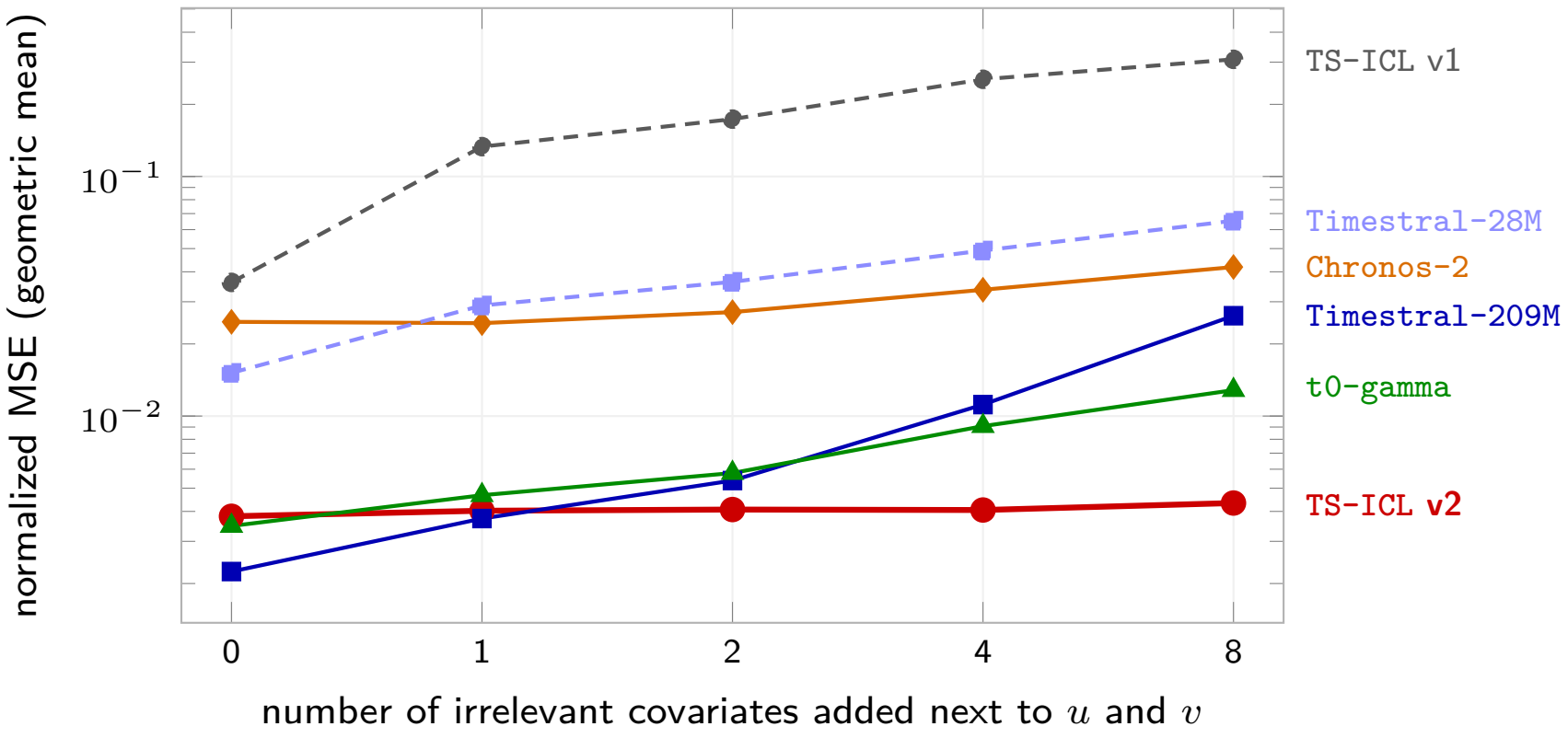

\paragraph{Robustness to irrelevant covariates.}
\texttt{TS-ICL} v2 is the least sensitive model to irrelevant covariates (\cref{fig:irrelevant-covariates}).
Adding eight irrelevant covariates increases its error by only 14\%, compared with 69\% for \texttt{Chronos-2}, a factor of 3.7 for \texttt{t0-gamma}, and factors of 8.5 and 11.7 for \texttt{TS-ICL} v1 and \texttt{Timestral-209M}, respectively.
Beyond robustness, \texttt{TS-ICL} v2 becomes the most accurate model from two irrelevant covariates onward.
With eight, its error is 6.0 times lower than that of \texttt{Timestral-209M}, the most accurate model when only informative covariates are provided.
This behavior is consistent with the design of the new covariate generator (\cref{sec:prior-dag}).

\paragraph{Real-world setting.}
The evaluation covers electricity load, wind and solar production across 12 French regions~\citep{force2026}, with temperature, wind speed at hub height~\citep{hersbach2020era5} and solar irradiance as informative covariates, respectively.
Forecasts use 4096 half-hourly context steps and horizons of one day and one week, over 52 forecast origins per task.
Eight irrelevant covariates are introduced: three white noises and three random walks with the level and scale of the informative covariate, and two time-shifted copies of the informative covariate, taken from other forecast windows of the same task.
The latter preserve realistic temporal structures while disrupting their alignment with the target.
Robustness is evaluated both with and without informative covariates.

\begin{table}[t]
\centering
\caption{Irrelevant covariates on the real French regional electricity tasks~\citep{force2026} (load, wind and solar production of 12 regions, wind with either the ERA5 wind speed at 100\,m or the station wind speed at 10\,m as informative covariate, context of 4096 half-hourly steps, horizons of one day and one week, 52 forecast origins per task). Top: WQL relative to \texttt{Seasonal Naive} (geometric mean over the 8 signal $\times$ horizon cells of the geometric means over the regions; lower is better). Bottom: robustness ratios (1 means that the model is not affected). Each model is applied with its own test-time post-processing. Best results are in \textbf{bold}.}
\label{tab:irrelevant-real}
\scalebox{0.76}{
\begin{tabular}{lcccccc}
\toprule
\textbf{Covariates} & \textbf{\texttt{TS-ICL} v2} & \textbf{\texttt{Timestral-209M}} & \textbf{\texttt{t0-gamma}} & \textbf{\texttt{Timestral-28M}} & \textbf{\texttt{TS-ICL} v1} & \textbf{\texttt{Chronos-2}} \\
Parameters & \nParams & 209M & 256M & 28M & 27M & 120M \\
\midrule
None & 0.498 & \textbf{0.487} & 0.495 & 0.501 & 0.518 & 0.518 \\
Informative & 0.272 & \textbf{0.246} & 0.258 & 0.270 & 0.295 & 0.283 \\
Informative + 8 irrelevant & 0.279 & \textbf{0.259} & 0.264 & 0.303 & 0.581 & 0.290 \\
8 irrelevant only & 0.513 & \textbf{0.493} & 0.514 & 0.507 & 0.605 & 0.522 \\
\midrule
(Informative + 8 irrelevant) / informative & 1.025 & 1.053 & \textbf{1.023} & 1.124 & 1.968 & 1.024 \\
8 irrelevant only / none & 1.029 & 1.011 & 1.037 & 1.012 & 1.168 & \textbf{1.009} \\
\bottomrule
\end{tabular}
}
\end{table}

\paragraph{Robustness on real-world forecasting tasks.}
The robustness observed in the controlled setting extends to real-world energy forecasting (\cref{tab:irrelevant-real}).
Adding eight irrelevant covariates alongside informative ones increases the WQL of \texttt{TS-ICL} v2 by only 2.5\%, compared with 97\% for v1, and yields robustness comparable to \texttt{Chronos-2} and \texttt{t0-gamma}.
Without informative covariates, the degradation remains limited (2.9\%), although larger than for \texttt{Chronos-2} and \texttt{Timestral}.
In terms of absolute accuracy, \texttt{Timestral-209M} remains the strongest model across all four settings.

% ---------------------------------------------------------------------------------------------------------------------
\section{Additional Classification Results}
\label{app:classification}

\subsection{Experimental protocol}
\label{app:cls-protocol}

This section details the evaluation protocol of \cref{sec:classification}, shared by all frozen TSFMs.

\paragraph{Datasets and resampling.}
Each dataset is evaluated on its official train/test split and 29 stratified resamples of the same sizes, generated using the \texttt{tsml-eval}~\citep{middlehurst2024bake} resampling procedure with the resample index as random seed.
The resulting splits match those of the published \texttt{tsml-eval} results, enabling paired comparisons with task-specific classifiers (\cref{tab:cls-all,tab:cls-uea}).
The datasets are distributed by \texttt{aeon}~\citep{middlehurst2024aeon} and contain equal-length series without missing values.

\paragraph{Compared classifiers.}
All task-specific classifiers are taken from \texttt{tsml-eval}, except \texttt{TIGER}~\citep{tiger2026}:
the hybrid ensembles \texttt{HIVE-COTE 1}~\citep{lines2018hive} and \texttt{HIVE-COTE 2}~\citep{middlehurst2021hive};
the convolution-based \texttt{ROCKET}~\citep{DBLP:journals/datamine/DempsterPW20}, \texttt{Arsenal}~\citep{middlehurst2021hive}, \texttt{MiniRocket}~\citep{dempster2021minirocket}, \texttt{MultiRocket}~\citep{tan2022multirocket}, \texttt{Hydra} and \texttt{MR-Hydra}~\citep{dempster2023hydra};
the interval-based \texttt{CIF}~\citep{middlehurst2020cif}, \texttt{DrCIF}~\citep{middlehurst2021hive}, \texttt{R-STSF}~\citep{cabello2024rstsf} and \texttt{QUANT}~\citep{dempster2024quant};
the dictionary-based \texttt{TDE}~\citep{middlehurst2020tde}, \texttt{WEASEL-2}~\citep{schafer2023weasel2} and \texttt{MrSQM}~\citep{nguyen2021mrsqm};
the shapelet-based \texttt{STC}~\citep{hills2014shapelet}, \texttt{RDST}~\citep{guillaume2022rdst} and \texttt{RIST}~\citep{middlehurst2024bake};
the deep learning \texttt{ResNet}~\citep{wang2017resnet}, \texttt{InceptionTime}~\citep{ismail2020inceptiontime}, \texttt{H-InceptionTime}~\citep{ismailfawaz2022hinception} and \texttt{LITETime}~\citep{ismailfawaz2023lite};
the feature-based \texttt{FreshPRINCE}~\citep{middlehurst2022freshprince} and \texttt{Catch22}~\citep{lubba2019catch22};
and the distance-based \texttt{1NN-DTW}~\citep{sakoe1978dynamic}, \texttt{1NN-DTW$_D$}~\citep{shokoohi2017dtwd} and \texttt{Proximity Forest}~\citep{lucas2019proximity}.
\texttt{CIF} and \texttt{1NN-DTW$_D$} are evaluated on UEA only; the 25 other \texttt{tsml-eval} classifiers form, with \texttt{TIGER} and the seven frozen TSFMs, the 33 methods of \cref{tab:cls-all}.

\paragraph{Input preprocessing.}
Each series is passed directly to the model, without detrending or additional transformations beyond its input normalization.
All TSFMs receive at most 4096 time steps per series, although the \texttt{TS-ICL} v2 imputer supports up to 8192.
This limit affects no UCR dataset.
\texttt{MiniRocket} always processes the full series.

\paragraph{Kernel construction and classification.}
Features are standardized and each feature block is scaled by the inverse square root of its dimension.
\texttt{MiniRocket} features use the default \texttt{aeon} configuration, fitted on the training split.
Representation (c) averages the normalized linear kernels of the TSFM and \texttt{MiniRocket} features.
This combined kernel is replaced by a single component (the \texttt{MiniRocket} kernel, the TSFM kernel or one of its three feature blocks) only if its leave-one-out accuracy exceeds that of the combined kernel by at least $\max(3, 0.05\,n)$ training series, where $n$ is the size of the training split.

A ridge classifier with intercept is fitted in dual form using the eigendecomposition of the training kernel and one-versus-rest targets in $\{-1,1\}$.
The regularization parameter is selected by minimizing the exact leave-one-out squared error over 29 values logarithmically spaced in $[10^{-6},10^{8}]$.
Kernel selection relies on leave-one-out accuracy.
Neither selection procedure uses test labels.

Standardization statistics are fitted on each resampled training split, except for some multivariate datasets (Appendix~\ref{app:cls-uea}).

\paragraph{Computational cost.}
Fit and test times are measured on the official split, on a node with one H100 GPU and two Intel Xeon Platinum 8480C CPUs, using eight CPU cores per method.
For frozen TSFMs, the measured runtime includes representation extraction, \texttt{MiniRocket} feature extraction, ridge fitting, leave-one-out selection and prediction, but excludes model loading and pre-training.
Task-specific classifiers use the default \texttt{aeon} implementations of \texttt{tsml-eval}, with GPU acceleration for deep learning methods.
An untimed warm-up fit excludes \texttt{numba}~\citep{lam2015numba} compilation.

\paragraph{Runtime estimation.}
\texttt{HIVE-COTE 2}, \texttt{DrCIF} and \texttt{RIST} do not complete 24, 24 and 37 of the 128 datasets within the time limit, and \texttt{HIVE-COTE 1}, \texttt{TDE} and \texttt{Proximity Forest} more than 100.
For each incomplete method, the missing runtimes are estimated from the fully timed method with the smallest standard deviation of the log runtime ratio on the datasets completed by both, scaled by the exponential of the median log ratio.
\texttt{MrSQM}, whose timing run failed, is excluded from \cref{fig:cls-acc-vs-time}.
For \texttt{Chronos-3 (156M)}, evaluated after the timing run, the extraction time is measured on the same GPU, while the ridge classification time is taken from its classification run and multiplied by 0.67, the ratio between the timing run and the classification run measured for \texttt{TS-ICL} v2.
The runtime of \texttt{TIGER} is estimated from the measured runtimes of \texttt{QUANT}, \texttt{RDST} and \texttt{WEASEL-2}, three of its four transforms with their respective classifiers.
Their combined runtime is multiplied by 2.2, the ratio between the reported runtime of \texttt{TIGER} (20.65 hours) and that of the three methods (9.31 hours) on the same hardware in \citet{tiger2026}.
This factor accounts for the fourth transform, the out-of-fold training of the base learners and the meta-classifier.
Estimated runtimes are marked as such in \cref{fig:cls-acc-vs-time}.

% ---------------------------------------------------------------------------------------------------------------------
\newpage  % C.2 heading would otherwise sit alone at the bottom of the page
\subsection{Representations of frozen TSFMs}
\label{app:cls-representations}

\Cref{tab:cls-ablation-layers} complements \cref{sec:cls-representations} with paired dataset-level comparisons and computational costs for the seven frozen TSFMs.

\begin{table}[H]
\centering
\caption{Representations of frozen TSFMs on the UCR archive (128 datasets, 30 \texttt{tsml-eval} resamples). Top: mean accuracy, each row adding a step to the previous one (\texttt{MiniRocket} alone: 0.8628). Middle: datasets won / tied / lost by \texttt{TS-ICL} v2, all with $p < 10^{-4}$ (Wilcoxon) except against \texttt{Chronos-3 (156M)}: $p = 0.09$ for the last layer and $p = 2 \cdot 10^{-4}$ for several layers. Bottom: extraction time on the GPU and total fit and test time with representation (c); $^\dagger$ridge time estimated (Appendix~\ref{app:cls-protocol}).}
\label{tab:cls-ablation-layers}
\scalebox{0.70}{
\begin{tabular}{lccccccc}
\toprule
\textbf{Representation} & \textbf{\texttt{TS-ICL} v2} & \textbf{\texttt{MantisV2}} & \textbf{\texttt{Chronos-2}} & \textbf{\texttt{Tabby}} & \textbf{\texttt{Timestral-209M}} & \textbf{\texttt{t0-gamma}} & \textbf{\texttt{Chronos-3 (156M)}} \\
\midrule
Last layer, mean over time & \textbf{0.8358} & 0.8033 & 0.7974 & 0.8173 & 0.7992 & 0.8007 & 0.8255 \\
Several layers, means and PPV / max & \textbf{0.8769} & 0.8645 & 0.8574 & 0.8458 & 0.8419 & 0.8417 & 0.8677 \\
\quad + \texttt{MiniRocket} & \textbf{0.8845} & 0.8762 & 0.8742 & 0.8680 & 0.8686 & 0.8684 & 0.8790 \\
\quad + leave-one-out selection & \textbf{0.8857} & 0.8774 & 0.8773 & 0.8732 & 0.8722 & 0.8717 & 0.8814 \\
\midrule
\texttt{TS-ICL} v2 W/T/L, last layer & -- & 88/4/36 & 105/1/22 & 86/6/36 & 101/3/24 & 102/2/24 & 72/5/51 \\
\qquad several layers & -- & 81/7/40 & 94/11/23 & 111/4/13 & 108/2/18 & 114/1/13 & 73/12/43 \\
\qquad + \texttt{MiniRocket}, selection (c) & -- & 81/14/33 & 81/21/26 & 93/11/24 & 90/13/25 & 88/17/23 & 73/18/37 \\
\midrule
Extraction time (ms per series) & 1.94 & \textbf{0.43} & 1.68 & 13.52 & 1.80 & 1.12 & 1.45 \\
Fit + test time, 128 datasets (min) & 22.4 & \textbf{16.4} & 26.9 & 62.1 & 27.6 & 28.0 & 19.0$^\dagger$ \\
\bottomrule
\end{tabular}
}
\end{table}

\paragraph{Efficient representation extraction.}
Despite its timestamp-level representations, \texttt{TS-ICL} v2 extracts features in 1.94\,ms per series on average and completes the full classification pipeline on the 128 UCR datasets in 22.4 minutes.
For all evaluated TSFMs except \texttt{Tabby}, classification accounts for most of the total runtime.

\begin{figure}[H]
\centering
% generated by scripts/make_figures.py vs_minirocket (data/cls_tsfm_per_dataset.csv, 128 UCR datasets, final imputer)
\resizebox{\linewidth}{!}{% generated by scripts/make_figures.py -- do not edit by hand
\begin{tikzpicture}
\begin{axis}[scale only axis, width=15.0cm, height=3.0cm, xmin=0.3, xmax=128.7, ymin=-40, ymax=30, ybar=0pt, bar width=0.085cm, axis x line=none, axis y line*=left, y axis line style={gray!50}, ytick style={gray!50}, ytick={-40,-30,-20,-10,0,10,20,30}, yticklabel={$\pgfmathprintnumber{\tick}$}, ylabel={accuracy gain (points)}, label style={font=\sffamily\small}, tick label style={font=\sffamily\scriptsize}, ymajorgrids, grid style={gray!12}, clip=false]
\addplot[draw=none, fill=red!70!black] coordinates {(1,22.071) (2,17.179) (3,12.514) (4,11.636) (5,10.935) (6,9.529) (7,9.410) (8,9.320) (9,8.584) (10,6.778) (11,6.333) (12,6.066) (13,5.904) (14,5.897) (15,5.616) (16,5.600) (17,5.527) (18,4.959) (19,4.916) (20,4.596) (21,4.461) (22,4.247) (23,4.104) (24,3.455) (25,3.271) (26,3.257) (27,2.867) (28,2.743) (29,2.511) (30,2.421) (31,2.407) (32,2.404) (33,2.400) (34,2.381) (35,2.333) (36,2.316) (37,2.300) (38,2.282) (39,2.222) (40,2.017) (41,1.834) (42,1.800) (43,1.756) (44,1.598) (45,1.559) (46,1.466) (47,1.396) (48,1.358) (49,1.260) (50,1.078) (51,1.061) (52,0.921) (53,0.909) (54,0.894) (55,0.882) (56,0.860) (57,0.833) (58,0.824) (59,0.800) (60,0.733) (61,0.719) (62,0.718) (63,0.667) (64,0.647) (65,0.601) (66,0.573) (67,0.542) (68,0.541) (69,0.510) (70,0.498) (71,0.438) (72,0.422) (73,0.399) (74,0.374) (75,0.354) (76,0.343) (77,0.317) (78,0.306) (79,0.289) (80,0.278) (81,0.256) (82,0.245) (83,0.218) (84,0.209) (85,0.204) (86,0.195) (87,0.161) (88,0.120) (89,0.096) (90,0.072)};
\addplot[draw=none, fill=gray!60] coordinates {(91,0.050) (92,0.042) (93,0.034) (94,0.033) (95,0.019) (96,0.006) (97,0.000) (98,0.000) (99,0.000) (100,-0.032)};
\addplot[draw=none, fill=blue!60!black] coordinates {(101,-0.127) (102,-0.152) (103,-0.260) (104,-0.265) (105,-0.309) (106,-0.362) (107,-0.368) (108,-0.434) (109,-0.455) (110,-0.495) (111,-0.531) (112,-0.622) (113,-0.687) (114,-0.767) (115,-0.778) (116,-1.000) (117,-1.039) (118,-1.333) (119,-1.333) (120,-1.926) (121,-2.033) (122,-2.436) (123,-3.073) (124,-3.436) (125,-4.465) (126,-9.776) (127,-16.410) (128,-30.272)};
\draw[gray!70] (axis cs:0.3,0) -- (axis cs:128.7,0);
\draw[gray!55, thin] (axis cs:1,22.071) -- (axis cs:6.5,27.20);
\node[anchor=west, font=\sffamily\scriptsize, inner sep=1.5pt] at (axis cs:6.5,27.20) {\texttt{ScreenType} ($+22$)};
\draw[gray!55, thin] (axis cs:2,17.179) -- (axis cs:6.5,19.92);
\node[anchor=west, font=\sffamily\scriptsize, inner sep=1.5pt] at (axis cs:6.5,19.92) {\texttt{GestureMidAirD3} ($+17$)};
\draw[gray!55, thin] (axis cs:128,-30.272) -- (axis cs:121.5,-37.20);
\node[anchor=east, font=\sffamily\scriptsize, inner sep=1.5pt] at (axis cs:121.5,-37.20) {\texttt{PigAirwayPressure} ($-30$)};
\draw[gray!55, thin] (axis cs:127,-16.410) -- (axis cs:121.5,-28.80);
\node[anchor=east, font=\sffamily\scriptsize, inner sep=1.5pt] at (axis cs:121.5,-28.80) {\texttt{PigArtPressure} ($-16$)};
\draw[gray!55, thin] (axis cs:126,-9.776) -- (axis cs:121.5,-20.40);
\node[anchor=east, font=\sffamily\scriptsize, inner sep=1.5pt] at (axis cs:121.5,-20.40) {\texttt{PigCVP} ($-10$)};
\node[font=\sffamily\small, text=red!70!black, anchor=south] at (axis cs:45.0,-37.2) {\texttt{TS-ICL} v2 better on 90 datasets};
\node[font=\sffamily\scriptsize, text=gray!80, anchor=south] at (axis cs:95.5,1.68) {10 ties};
\node[font=\sffamily\small, text=blue!60!black, anchor=north] at (axis cs:114.0,27.2) {\texttt{MiniRocket} better on 28};
\end{axis}
\end{tikzpicture}}
\caption{Accuracy gain of the representation (b) of \texttt{TS-ICL} v2 over \texttt{MiniRocket}, with the same ridge classifier, on each of the 128 UCR datasets, sorted. Combining both kernels raises the mean accuracy from 0.877 and 0.863 to 0.884, and 0.886 with the selection (c).}
\label{fig:cls-minirocket}
\end{figure}
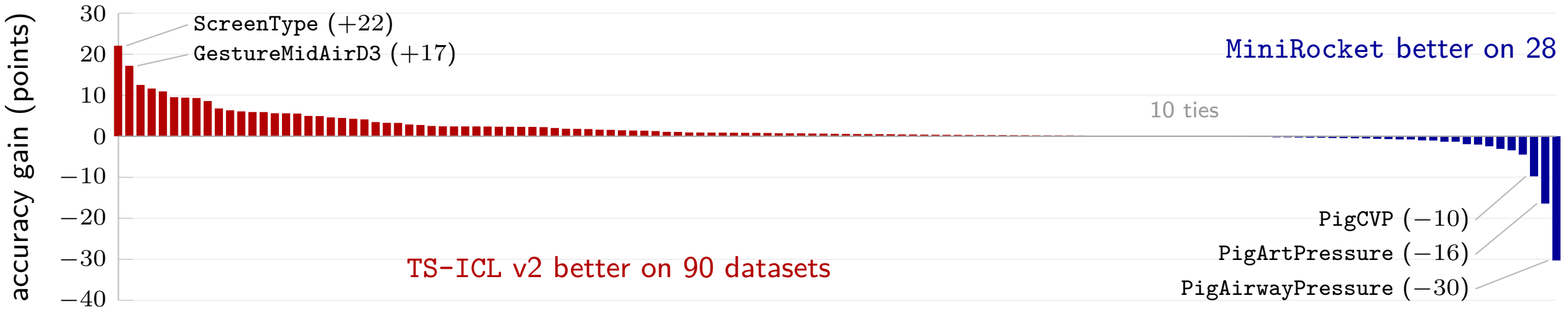

\paragraph{Complementarity with random convolutions.}
Without random convolutions, \texttt{TS-ICL} v2 representations outperform \texttt{MiniRocket} on 90 of the 128 UCR datasets, with particularly large gains on \texttt{ScreenType} (+22 percentage points) and \texttt{GestureMidAirD3} (+17).
Conversely, \texttt{MiniRocket} remains more accurate on 28 datasets, including \texttt{PigAirwayPressure} ($-30$), \texttt{PigArtPressure} ($-16$) and \texttt{PigCVP} ($-10$) (\cref{fig:cls-minirocket}).
This complementarity motivates combining the two feature sets rather than relying on either alone.

% ---------------------------------------------------------------------------------------------------------------------
\subsection{Dataset-level comparison with HIVE-COTE 2}
\label{app:cls-hc2}

\begin{figure}[h!]
\centering
% generated by scripts/make_figures.py vs_hc2 (same 112 datasets and resamples as tab-cls-all)
\resizebox{\linewidth}{!}{% generated by scripts/make_figures.py -- do not edit by hand
\begin{tikzpicture}
\begin{axis}[scale only axis, width=15.0cm, height=3.0cm, xmin=0.3, xmax=112.7, ymin=-15, ymax=10, ybar=0pt, bar width=0.085cm, axis x line=none, axis y line*=left, y axis line style={gray!50}, ytick style={gray!50}, ytick={-15,-10,-5,0,5,10}, yticklabel={$\pgfmathprintnumber{\tick}$}, ylabel={accuracy gain (points)}, label style={font=\sffamily\small}, tick label style={font=\sffamily\scriptsize}, ymajorgrids, grid style={gray!12}, clip=false]
\addplot[draw=none, fill=red!70!black] coordinates {(1,8.852) (2,6.222) (3,5.476) (4,4.567) (5,3.699) (6,3.074) (7,3.043) (8,2.800) (9,2.733) (10,2.689) (11,2.568) (12,2.458) (13,2.220) (14,2.200) (15,2.091) (16,2.069) (17,2.026) (18,1.882) (19,1.818) (20,1.766) (21,1.711) (22,1.667) (23,1.662) (24,1.595) (25,1.489) (26,1.469) (27,1.429) (28,1.395) (29,1.374) (30,1.294) (31,1.220) (32,1.111) (33,1.102) (34,1.088) (35,1.034) (36,1.000) (37,0.944) (38,0.933) (39,0.900) (40,0.778) (41,0.697) (42,0.671) (43,0.666) (44,0.617) (45,0.578) (46,0.462) (47,0.455) (48,0.453) (49,0.441) (50,0.440) (51,0.411) (52,0.372) (53,0.354) (54,0.336) (55,0.231) (56,0.144) (57,0.139) (58,0.133) (59,0.119) (60,0.107) (61,0.089)};
\addplot[draw=none, fill=gray!60] coordinates {(62,0.022) (63,0.011) (64,0.011) (65,0.000) (66,0.000) (67,0.000) (68,0.000) (69,0.000) (70,0.000) (71,-0.000) (72,-0.002) (73,-0.003)};
\addplot[draw=none, fill=blue!60!black] coordinates {(74,-0.063) (75,-0.067) (76,-0.075) (77,-0.084) (78,-0.108) (79,-0.120) (80,-0.156) (81,-0.161) (82,-0.161) (83,-0.189) (84,-0.247) (85,-0.267) (86,-0.299) (87,-0.309) (88,-0.313) (89,-0.448) (90,-0.540) (91,-0.667) (92,-0.756) (93,-0.789) (94,-0.791) (95,-0.800) (96,-0.867) (97,-0.963) (98,-1.106) (99,-1.299) (100,-1.467) (101,-1.667) (102,-1.933) (103,-2.597) (104,-2.628) (105,-2.667) (106,-2.704) (107,-4.128) (108,-4.583) (109,-4.843) (110,-10.817) (111,-12.637) (112,-14.340)};
\draw[gray!70] (axis cs:0.3,0) -- (axis cs:112.7,0);
\draw[gray!55, thin] (axis cs:1,8.852) -- (axis cs:6.5,9.00);
\node[anchor=west, font=\sffamily\scriptsize, inner sep=1.5pt] at (axis cs:6.5,9.00) {\texttt{Lightning2} ($+9$)};
\draw[gray!55, thin] (axis cs:2,6.222) -- (axis cs:6.5,6.40);
\node[anchor=west, font=\sffamily\scriptsize, inner sep=1.5pt] at (axis cs:6.5,6.40) {\texttt{Beef} ($+6$)};
\draw[gray!55, thin] (axis cs:112,-14.340) -- (axis cs:105.5,-14.00);
\node[anchor=east, font=\sffamily\scriptsize, inner sep=1.5pt] at (axis cs:105.5,-14.00) {\texttt{EthanolLevel} ($-14$)};
\draw[gray!55, thin] (axis cs:111,-12.637) -- (axis cs:105.5,-11.00);
\node[anchor=east, font=\sffamily\scriptsize, inner sep=1.5pt] at (axis cs:105.5,-11.00) {\texttt{SemgHandMovementCh2} ($-13$)};
\draw[gray!55, thin] (axis cs:110,-10.817) -- (axis cs:105.5,-8.00);
\node[anchor=east, font=\sffamily\scriptsize, inner sep=1.5pt] at (axis cs:105.5,-8.00) {\texttt{PigAirwayPressure} ($-11$)};
\node[font=\sffamily\small, text=red!70!black, anchor=south] at (axis cs:30.5,-14) {\texttt{TS-ICL} v2 better on 61 datasets};
\node[font=\sffamily\scriptsize, text=gray!80, anchor=south] at (axis cs:67.5,0.60) {12 ties};
\node[font=\sffamily\small, text=blue!60!black, anchor=north] at (axis cs:92.5,9) {\texttt{HIVE-COTE 2} better on 39};
\end{axis}
\end{tikzpicture}}
\caption{Accuracy gain of \texttt{TS-ICL} v2 over \texttt{HIVE-COTE 2} on each of the 112 UCR datasets, in points, sorted from the largest gain to the largest loss; both accuracies are means over the same 30 \texttt{tsml-eval} resamples, and differences below 0.05 point count as ties. \texttt{TS-ICL} v2 reaches this accuracy about 270 times faster than \texttt{HIVE-COTE 2}: 21 minutes for the 112 datasets, against an estimated 95 hours (\cref{fig:cls-acc-vs-time}).}
\label{fig:cls-vs-hc2}
\end{figure}
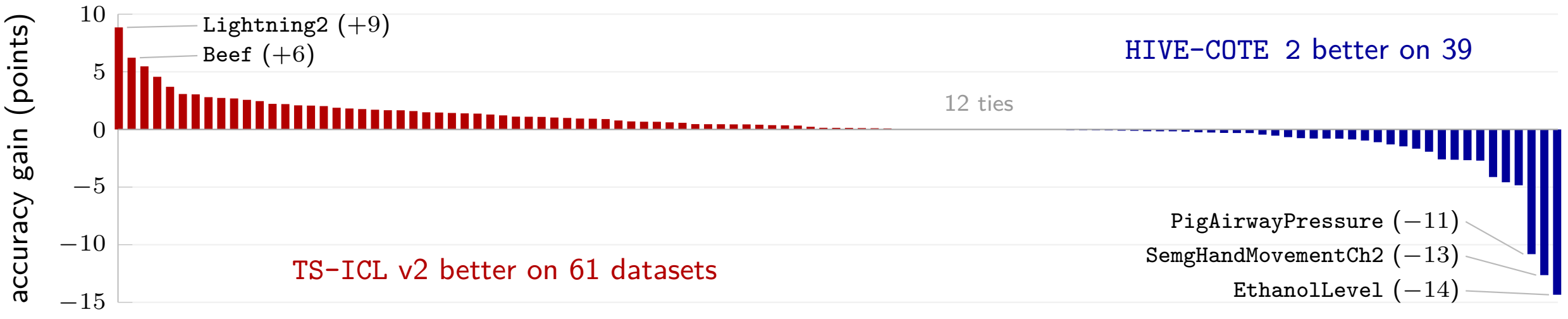

The accuracy advantage of \texttt{TS-ICL} v2 over \texttt{HIVE-COTE 2} extends across the UCR archive: it wins on 61 of the 112 common datasets, ties on 12 and loses on 39 (\cref{fig:cls-vs-hc2}).
Its largest gains occur on \texttt{Lightning2} (+9 percentage points) and \texttt{Beef} (+6).
Its largest losses occur on \texttt{EthanolLevel} ($-14$), \texttt{SemgHandMovementCh2} ($-13$) and \texttt{PigAirwayPressure} ($-11$).
The result on \texttt{EthanolLevel}, a long spectral dataset, echoes the difficulty observed on \texttt{EthanolConcentration} in the multivariate setting (\cref{app:cls-uea}).

% ---------------------------------------------------------------------------------------------------------------------
\subsection{Comparison with classification foundation models}
\label{app:cls-official}
\label{app:cls-rocketpfn}

\paragraph{Comparison with RocketPFN.}
\texttt{RocketPFN}~\citep{rocketpfn2026} combines random convolutional features with \texttt{TabPFN}~\citep{hollmann2025accurate} v2.5 for in-context classification.
Its limit of ten classes restricts the reported UCR evaluation to 103 datasets.
Since its resamples differ from those of \texttt{tsml-eval}, comparisons are paired at the dataset level using mean accuracies, rather than identical train/test splits.
\texttt{TS-ICL} v2 outperforms both the default \texttt{RocketPFN} ensemble of ten kernel groups (0.8971 \versus 0.8940, 61 wins and 30 losses, $p < 10^{-3}$) and its single-group variant (0.8874, $p < 10^{-8}$), with two-sided Wilcoxon signed-rank tests on the per-dataset accuracies (\cref{tab:cls-ucr-rocketpfn}).

\begin{table}[H]
\centering
\caption{UCR archive, against \texttt{RocketPFN}~\citep{rocketpfn2026}: the datasets with at most 10 classes, the limit of its in-context classifier, with its published accuracies, means over 30 resamples from Table 4 of its paper (103 datasets). W/T/L: datasets won / tied / lost by \texttt{TS-ICL} v2; $p$: two-sided Wilcoxon signed-rank test on the per-dataset accuracies. \texttt{ElectricDevices}: \texttt{TS-ICL} v2 on its first 11 resamples.}
\label{tab:cls-ucr-rocketpfn}
\scalebox{0.8}{
\begin{tabular}{lcccc}
\toprule
\textbf{Method} & \textbf{Accuracy} & \textbf{Mean rank} & \textbf{W/T/L} & $p$ \\
\midrule
\texttt{TS-ICL} v2 & \textbf{0.8971} & 1.55 & -- & -- \\
\texttt{RocketPFN} ($G = 10$) & 0.8940 & 1.74 & 61/12/30 & $9.3\cdot 10^{-4}$ \\
\texttt{RocketPFN} ($G = 1$) & 0.8874 & 2.71 & 80/8/15 & $1.4\cdot 10^{-9}$ \\
\bottomrule
\end{tabular}
}
\end{table}

\paragraph{Comparisons on the official split.}
Classification foundation models evaluated only on the official train/test split are compared separately using their published accuracies.
These comparisons cover UCR and UEA (\cref{tab:cls-ucr-tsfm,tab:cls-uea-tsfm,tab:cls-ucr-timee}) and are restricted to the datasets shared by the compared methods.

\begin{table}[H]
\centering
\caption{UCR, official split, against classification foundation models (published accuracies: MantisV2 and Mantis+ with a logistic-regression head, ChorusTIC in context) (128 datasets). W/T/L and $p$ as in \cref{tab:cls-ucr-rocketpfn}.}
\label{tab:cls-ucr-tsfm}
\scalebox{0.8}{
\begin{tabular}{lcccc}
\toprule
\textbf{Method} & \textbf{Accuracy} & \textbf{Mean rank} & \textbf{W/T/L} & $p$ \\
\midrule
\texttt{TS-ICL} v2 & \textbf{0.8742} & 1.36 & -- & -- \\
\texttt{MantisV2} + LR & 0.8360 & 2.54 & 100/15/13 & $1.9\cdot 10^{-16}$ \\
\texttt{Mantis+} + LR & 0.8283 & 2.96 & 109/10/9 & $7.5\cdot 10^{-19}$ \\
\texttt{ChorusTIC} & 0.8116 & 3.14 & 109/9/10 & $1.2\cdot 10^{-17}$ \\
\bottomrule
\end{tabular}
}
\end{table}
\begin{table}[H]
\centering
\caption{UEA, official split, against classification foundation models (23 datasets). W/T/L and $p$ as in \cref{tab:cls-ucr-rocketpfn}. $^\dagger$As re-evaluated in the ChorusTIC paper.}
\label{tab:cls-uea-tsfm}
\scalebox{0.8}{
\begin{tabular}{lcccc}
\toprule
\textbf{Method} & \textbf{Accuracy} & \textbf{Mean rank} & \textbf{W/T/L} & $p$ \\
\midrule
\texttt{TS-ICL} v2 & \textbf{0.7567} & 1.39 & -- & -- \\
\texttt{ChorusTIC} & 0.7066 & 2.20 & 17/3/3 & 0.002 \\
\texttt{MantisV2} + LR$^\dagger$ & 0.6871 & 2.41 & 15/5/3 & 0.001 \\
\bottomrule
\end{tabular}
}
\end{table}
\begin{table}[H]
\centering
\caption{UCR archive, official split, against \texttt{TimEE}~\citep{kuken2026timee} and the methods of its accuracy tables (published accuracies) (99 datasets). W/T/L and $p$ as in \cref{tab:cls-ucr-rocketpfn}. $^\ast$Frozen embeddings with an untuned random forest in that paper, a weaker head than the ridge classifier used here.}
\label{tab:cls-ucr-timee}
\scalebox{0.78}{
\begin{tabular}{lcccc}
\toprule
\textbf{Method} & \textbf{Accuracy} & \textbf{Mean rank} & \textbf{W/T/L} & $p$ \\
\midrule
\texttt{TS-ICL} v2 & \textbf{0.8864} & 3.15 & -- & -- \\
\texttt{MiniRocket} & 0.8708 & 4.72 & 62/20/17 & $3.4\cdot 10^{-7}$ \\
\texttt{Hydra} & 0.8684 & 4.94 & 60/19/20 & $1.9\cdot 10^{-6}$ \\
\texttt{InceptionTime} & 0.8573 & 4.97 & 61/16/22 & $2.9\cdot 10^{-6}$ \\
\texttt{TimEE} & 0.8631 & 5.39 & 64/15/20 & $1.1\cdot 10^{-5}$ \\
\texttt{TiRex} + RF$^\ast$ & 0.8505 & 6.26 & 75/10/14 & $1.1\cdot 10^{-9}$ \\
\texttt{MantisV2} + RF$^\ast$ & 0.8428 & 6.84 & 73/13/13 & $6.1\cdot 10^{-11}$ \\
\texttt{TS2Vec} & 0.8360 & 7.07 & 74/13/12 & $3.3\cdot 10^{-11}$ \\
\texttt{Chronos-2} + RF$^\ast$ & 0.8363 & 7.15 & 77/12/10 & $3.4\cdot 10^{-12}$ \\
\texttt{MOMENT} + RF$^\ast$ & 0.8113 & 8.90 & 88/5/6 & $3.2\cdot 10^{-15}$ \\
\texttt{NuTime} + RF$^\ast$ & 0.7937 & 9.86 & 88/7/4 & $5.0\cdot 10^{-16}$ \\
\texttt{Catch22} & 0.7771 & 10.73 & 93/4/2 & $9.9\cdot 10^{-17}$ \\
\texttt{TICT} & 0.7576 & 11.02 & 92/4/3 & $1.7\cdot 10^{-16}$ \\
\bottomrule
\end{tabular}
}
\end{table}

% ---------------------------------------------------------------------------------------------------------------------
\subsection{Multivariate time series classification}
\label{app:cls-uea}

\paragraph{Experimental protocol.}
The classification pipeline of \cref{sec:cls-representations} is evaluated on the 26 equal-length multivariate datasets of the UEA archive~\citep{bagnall2018uea}, with the official split and 29 stratified resamples of Appendix~\ref{app:cls-protocol}.
\texttt{TS-ICL} v2 encodes each channel conditioned on the other channels as covariates, retaining only the representations of the target channel.
For datasets with more than 25 channels, the 24 channels with the highest absolute Pearson correlation with the target are retained as covariates.
Computed over all training and test series without labels, this selection is an unsupervised transductive preprocessing step.
For the other TSFMs, the univariate feature extraction of \cref{sec:cls-method}, which builds on the protocol of \citet{auer2025forecastingfeatures}, is extended to multivariate series by encoding each channel independently, even for models supporting multivariate inputs.
For all TSFMs, the multivariate kernel averages the per-channel linear kernels, which amounts, up to a constant factor, to a linear kernel on the concatenated per-channel representations, whereas \texttt{MiniRocket} operates directly on the multivariate series.
The 17\,984 steps of \texttt{EigenWorms} are average-pooled over windows of five steps (limit of 4096).
To bound memory, kernels are accumulated channel by channel for \texttt{TS-ICL} v2 on the three datasets with the most channels (\texttt{FaceDetection}, \texttt{PEMS-SF} and \texttt{DuckDuckGeese}) and for the other TSFMs on every dataset, with standardization statistics computed once on the official training split, which may include test series of a resample: an unsupervised transductive choice.

\paragraph{Complementarity of representations.}
Combining frozen \texttt{TS-ICL} v2 representations with \texttt{MiniRocket} features yields a mean accuracy of 0.746, further improved to 0.752 through leave-one-out kernel selection.

\paragraph{Classification accuracy.}
\texttt{TS-ICL} v2 achieves the highest mean accuracy and best mean rank among the 17 evaluated classifiers (\cref{tab:cls-uea}).
It numerically outperforms \texttt{Chronos-3 (156M)} (\accUEA{} \versus 0.7487), \texttt{Chronos-2} (\accUEA{} \versus 0.7471) and \texttt{HIVE-COTE 2} (\accUEA{} \versus \accUEAHCtwo{}), although none of these differences is statistically significant after Holm correction ($p = 0.58$ in all three comparisons).
On the official split, it outperforms \texttt{ChorusTIC}~\citep{chorustic2026} by 5.0 percentage points (0.757 \versus 0.707).

\begin{table}[h!]
\centering
\caption{UEA archive, 26 equal-length datasets, 30 \texttt{tsml-eval} resamples: mean accuracy, mean rank among the 17 methods, and win rate of \texttt{TS-ICL} v2 against each method (wins plus half the ties, per dataset), with wins / ties / losses and Holm-corrected Wilcoxon signed-rank $p$-values. \texttt{TS-ICL} v2 encodes each channel with the other channels as covariates; the other TSFMs encode each channel alone. TSFMs use representation (c) with the ridge classifier and the leave-one-out selection. Best results are in \textbf{bold}.}
\label{tab:cls-uea}
\scalebox{0.78}{
\begin{tabular}{llccccc}
\toprule
\textbf{Method} & \textbf{Family} & \textbf{Accuracy} & \textbf{Mean rank} & \textbf{Win rate of \texttt{TS-ICL} v2} & \textbf{W / T / L} & $p$ (Holm) \\
\midrule
\rowcolor{oursrow} \texttt{TS-ICL} v2 & TSFM + ridge (c) & \textbf{0.7519} & \textbf{5.37} & -- & -- & -- \\
\texttt{Chronos-3 (156M)} & TSFM + ridge (c) & 0.7487 & 6.40 & 0.58 & 14 / 2 / 10 & 0.58 \\
\texttt{HC2} & hybrid & 0.7448 & 6.40 & 0.56 & 14 / 1 / 11 & 0.58 \\
\texttt{Chronos-2} & TSFM + ridge (c) & 0.7471 & 6.52 & 0.65 & 17 / 0 / 9 & 0.58 \\
\texttt{MantisV2} & TSFM + ridge (c) & 0.7351 & 7.15 & 0.69 & 17 / 2 / 7 & 0.11 \\
\texttt{t0-gamma} & TSFM + ridge (c) & 0.7392 & 7.63 & 0.75 & 19 / 1 / 6 & 0.12 \\
\texttt{Timestral-209M} & TSFM + ridge (c) & 0.7373 & 8.00 & 0.71 & 18 / 1 / 7 & 0.15 \\
\texttt{Tabby} & TSFM + ridge (c) & 0.7364 & 8.50 & 0.81 & 21 / 0 / 5 & 0.01 \\
\texttt{Arsenal} & convolution & 0.7221 & 8.62 & 0.71 & 18 / 1 / 7 & 0.06 \\
\texttt{ROCKET} & convolution & 0.7212 & 8.63 & 0.73 & 19 / 0 / 7 & 0.06 \\
\texttt{HC1} & hybrid & 0.7223 & 10.27 & 0.67 & 17 / 1 / 8 & 0.09 \\
\texttt{DrCIF} & interval & 0.7243 & 10.40 & 0.81 & 21 / 0 / 5 & 0.06 \\
\texttt{ResNet} & deep learning & 0.6798 & 10.77 & 0.71 & 18 / 1 / 7 & 0.06 \\
\texttt{CIF} & interval & 0.7277 & 10.94 & 0.85 & 22 / 0 / 4 & 0.02 \\
\texttt{TDE} & dictionary & 0.7021 & 11.52 & 0.73 & 19 / 0 / 7 & 0.08 \\
\texttt{STC} & shapelet & 0.7032 & 12.65 & 0.81 & 21 / 0 / 5 & 0.06 \\
\texttt{1NN-DTW$_D$} & distance & 0.6626 & 13.21 & 0.81 & 21 / 0 / 5 & $<10^{-2}$ \\
\bottomrule
\end{tabular}
}
\end{table}

\paragraph{Strengths and limitations.}
The largest gains over \texttt{HIVE-COTE 2} occur on \texttt{HandMovementDirection} and \texttt{DuckDuckGeese} (+24 and +17 percentage points), while the largest losses occur on \texttt{EthanolConcentration} ($-30$) and \texttt{PEMS-SF} ($-11$).
\texttt{EthanolConcentration} alone reduces the mean accuracy advantage over \texttt{HIVE-COTE 2} from 1.9 to 0.7 percentage points.
Together with the result on \texttt{EthanolLevel} on UCR, this suggests a potential limitation on spectral data.
On \texttt{PEMS-SF}, each of the 963 channels is encoded using only its 24 most correlated channels as covariates, potentially limiting the cross-channel information available to the model.

\FloatBarrier
% ---------------------------------------------------------------------------------------------------------------------
\subsection{Per-dataset results}
\label{app:cls-perdataset}

\begin{small}
\begin{longtable}{lcccc}
\caption{UCR archive: accuracy per dataset, mean over the 30 tsml-eval resamples.}\label{tab:cls-ucr-all}\\
\toprule
\textbf{Dataset} & \texttt{TS-ICL} v2 & \texttt{TIGER} & \texttt{HC2} & \texttt{MR-Hydra} \\
\midrule
\endfirsthead
\toprule
\textbf{Dataset} & \texttt{TS-ICL} v2 & \texttt{TIGER} & \texttt{HC2} & \texttt{MR-Hydra} \\
\midrule
\endhead
\bottomrule
\endfoot
ACSF1 & 0.870 & \textbf{0.871} & 0.848 & 0.834 \\
Adiac & \textbf{0.825} & 0.821 & 0.794 & \textbf{0.824} \\
ArrowHead & \textbf{0.914} & 0.882 & 0.899 & 0.897 \\
BME & 0.999 & 0.999 & 0.999 & \textbf{1.000} \\
Beef & \textbf{0.783} & 0.778 & 0.721 & 0.763 \\
BeetleFly & 0.897 & \textbf{0.935} & 0.923 & 0.912 \\
BirdChicken & 0.942 & 0.933 & \textbf{0.948} & 0.910 \\
CBF & \textbf{1.000} & 0.995 & 0.998 & 0.993 \\
Car & \textbf{0.932} & 0.922 & 0.921 & 0.928 \\
Chinatown & 0.970 & \textbf{0.972} & 0.969 & 0.966 \\
ChlorineConcentration & \textbf{0.818} & 0.811 & 0.763 & 0.783 \\
CinCECGTorso & 0.945 & 0.991 & \textbf{0.993} & 0.977 \\
Coffee & \textbf{1.000} & \textbf{1.000} & \textbf{1.000} & \textbf{1.000} \\
Computers & \textbf{0.889} & 0.879 & 0.862 & 0.867 \\
CricketX & \textbf{0.851} & 0.824 & 0.841 & 0.826 \\
CricketY & \textbf{0.864} & 0.841 & 0.844 & 0.844 \\
CricketZ & \textbf{0.869} & 0.850 & 0.867 & 0.847 \\
Crop & 0.777 & \textbf{0.791} & 0.762 & 0.778 \\
DiatomSizeReduction & \textbf{0.957} & 0.918 & 0.929 & 0.950 \\
DistalPhalanxOutlineAgeGroup & \textbf{0.815} & 0.795 & 0.813 & 0.807 \\
DistalPhalanxOutlineCorrect & 0.840 & \textbf{0.848} & 0.828 & 0.840 \\
DistalPhalanxTW & 0.701 & \textbf{0.725} & 0.709 & 0.696 \\
ECG200 & \textbf{0.905} & 0.878 & 0.896 & \textbf{0.905} \\
ECG5000 & 0.948 & 0.948 & \textbf{0.948} & 0.948 \\
ECGFiveDays & \textbf{0.993} & 0.991 & 0.992 & 0.991 \\
EOGHorizontalSignal & 0.863 & 0.841 & 0.818 & \textbf{0.872} \\
EOGVerticalSignal & \textbf{0.808} & 0.787 & 0.781 & \textbf{0.808} \\
Earthquakes & \textbf{0.750} & 0.739 & 0.747 & 0.748 \\
ElectricDevices & \textbf{0.923} & 0.921 & 0.902 & 0.903 \\
EthanolLevel & 0.672 & \textbf{0.898} & 0.816 & 0.721 \\
FaceAll & 0.984 & 0.981 & \textbf{0.987} & 0.984 \\
FaceFour & 0.933 & 0.947 & \textbf{0.979} & 0.903 \\
FacesUCR & 0.973 & 0.965 & \textbf{0.974} & 0.971 \\
FiftyWords & 0.844 & 0.788 & 0.822 & \textbf{0.846} \\
Fish & \textbf{0.983} & 0.980 & 0.982 & 0.982 \\
FordA & 0.957 & \textbf{0.982} & 0.955 & 0.955 \\
FordB & 0.937 & \textbf{0.942} & 0.934 & 0.931 \\
FreezerRegularTrain & 0.999 & \textbf{1.000} & \textbf{0.999} & 0.998 \\
FreezerSmallTrain & 0.986 & 0.983 & \textbf{0.994} & 0.988 \\
GunPoint & 0.996 & 0.995 & \textbf{0.998} & 0.996 \\
GunPointAgeSpan & \textbf{0.997} & 0.994 & \textbf{0.997} & \textbf{0.997} \\
GunPointMaleVersusFemale & 0.999 & 0.998 & \textbf{1.000} & \textbf{1.000} \\
GunPointOldVersusYoung & \textbf{1.000} & \textbf{1.000} & \textbf{1.000} & \textbf{1.000} \\
Ham & 0.854 & 0.842 & \textbf{0.860} & 0.851 \\
HandOutlines & 0.954 & \textbf{0.960} & 0.938 & 0.952 \\
Haptics & \textbf{0.560} & 0.555 & 0.553 & 0.536 \\
Herring & 0.616 & \textbf{0.635} & 0.619 & 0.631 \\
HouseTwenty & 0.980 & \textbf{0.985} & 0.984 & 0.981 \\
InlineSkate & 0.507 & \textbf{0.568} & 0.526 & 0.508 \\
InsectEPGRegularTrain & 0.999 & \textbf{1.000} & \textbf{1.000} & \textbf{1.000} \\
InsectEPGSmallTrain & 0.973 & \textbf{1.000} & \textbf{1.000} & 0.985 \\
InsectWingbeatSound & \textbf{0.681} & 0.677 & 0.657 & 0.667 \\
ItalyPowerDemand & 0.963 & 0.961 & 0.963 & \textbf{0.965} \\
LargeKitchenAppliances & \textbf{0.956} & 0.948 & 0.939 & 0.941 \\
Lightning2 & \textbf{0.858} & 0.766 & 0.770 & 0.756 \\
Lightning7 & \textbf{0.830} & 0.786 & 0.793 & 0.804 \\
Mallat & 0.974 & 0.971 & \textbf{0.977} & 0.953 \\
Meat & \textbf{0.994} & 0.983 & 0.984 & 0.984 \\
MedicalImages & \textbf{0.824} & 0.805 & 0.811 & 0.810 \\
MiddlePhalanxOutlineAgeGroup & \textbf{0.720} & 0.696 & 0.689 & 0.657 \\
MiddlePhalanxOutlineCorrect & 0.841 & \textbf{0.854} & 0.831 & 0.850 \\
MiddlePhalanxTW & 0.587 & \textbf{0.591} & 0.570 & 0.547 \\
MixedShapesRegularTrain & 0.979 & \textbf{0.983} & 0.975 & 0.982 \\
MixedShapesSmallTrain & 0.953 & \textbf{0.960} & 0.954 & 0.959 \\
MoteStrain & 0.925 & \textbf{0.942} & 0.928 & 0.904 \\
NonInvasiveFetalECGThorax1 & \textbf{0.960} & 0.948 & 0.955 & \textbf{0.960} \\
NonInvasiveFetalECGThorax2 & \textbf{0.969} & 0.960 & 0.964 & 0.968 \\
OSULeaf & 0.972 & \textbf{0.976} & 0.969 & 0.969 \\
OliveOil & 0.898 & \textbf{0.900} & 0.888 & 0.898 \\
PhalangesOutlinesCorrect & 0.857 & \textbf{0.869} & 0.843 & 0.859 \\
Phoneme & 0.371 & \textbf{0.397} & \textbf{0.397} & 0.365 \\
PigAirwayPressure & 0.849 & 0.865 & \textbf{0.957} & 0.728 \\
PigArtPressure & 0.956 & 0.963 & \textbf{0.982} & 0.927 \\
PigCVP & 0.913 & 0.928 & \textbf{0.930} & 0.853 \\
Plane & \textbf{1.000} & \textbf{1.000} & \textbf{1.000} & \textbf{1.000} \\
PowerCons & 0.984 & \textbf{0.993} & 0.976 & 0.980 \\
ProximalPhalanxOutlineAgeGroup & \textbf{0.862} & 0.846 & 0.857 & 0.845 \\
ProximalPhalanxOutlineCorrect & 0.907 & 0.906 & 0.892 & \textbf{0.910} \\
ProximalPhalanxTW & 0.802 & 0.808 & \textbf{0.813} & 0.801 \\
RefrigerationDevices & 0.809 & 0.805 & \textbf{0.817} & 0.749 \\
Rock & 0.863 & \textbf{0.883} & 0.877 & 0.874 \\
ScreenType & \textbf{0.760} & 0.726 & 0.754 & 0.681 \\
SemgHandGenderCh2 & 0.965 & \textbf{0.972} & \textbf{0.973} & 0.946 \\
SemgHandMovementCh2 & 0.777 & \textbf{0.912} & 0.903 & 0.770 \\
SemgHandSubjectCh2 & 0.945 & \textbf{0.971} & 0.955 & 0.925 \\
ShapeletSim & \textbf{1.000} & \textbf{1.000} & \textbf{1.000} & \textbf{1.000} \\
ShapesAll & \textbf{0.948} & \textbf{0.948} & 0.931 & 0.945 \\
SmallKitchenAppliances & \textbf{0.853} & 0.850 & 0.842 & 0.833 \\
SmoothSubspace & 0.990 & \textbf{0.995} & 0.980 & 0.984 \\
SonyAIBORobotSurface1 & \textbf{0.957} & 0.946 & 0.950 & 0.944 \\
SonyAIBORobotSurface2 & \textbf{0.945} & 0.942 & 0.940 & \textbf{0.945} \\
StarLightCurves & 0.982 & \textbf{0.983} & 0.982 & 0.981 \\
Strawberry & 0.978 & 0.980 & \textbf{0.980} & 0.980 \\
SwedishLeaf & \textbf{0.982} & 0.966 & 0.962 & 0.972 \\
Symbols & 0.972 & \textbf{0.974} & 0.973 & 0.972 \\
SyntheticControl & 0.997 & 0.996 & \textbf{0.999} & 0.992 \\
ToeSegmentation1 & 0.948 & 0.952 & \textbf{0.955} & 0.931 \\
ToeSegmentation2 & 0.923 & 0.957 & \textbf{0.964} & 0.940 \\
Trace & \textbf{1.000} & \textbf{1.000} & \textbf{1.000} & \textbf{1.000} \\
TwoLeadECG & 0.997 & 0.998 & \textbf{0.998} & 0.997 \\
TwoPatterns & \textbf{1.000} & \textbf{1.000} & \textbf{1.000} & \textbf{1.000} \\
UMD & \textbf{0.991} & 0.988 & 0.986 & 0.985 \\
UWaveGestureLibraryAll & 0.982 & \textbf{0.984} & 0.975 & \textbf{0.983} \\
UWaveGestureLibraryX & 0.877 & \textbf{0.884} & 0.863 & 0.878 \\
UWaveGestureLibraryY & 0.815 & \textbf{0.822} & 0.790 & 0.814 \\
UWaveGestureLibraryZ & 0.820 & \textbf{0.834} & 0.801 & 0.822 \\
Wafer & \textbf{1.000} & \textbf{1.000} & \textbf{1.000} & \textbf{1.000} \\
Wine & \textbf{0.941} & 0.939 & \textbf{0.941} & 0.936 \\
WordSynonyms & 0.784 & 0.765 & 0.767 & \textbf{0.787} \\
Worms & 0.767 & \textbf{0.768} & 0.748 & 0.739 \\
WormsTwoClass & 0.790 & 0.786 & \textbf{0.803} & 0.789 \\
Yoga & 0.936 & \textbf{0.950} & 0.929 & 0.936 \\
\midrule
Mean & 0.8931 & 0.8950 & 0.8914 & 0.8840 \\
\end{longtable}
\end{small}

\begin{small}
\begin{longtable}{lccccc}
\caption{UEA archive: accuracy per dataset, mean over the 30 tsml-eval resamples.}\label{tab:cls-uea-all}\\
\toprule
\textbf{Dataset} & \texttt{TS-ICL} v2 & \texttt{HC2} & \texttt{Arsenal} & \texttt{ROCKET} & \texttt{DrCIF} \\
\midrule
\endfirsthead
\toprule
\textbf{Dataset} & \texttt{TS-ICL} v2 & \texttt{HC2} & \texttt{Arsenal} & \texttt{ROCKET} & \texttt{DrCIF} \\
\midrule
\endhead
\bottomrule
\endfoot
ArticularyWordRecognition & 0.994 & 0.996 & \textbf{0.996} & 0.996 & 0.979 \\
AtrialFibrillation & \textbf{0.289} & 0.282 & 0.260 & 0.249 & 0.233 \\
BasicMotions & 0.999 & 0.989 & 0.989 & 0.990 & \textbf{1.000} \\
Cricket & 0.999 & \textbf{1.000} & \textbf{1.000} & \textbf{1.000} & 0.993 \\
DuckDuckGeese & \textbf{0.668} & 0.499 & 0.467 & 0.461 & 0.576 \\
ERing & \textbf{0.992} & 0.985 & 0.980 & 0.980 & 0.978 \\
EigenWorms & \textbf{0.945} & 0.894 & 0.848 & 0.863 & 0.906 \\
Epilepsy & \textbf{0.998} & \textbf{0.998} & 0.991 & 0.991 & 0.987 \\
EthanolConcentration & 0.487 & \textbf{0.791} & 0.477 & 0.447 & 0.671 \\
FaceDetection & 0.712 & \textbf{0.713} & 0.708 & 0.694 & 0.669 \\
FingerMovements & 0.527 & 0.552 & \textbf{0.559} & 0.553 & 0.557 \\
HandMovementDirection & \textbf{0.633} & 0.398 & 0.446 & 0.446 & 0.463 \\
Handwriting & 0.504 & 0.563 & 0.551 & \textbf{0.567} & 0.344 \\
Heartbeat & \textbf{0.777} & 0.729 & 0.725 & 0.718 & 0.764 \\
LSST & \textbf{0.692} & 0.637 & 0.633 & 0.632 & 0.553 \\
Libras & \textbf{0.935} & 0.927 & 0.895 & 0.906 & 0.911 \\
MotorImagery & 0.513 & 0.532 & \textbf{0.534} & 0.531 & 0.496 \\
NATOPS & \textbf{0.911} & 0.892 & 0.889 & 0.885 & 0.845 \\
PEMS-SF & 0.887 & \textbf{0.998} & 0.854 & 0.856 & 0.997 \\
PenDigits & \textbf{0.997} & 0.996 & 0.996 & 0.996 & 0.994 \\
PhonemeSpectra & \textbf{0.349} & 0.294 & 0.283 & 0.283 & 0.306 \\
RacketSports & 0.925 & \textbf{0.930} & 0.928 & 0.928 & 0.898 \\
SelfRegulationSCP1 & \textbf{0.910} & 0.879 & 0.867 & 0.866 & 0.870 \\
SelfRegulationSCP2 & 0.497 & 0.505 & 0.488 & \textbf{0.514} & 0.508 \\
StandWalkJump & \textbf{0.464} & 0.438 & \textbf{0.464} & 0.456 & 0.409 \\
UWaveGestureLibrary & 0.945 & \textbf{0.949} & 0.946 & 0.944 & 0.923 \\
\midrule
Mean & 0.7519 & 0.7448 & 0.7221 & 0.7212 & 0.7243 \\
\end{longtable}
\end{small}

\section{Additional Imputation Results}
\label{app:imputation}
This appendix complements \cref{sec:imputation} with detailed results on \texttt{fm-impute-bench}, an application to counterfactual estimation in energy systems, and qualitative examples of probabilistic imputation.

% ---------------------------------------------------------------------------------------------------------------------
\subsection{Performance across missingness patterns and datasets}
\label{app:fmimpute-details}
\paragraph{Comparison across methods.}
\Cref{tab:imputation-aggregate} reports the aggregate and per-scenario results of all evaluated methods.
\texttt{TS-ICL} v2 achieves the lowest aggregate NMAE and CRPS, and the lowest CRPS in each masking scenario among methods with available per-scenario results.
Against the four recent tabular foundation models, all task-level losses occur under pointwise missingness, with \texttt{SHMETRO} accounting for at least one loss against each model.
\texttt{Causilo-1.5-Light} and \texttt{Seldon-mini} achieve nearly identical aggregate CRPS (difference below $10^{-4}$), outperforming each other on 69 and 63 tasks, respectively.

\begin{table}[H]
\centering
\caption{Aggregate results on \texttt{fm-impute-bench}: NMAE and CRPS averaged over the 132 tasks, CRPS per masking scenario (mean over the 33 datasets), median inference time per window on one H100 (mean over the windows of each dataset, then median over the datasets) and task-level CRPS wins, ties and losses of \texttt{TS-ICL} v2 against each method. Methods sorted by CRPS; best values in bold. \texttt{TS-ICL} v1, \texttt{TabICLv2-TS}, \texttt{TabPFNv2.5-TS} and the supervised and classical methods are taken from~\citet{lenaour2026tsicl}, which reports aggregate scores only (--).}
\label{tab:imputation-aggregate}
\scalebox{0.85}{
\begin{tabular}{lcccccccc}
\toprule
 & & & \multicolumn{4}{c}{\textbf{CRPS per scenario} $\downarrow$} & & \\
\cmidrule(lr){4-7}
\textbf{Method} & \textbf{NMAE} $\downarrow$ & \textbf{CRPS} $\downarrow$ & \textbf{50\%} & \textbf{70\%} & \textbf{2 gaps} & \textbf{4 gaps} & \textbf{ms/window} $\downarrow$ & \textbf{v2 W/T/L} \\
\midrule
\texttt{TS-ICL} v2 & \textbf{0.234} & \textbf{0.245} & \textbf{0.166} & \textbf{0.201} & \textbf{0.305} & \textbf{0.307} & 1.30 & -- \\
\texttt{TS-ICL} v1 & 0.243 & 0.255 & -- & -- & -- & -- & 6.51 & -- \\
\texttt{Causilo-1.5-Light} & 0.254 & 0.265 & 0.172 & 0.211 & 0.337 & 0.341 & 62.5 & 128/0/4 \\
\texttt{Seldon-mini} & 0.254 & 0.265 & 0.172 & 0.208 & 0.338 & 0.343 & 107 & 127/0/5 \\
\texttt{KumoTabular-S} & 0.260 & 0.271 & 0.177 & 0.216 & 0.343 & 0.347 & 63.0 & 130/0/2 \\
\texttt{TabPFNv3.5-Fast} & 0.266 & 0.276 & 0.181 & 0.223 & 0.348 & 0.354 & 136 & 131/0/1 \\
\texttt{TabICLv2-TS} & 0.294 & 0.301 & -- & -- & -- & -- & 307 & -- \\
\texttt{TabPFNv2.5-TS} & 0.296 & 0.303 & -- & -- & -- & -- & 280 & -- \\
\texttt{SAITS} & 0.386 & 0.503 & -- & -- & -- & -- & 13.3 & -- \\
\texttt{BRITS} & 0.470 & 0.605 & -- & -- & -- & -- & 452 & -- \\
\texttt{Linear Interpolation} & 0.507 & 0.658 & -- & -- & -- & -- & \textbf{0.161} & -- \\
\texttt{Seasonal Naive} & 0.580 & 0.750 & -- & -- & -- & -- & 0.754 & -- \\
\texttt{LOCF} & 0.612 & 0.793 & -- & -- & -- & -- & 0.558 & -- \\
\bottomrule
\end{tabular}
}
\end{table}

\paragraph{Effect of the missingness pattern.}
Pointwise missingness yields lower errors than contiguous gaps, with CRPS increasing from 0.166 to 0.201 as the proportion of missing observations increases from 50\% to 70\%.
Errors are comparable for two and four disjoint one-day gaps (0.305 and 0.307, respectively).

\begin{table}[t]
\centering
\caption{\texttt{TS-ICL} v2 on each dataset of \texttt{fm-impute-bench}: NMAE (left) and CRPS (right) for the four masking scenarios (50\% and 70\% pointwise missingness, two and four one-day gaps); last row: mean over the datasets. Over the 132 tasks, \texttt{TS-ICL} v2 reaches an NMAE of 0.234 and a CRPS of 0.245, against 0.243 and 0.255 for \texttt{TS-ICL} v1.}
\label{tab:fmimpute-datasets}
\scalebox{0.78}{
\begin{tabular}{llcccccccc}
\toprule
 & & \multicolumn{4}{c}{\textbf{NMAE} $\downarrow$} & \multicolumn{4}{c}{\textbf{CRPS} $\downarrow$} \\
\cmidrule(lr){3-6}\cmidrule(lr){7-10}
\textbf{Dataset} & \textbf{Freq.} & \textbf{50\%} & \textbf{70\%} & \textbf{2 gaps} & \textbf{4 gaps} & \textbf{50\%} & \textbf{70\%} & \textbf{2 gaps} & \textbf{4 gaps} \\
\midrule
\texttt{BDG2-Bear} & 1H & 0.139 & 0.167 & 0.221 & 0.223 & 0.131 & 0.158 & 0.207 & 0.210 \\
\texttt{BDG2-Rat} & 1H & 0.161 & 0.197 & 0.279 & 0.282 & 0.155 & 0.189 & 0.265 & 0.267 \\
\texttt{Borealis} & 1H & 0.350 & 0.395 & 0.457 & 0.430 & 0.484 & 0.532 & 0.598 & 0.582 \\
\texttt{Covid19Energy} & 1H & 0.051 & 0.075 & 0.135 & 0.134 & 0.048 & 0.070 & 0.126 & 0.128 \\
\texttt{ERA5\_Geopotential} & 1H & 0.076 & 0.115 & 0.276 & 0.278 & 0.075 & 0.112 & 0.259 & 0.261 \\
\texttt{ERA5\_Humidity} & 1H & 0.107 & 0.168 & 0.297 & 0.301 & 0.105 & 0.165 & 0.284 & 0.287 \\
\texttt{ERA5\_Temp} & 1H & 0.078 & 0.117 & 0.275 & 0.276 & 0.077 & 0.114 & 0.257 & 0.259 \\
\texttt{ERA5\_WindSpeed} & 1H & 0.108 & 0.166 & 0.398 & 0.401 & 0.107 & 0.163 & 0.378 & 0.378 \\
\texttt{ETTh1} & 1H & 0.192 & 0.243 & 0.361 & 0.364 & 0.190 & 0.240 & 0.352 & 0.356 \\
\texttt{ETTh2} & 1H & 0.243 & 0.293 & 0.405 & 0.408 & 0.239 & 0.288 & 0.395 & 0.395 \\
\texttt{ETTm1} & 15T & 0.165 & 0.186 & 0.382 & 0.379 & 0.164 & 0.185 & 0.376 & 0.373 \\
\texttt{ETTm2} & 15T & 0.195 & 0.222 & 0.422 & 0.430 & 0.193 & 0.220 & 0.407 & 0.416 \\
\texttt{EnedisSmall} & 30T & 0.163 & 0.206 & 0.248 & 0.251 & 0.226 & 0.286 & 0.351 & 0.355 \\
\texttt{GFC12Load} & 1H & 0.096 & 0.146 & 0.259 & 0.263 & 0.094 & 0.143 & 0.250 & 0.252 \\
\texttt{Hog} & 1H & 0.158 & 0.201 & 0.314 & 0.317 & 0.157 & 0.198 & 0.297 & 0.303 \\
\texttt{Ideal} & 1H & 0.396 & 0.429 & 0.428 & 0.428 & 0.464 & 0.500 & 0.507 & 0.508 \\
\texttt{JenaWeather10T} & 10T & 0.076 & 0.091 & 0.302 & 0.310 & 0.083 & 0.098 & 0.312 & 0.319 \\
\texttt{JenaWeatherH} & 1H & 0.133 & 0.172 & 0.305 & 0.310 & 0.141 & 0.181 & 0.313 & 0.316 \\
\texttt{KDDCup2022} & 10T & 0.091 & 0.113 & 0.443 & 0.462 & 0.095 & 0.117 & 0.445 & 0.455 \\
\texttt{LondonSmall} & 30T & 0.358 & 0.400 & 0.437 & 0.439 & 0.444 & 0.493 & 0.544 & 0.546 \\
\texttt{LoopSeattle5T} & 5T & 0.218 & 0.234 & 0.365 & 0.369 & 0.239 & 0.257 & 0.402 & 0.406 \\
\texttt{LoopSeattleH} & 1H & 0.228 & 0.271 & 0.293 & 0.298 & 0.249 & 0.295 & 0.323 & 0.327 \\
\texttt{M\_DENSE} & 1H & 0.168 & 0.190 & 0.187 & 0.188 & 0.155 & 0.175 & 0.176 & 0.176 \\
\texttt{OikolabWeather} & 1H & 0.125 & 0.175 & 0.374 & 0.382 & 0.120 & 0.167 & 0.341 & 0.351 \\
\texttt{PDB} & 1H & 0.028 & 0.053 & 0.106 & 0.112 & 0.027 & 0.051 & 0.099 & 0.104 \\
\texttt{PEMS03} & 5T & 0.123 & 0.129 & 0.179 & 0.179 & 0.110 & 0.116 & 0.164 & 0.163 \\
\texttt{PEMS\_BAY} & 5T & 0.109 & 0.127 & 0.227 & 0.227 & 0.134 & 0.156 & 0.279 & 0.282 \\
\texttt{PedestrianCounts} & 1H & 0.102 & 0.129 & 0.137 & 0.139 & 0.100 & 0.126 & 0.136 & 0.139 \\
\texttt{SHMETRO} & 15T & 0.124 & 0.145 & 0.183 & 0.187 & 0.147 & 0.172 & 0.221 & 0.224 \\
\texttt{Solar} & 1H & 0.076 & 0.102 & 0.170 & 0.170 & 0.075 & 0.099 & 0.159 & 0.158 \\
\texttt{SpainEnergy} & 1H & 0.104 & 0.149 & 0.311 & 0.320 & 0.103 & 0.148 & 0.300 & 0.301 \\
\texttt{Traffic} & 1H & 0.131 & 0.157 & 0.160 & 0.162 & 0.142 & 0.169 & 0.175 & 0.178 \\
\texttt{Weather} & 1H & 0.231 & 0.267 & 0.375 & 0.380 & 0.221 & 0.256 & 0.352 & 0.360 \\
\midrule
Mean (33 datasets) & & 0.155 & 0.189 & 0.294 & 0.297 & 0.166 & 0.201 & 0.305 & 0.307 \\
\bottomrule
\end{tabular}
}
\end{table}

\paragraph{Variation across datasets.}
Imputation accuracy varies substantially across datasets.
Averaged over the four masking scenarios, the CRPS is below 0.14 on several aggregated energy and traffic series (\texttt{PDB}, \texttt{Covid19Energy}, \texttt{Solar}, \texttt{PedestrianCounts} and \texttt{PEMS03}), and around 0.5 on household and small-building consumption (\texttt{Ideal}, \texttt{LondonSmall} and \texttt{Borealis}).
The latter series exhibit less predictable consumption patterns, potentially driven by unobserved occupant behavior.

% ---------------------------------------------------------------------------------------------------------------------
\subsection{Counterfactual estimation}
\label{sec:imputation-counterfactual}

\paragraph{Motivation.}
Beyond reconstructing missing observations, imputation can support the retrospective estimation of time series under counterfactual assumptions.
Two applications arise in energy systems:
\begin{enumerate*}[(i)]
\item \textit{grid curtailment}, where compensation for curtailed wind production depends on the energy that would have been generated without curtailment;
\item \textit{demand response}, where compensation depends on the consumption that would have occurred without the intervention~\citep{mathieu2011quantifying}.
\end{enumerate*}
In both cases, observations before and after the event, together with exogenous drivers such as wind speed or temperature, can inform the reconstruction of the affected period.

\paragraph{Experimental protocol.}
Both applications are emulated on the French regional electricity data of Appendix~\ref{app:fc-irrelevant}~\citep{force2026} by masking observed periods, providing a known reference for evaluation.
One Wednesday per week is considered in each of the 12 regions, yielding 624 periods per application:
\begin{enumerate*}[(i)]
\item \textit{wind curtailment}: a full day of wind production is masked, with wind speed at 100\,m~\citep{hersbach2020era5} as covariate;
\item \textit{demand response}: the evening load peak from 17:00 to 21:00 is masked, with temperature as covariate.
\end{enumerate*}
\texttt{TS-ICL} v2 reconstructs each period using the 2048 half-hourly observations before it and the observations after it until the end of the week, \ie four days for wind production and four days and three hours for load.
Covariates are observed throughout this window, including the masked period.

\paragraph{Baselines and metrics.}
The imputer is compared with three groups of methods:
\begin{enumerate*}[(i)]
\item usual estimation methods: a power curve, \ie a monotone regression of wind production on wind speed fitted on the observed steps on both sides of the masked period, and a load baseline obtained by averaging the ten preceding weekdays at the same times, with and without a same-day additive adjustment based on the two hours preceding the event;
\item zero-shot forecasts from the preceding observations, using the same covariate, from the \texttt{TS-ICL} v2 forecaster and \texttt{Chronos-2};
\item \texttt{TS-ICL} v2 imputation without covariates and linear interpolation.
\end{enumerate*}
Performance is measured by the normalized MAE of the median prediction and the normalized error on the total energy of the masked period, \ie the absolute difference between the sums of predicted and observed values over the masked period.
Both errors are divided by the mean absolute value of the observed steps of the window, the energy error also by the number of masked steps, and averaged over the 624 periods of each application.

\begin{figure}[t]
\centering
% generated by scripts/make_figures.py counterfactual from data/counterfactual*.{csv,json}
% (scripts/make_model_figures.py counterfactual_compute, final imputer; examples: cf_typical_periods)
\resizebox{\linewidth}{!}{\input{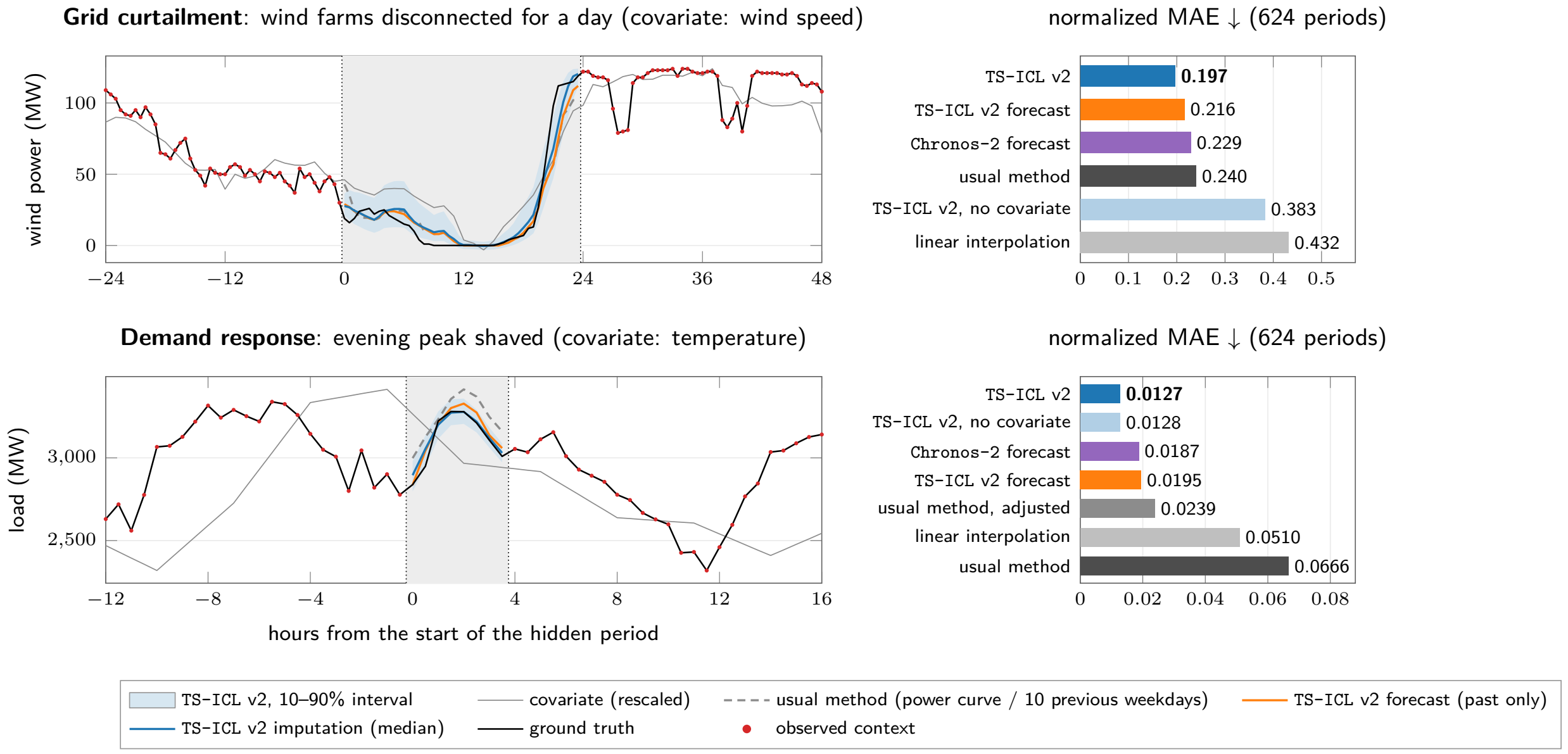}}
\caption{Counterfactual estimation emulated on French regional electricity data by masking observed periods: a full Wednesday of wind production, with wind speed as covariate, and the Wednesday evening load peak (17:00--21:00), with temperature as covariate. Left: for each application, one masked period (shaded), reconstructed by \texttt{TS-ICL} v2 imputation (median and 10--90\% interval), the usual method and the \texttt{TS-ICL} v2 forecast from the preceding observations; the period shown is the one whose errors for these three methods are jointly closest to their medians, among the quarter of periods with the most variable target. Right: normalized MAE of the median over the 624 masked periods (12 regions $\times$ 52 weeks) of each application.}
\label{fig:imputation-counterfactual}
\end{figure}

\paragraph{Accurate retrospective estimation.}
\texttt{TS-ICL} v2 achieves the lowest reconstruction error in both applications (\cref{fig:imputation-counterfactual}).
For wind production, it reduces the normalized MAE from 0.240 with the power curve to 0.197 (18\% lower), while reducing the error on daily energy by 16\%.
For evening load peaks, it reduces the normalized MAE from 0.024 with the adjusted baseline to 0.013 (47\% lower; 0.067 without adjustment), outperforming the adjusted baseline on 83\% of the evaluated periods.
The predicted 10--90\% interval covers 82\% of the masked observations in both applications, close to its nominal coverage of 80\%.
Unlike the deterministic baselines, the imputer provides a predictive distribution rather than a single reconstruction.

\paragraph{Performance under extreme conditions.}
The advantage persists on the 10\% most extreme periods within each region, selected by the mean load over the Wednesday or the mean wind speed over the masked day: normalized MAE is 0.010 \versus 0.025 for the highest-load periods, and 0.242 \versus 0.297 for the highest-wind periods, against the corresponding usual baselines.

\paragraph{Value of covariates and surrounding observations.}
Removing wind speed increases the normalized MAE of wind production from 0.197 to 0.383, whereas temperature provides little additional benefit for evening load peaks (0.0127 \versus 0.0128 without it).
The latter suggests that the surrounding load observations already provide sufficient information for this task.
Imputation also outperforms forecasting from past observations with the same covariates: the \texttt{TS-ICL} v2 forecaster achieves normalized MAEs of 0.216 and 0.019 for wind production and evening load peaks, respectively, while \texttt{Chronos-2} achieves 0.229 and 0.019.
Since the forecaster and the imputer are trained separately, this comparison does not isolate the contribution of the observations after the masked period, but it indicates the practical advantage of conditioning on both sides of the period for retrospective estimation.
These experiments assess the reconstruction of masked factual observations under conditions representative of counterfactual estimation, rather than causal identification under actual interventions.

% ---------------------------------------------------------------------------------------------------------------------
\subsection{Qualitative imputation examples}
\label{app:imputation-examples}
\begin{figure}[h!]
\centering
% generated by scripts/make_figures.py imputation_examples from data/imputation_examples.json (final imputer, typical windows)
\resizebox{\linewidth}{!}{\input{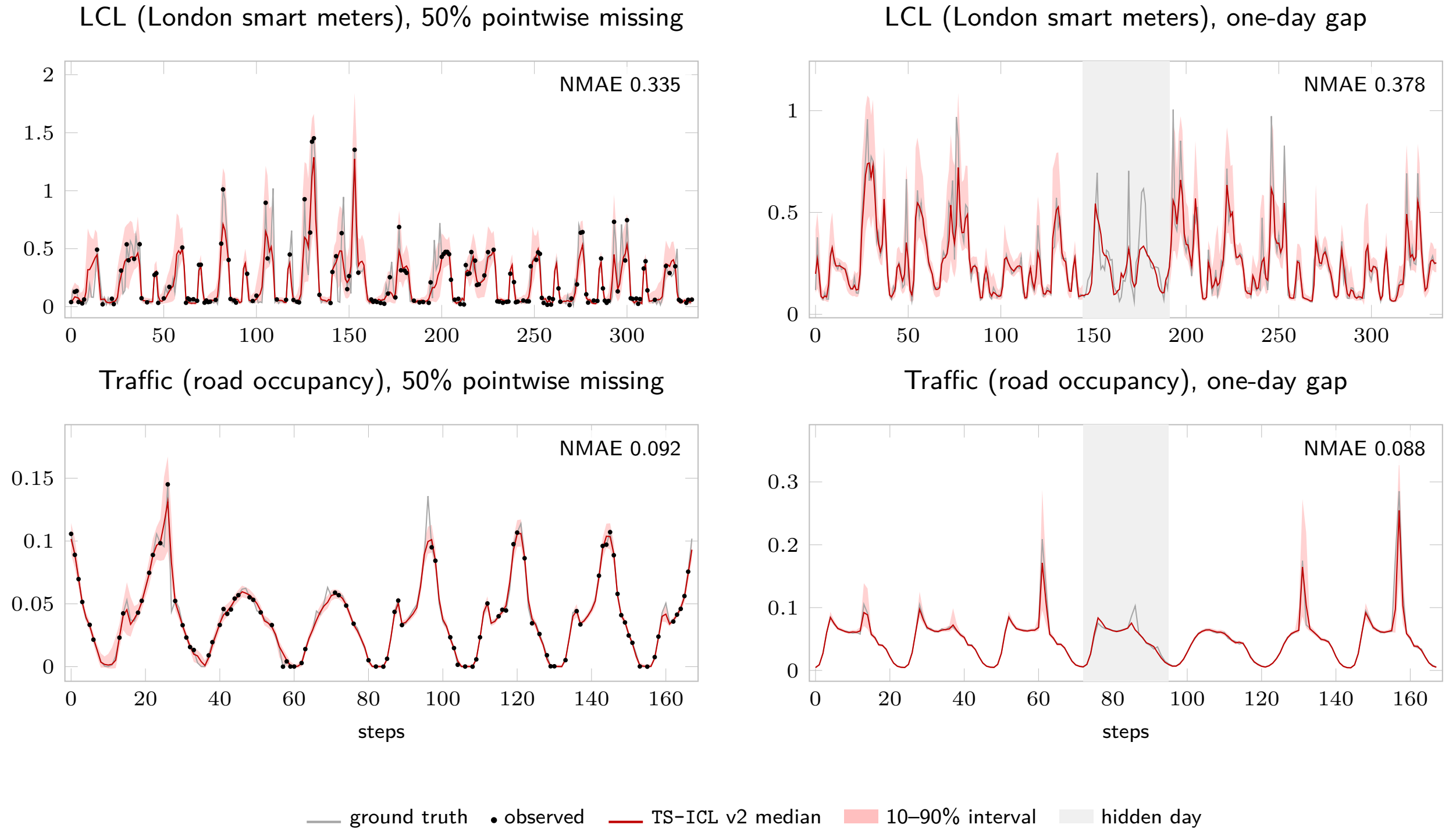}}
\caption{Imputations of \texttt{TS-ICL} v2 on windows of two source datasets of \texttt{fm-impute-bench}: London smart meters (the source of \texttt{LondonSmall}, half-hourly, top) and road occupancy (the source of \texttt{Traffic}, hourly, bottom), with 50\% of the points missing (left, first week of a 4-week window) or one-day gaps (right, the week around a gap). Each window is the one whose NMAE is closest to the median of 20 random windows of the same dataset and scenario.}
\label{fig:imputation-examples}
\end{figure}

\Cref{fig:imputation-examples} illustrates the behavior of \texttt{TS-ICL} v2 under contrasting levels of predictability.
For individual household consumption, where short-lived peaks are less predictable from the observed context, the median is smoother and the prediction intervals are wider.
For road occupancy, the median reproduces the daily cycle, including over the hidden day, and the prediction intervals widen mainly around short-lived peaks.

\end{document}